\documentclass[pdflatex,sn-mathphys-num]{sn-jnl}

\usepackage[T1]{fontenc}
\usepackage{graphicx}
\usepackage{multirow}
\usepackage{amsmath,amssymb,amsfonts}
\usepackage{amsthm}
\usepackage{mathrsfs}
\usepackage[title]{appendix}
\usepackage{xcolor}
\usepackage{array}
\usepackage{booktabs}
\usepackage{algorithm}
\usepackage{algpseudocode}
\usepackage{microtype}
\usepackage{pdfpages}

\theoremstyle{thmstyleone}
\newtheorem{proposition}{Proposition}

\graphicspath{{./figures/}}

\newcommand{\vA}{\boldsymbol{A}}
\newcommand{\vB}{\boldsymbol{B}}
\newcommand{\vC}{\boldsymbol{C}}
\newcommand{\vD}{\boldsymbol{D}}
\newcommand{\vF}{\boldsymbol{F}}
\newcommand{\vG}{\boldsymbol{G}}
\newcommand{\vH}{\boldsymbol{H}}
\newcommand{\vI}{\boldsymbol{I}}
\newcommand{\vJ}{\boldsymbol{J}}
\newcommand{\vK}{\boldsymbol{K}}
\newcommand{\vM}{\boldsymbol{M}}
\newcommand{\vP}{\boldsymbol{P}}
\newcommand{\vQ}{\boldsymbol{Q}}

\newcommand{\vS}{\boldsymbol{S}}
\newcommand{\vT}{\boldsymbol{T}}
\newcommand{\vU}{\boldsymbol{U}}

\newcommand{\vW}{\boldsymbol{W}}
\newcommand{\vX}{\boldsymbol{X}}
\newcommand{\vY}{\boldsymbol{Y}}

\newcommand{\vE}{\boldsymbol{E}}

\newcommand{\va}{\boldsymbol{a}}
\newcommand{\vb}{\boldsymbol{b}}

\newcommand{\vd}{\boldsymbol{d}}
\newcommand{\ve}{\boldsymbol{e}}
\newcommand{\vf}{\boldsymbol{f}}
\newcommand{\vg}{\boldsymbol{g}}
\newcommand{\vh}{\boldsymbol{h}}

\newcommand{\vn}{\boldsymbol{n}}
\newcommand{\vp}{\boldsymbol{p}}
\newcommand{\vq}{\boldsymbol{q}}
\newcommand{\vr}{\boldsymbol{r}}

\newcommand{\vt}{\boldsymbol{t}}
\newcommand{\vu}{\boldsymbol{u}}
\newcommand{\vv}{\boldsymbol{v}}
\newcommand{\vw}{\boldsymbol{w}}
\newcommand{\vx}{\boldsymbol{x}}
\newcommand{\vy}{\boldsymbol{y}}
\newcommand{\vz}{\boldsymbol{z}}
\newcommand{\vzero}{\boldsymbol{0}}
\newcommand{\vbeta}{\boldsymbol{\beta}}
\newcommand{\vgamma}{\boldsymbol{\gamma}}
\newcommand{\veta}{\boldsymbol{\eta}}
\newcommand{\vlambda}{\boldsymbol{\lambda}}
\newcommand{\vmu}{\boldsymbol{\mu}}
\newcommand{\vnu}{\boldsymbol{\nu}}
\newcommand{\vomega}{\boldsymbol{\omega}}
\newcommand{\veps}{\boldsymbol{\varepsilon}}
\newcommand{\vphi}{\boldsymbol{\phi}}

\newcommand{\vrho}{\boldsymbol{\rho}}

\newcommand{\vtheta}{\boldsymbol{\theta}}
\newcommand{\vxi}{\boldsymbol{\xi}}

\newcommand{\vCb}{\bar{\boldsymbol{C}}}
\newcommand{\vlambdab}{\bar{\boldsymbol{\lambda}}}

\newcommand{\tr}{^{\mathsf{T}}}
\newcommand{\skw}[1]{\left[#1\right]_{\times}}

\allowdisplaybreaks
\begin{document}

\title[Derived rigid bodies in global-coordinate multibody DAEs]{Derived rigid bodies in global-coordinate multibody DAEs: hybrid relative-coordinate embedding and single-sweep analytical RNEA linearization}

\author*[1]{\fnm{Zhiwen} \sur{Xiao}}\email{xiaozw21@tsinghua.org.cn}
\author[1]{\fnm{Zhilu} \sur{Qi}}\email{qzl23@mails.tsinghua.edu.cn}
\author[1]{\fnm{Jiayi} \sur{Zhou}}\email{zhou-jy24@mails.tsinghua.edu.cn}
\author[1]{\fnm{Gexue} \sur{Ren}}
\affil*[1]{\orgdiv{School of Aerospace Engineering}, \orgname{Tsinghua University}, \orgaddress{\city{Beijing}, \postcode{100084}, \country{China}}}

\abstract{Global-coordinate differential--algebraic equation (DAE) solvers couple rigid bodies, structural finite elements, contact, and nonholonomic constraints through local interfaces, yet articulated subassemblies introduce large sets of joint coordinates and multipliers. Eliminating tree joints reduces system dimension but couples each descendant to a moving support, where repeated marker queries and numerical differentiation can absorb the linear-solve savings. This paper develops a derived rigid body (DRB) formulation that embeds relative-coordinate subtrees as standard elements attached to any global marker, including eccentric mounts on deforming six-degree-of-freedom (6-DOF) structural finite-element nodes, across product-of-exponentials pairs, principal-ball-rebased $\mathrm{SO}(3)$ spherical joints, affine couplings, $t_0$ rank-revealing QR loop closures, and six-component subtree reaction recovery. A generation-stamped preorder window isolates perturbed evaluations while providing constant-time nominal marker lookup, and a moving-point spatial composite seven-tuple assembles the exact implicit backward differentiation formula tangent across rigid and eccentric 6-DOF finite-element roots in one $O((d_u+m_0)N_u+m_0^2)$ Newton--Euler sweep. On a spatial deployable truss with two pre-twisted Timoshenko ribs, the DAE contracts from $375$ to $119$ unknowns with root reaction norms recovered to $3.20\times 10^{-5}$ normalized root-mean-square deviation. Preorder lookup accelerates loaded-chain residuals by $15.11\times$, while shallow and deep spanning trees of a closed-loop ladder differ by $13.55\times$ in runtime at identical $257$-equation dimension.}


\maketitle

\section{Introduction}\label{sec:intro}

General-purpose multibody solvers predominantly use global (Cartesian) coordinates: each rigid body carries six pose coordinates, kinematic pairs enter as algebraic constraints, and variable-order backward differentiation formulas (BDF) or generalized-$\alpha$ schemes integrate the resulting differential--algebraic equations (DAEs) implicitly \cite{orlandea1977sparsity,haug1989computer,brenan1996numerical,negrut2007hht}. Shared by ADAMS-type codes and open-source frameworks such as MBDyn, Chrono, and Exudyn \cite{masarati2014mbdyn,tasora2016chrono,gerstmayrExudynC++basedPython2024}, this modular node--element architecture lets rigid bodies, structural finite elements, frictional contact, Pfaffian constraints, and controllers assemble local blocks into one sparse Newton matrix. Its cost is equation inflation: adding a one-degree-of-freedom (1-DOF) revolute body introduces six coordinates and five multipliers. Eliminating tree joints reverses this trade-off by coupling downstream loads to all upstream coordinates, including moving or deforming supports.

Two hybrid routes combine global modularity with relative-coordinate compactness (Table~\ref{tab:features}). Model-wide semi-recursive and generalized recursive formulations propagate kinematics along a system spanning tree and close cut loops by velocity transformations or index-3 augmented Lagrangian projections \cite{bae1987recursiveI,garciadejalon2005semirecursive,rodriguez2004recursive,dopico2021ali3p,funes2016semirecursive,callejo2017comparison,lopezvarela2024sensitivity}; because the tree is the model backbone, flexible attachments in generalized recursive codes such as RecurDyn insert a massless virtual rigid body and joint at each interface \cite{bae2000virtual,bae2001flexible}. Local embeddings instead place relative subsystems inside a global assembly \cite{kecskemethy1994object,cuadradoHybridGlobalTopologicalRealTime2003}: MBSLIM translates natural-coordinate models into ALI3-P equations \cite{dopico2021ali3p}, whereas Exudyn's \texttt{ObjectKinematicTree} \cite{gerstmayrExudynC++basedPython2024,exudynKinematicTreeDoc} uses a fixed ground-offset base, factors spatial joints into serial 1-DOF links without analytical recovery of eliminated six-component joint wrenches, and differentiates its element tangent numerically \cite{exudynKinematicTreeDoc}.

\begin{table}[!tb]
\caption{Comparison of formulations coupling relative coordinates with general multibody constraints (\texttt{n.r.}: not reported; PoE: product of exponentials; IDM: inverse dynamics model; AD: automatic differentiation; $N_u$: unreduced columns; $d_u$: max column depth; $m_0$: root coordinates).}\label{tab:features}
\fontsize{7.2bp}{8.6bp}\selectfont\setlength{\tabcolsep}{1.20pt}
\begin{tabular}{@{}>{\raggedright\arraybackslash}p{1.68cm}>{\raggedright\arraybackslash}p{1.82cm}>{\raggedright\arraybackslash}p{1.92cm}>{\raggedright\arraybackslash}p{1.80cm}>{\raggedright\arraybackslash}p{1.96cm}>{\raggedright\arraybackslash}p{2.34cm}@{}}
\toprule
Formulation & Scope \& base & Joints \& reactions & Flex./contact & Implicit DAE tangent & Redundancy \& cost \\
\midrule
Semi-recursive \cite{garciadejalon2005semirecursive,funes2016semirecursive} & Model-wide spanning tree & Lower pairs; cut mult. & FFRF \cite{funes2016semirecursive}; others \texttt{n.r.} & FD / AD \cite{callejo2014ad}; sens.\ \cite{lopezvarela2024sensitivity} & Vel.\ transf.\ / AL; \texttt{n.r.} \\
MBSLIM ALI3-P \cite{dopico2021ali3p} & Natural-coord.\ transl. & Lower pairs; AL mult. & Natural constraints & ODE sens.\ \cite{lopezvarela2024sensitivity}; DAE \texttt{n.r.} & Index-3 AL proj.; \texttt{n.r.} \\
Gen.\ recursive \cite{bae2000virtual,bae2001flexible} & Model-wide; virtual flex.\ root & Standard pairs; recursive react. & Virtual body on flex.\ \cite{bae2000virtual} & Recursive analytical \cite{bae2001flexible} & Internal (\texttt{n.r.}) \\
Exudyn \texttt{Object\-Kinematic\-Tree} \cite{gerstmayrExudynC++basedPython2024,exudynKinematicTreeDoc} & Fixed-offset tree object & Serial 1-DOF R/P; 6-D \texttt{n.r.} & Global markers on tree & Numerical diff.\ \cite{exudynKinematicTreeDoc} & Solver redund.\ mode \\
Spatial-operator IDM \cite{carpentier2018analytical,carpentier2019pinocchio,singh2022efficient} & Fixed/floating robot tree (Pinocchio) & 1-DOF \& Lie joints; ODE & Rigid tree; FEM/DAE \texttt{n.r.} & Single-sweep 6-D spatial partials & Open-tree ODE; $O(d_u N_u)$ \\
Tangent IDM \cite{boyer2024implicit,mathew2026analytical} & Robot tree (Cosserat, rigid) & Lower pairs \& strains & Continuum rods; DAE \texttt{n.r.} & Column-wise tangent RNEA & Tree ODE; $O(N_u^2)$ ($N_u$ sweeps) \\
Present DRB & Local tree on \emph{any} marker & 1-DOF, PoE, $\mathrm{SO}(3)$, mimic, 6-D react. & Unmodified FEM, contact, Pfaff. & Single-sweep 7-tuple RNEA + 2nd-ord.\ root & RRQR at $t_0$; $O((d_u{+}m_0)N_u\allowbreak{+}m_0^2)$ \\
\botrule
\end{tabular}
\end{table}

Two assembly bottlenecks govern embedded trees in implicit integration. First, finite-difference tangents consume $80\%$--$98\%$ of step time after joint elimination \cite{callejo2014ad,callejo2017comparison}, whereas spatial-algebra derivatives \cite{rodriguez1991spatial,featherstone2008rigid,jain2011robot,muller2019overview}, $O(d_u N_u)$ robot inverse-dynamics partials \cite{carpentier2018analytical,carpentier2019pinocchio,singh2022efficient,singh2024second}, and $N_u$-sweep tangent RNEA \cite{boyer2024implicit,mathew2026analytical} target open-tree ODEs rather than one $(1,\alpha,\alpha^2)$-weighted BDF pass across variable prismatic arms, moving-parent rebased $\mathrm{SO}(3)$ joints, affine congruence, material-marker velocity partials, and eccentric six-degree-of-freedom (6-DOF) deforming finite-element roots. Second, single-state caches \cite{sherman2011simbody} fail when numerical probes interleave with nominal queries, whereas ancestor-keyed memoization checks $\Theta(d_M)$ entries per query ($\Omega(N_b^2)$ for $\Theta(N_b)$ chain loads); moreover, retaining host cut closures \cite{malczyk2019dca,masaratiProjectionContinuationMinimal2024} exposes spanning-tree control over closure fill-in.

Reversing the virtual-body approach \cite{bae2000virtual}, this paper develops an arbitrary-marker derived rigid body (DRB) formulation, a generation-stamped preorder window, and a single-sweep moving-point analytical RNEA linearization for implicit BDF global-coordinate DAE solvers (Fig.~\ref{fig:derived}):
\begin{enumerate}
\item \emph{Arbitrary-marker DRB embedding (Section~\ref{sec:drb}).} Subtrees attach directly to ground, rigid, 6-DOF structural finite-element, or parent DRB markers across multi-column PoE pairs, rebased $\mathrm{SO}(3)$ spherical joints with order-preserving rate pullbacks, acyclic affine congruence, $t_0$ rank-revealing QR (RRQR) loop cutting, and exact recovery of eliminated tree-joint reaction wrenches.
\item \emph{Preorder locality and single-sweep moving-point analytical RNEA (Section~\ref{sec:assembly}).} Generation-stamped preorder reads give IEEE-754 bitwise-exact, perturbation-isolated $\Theta(N_b+N_u+L)$ lookup (Proposition~\ref{prop:preorder-locality}), while a moving-point composite seven-tuple, $O(1)$ parallel-axis shift, closed-form 6-DOF eccentric root geometric stiffness, and material-marker velocity partials assemble the exact BDF tangent in $O((d_u+m_0)N_u+m_0^2)$ operations (Proposition~\ref{prop:rnea-tangent}).
\item \emph{Mechanistic ablations and spanning-tree topological law (Sections~\ref{sec:verification}--\ref{sec:applications}).} Benchmarks on IFToMM mechanisms, a 3D pre-twisted Timoshenko flexible-rib truss, a 64-cell four-bar ladder ($13.55\times$ runtime and $80.85\times$ solve gap at identical 257-equation size), and multi-contact robots isolate each speedup mechanism and four performance boundaries.
\end{enumerate}

\section{Arbitrary-marker derived rigid body formulation}\label{sec:drb}

\subsection{Host coupled DAE contract and implicit BDF scaling}\label{subsec:dae-bdf}

Nodes own disjoint slices of $\vy=[\vq\tr,\ \vz\tr,\ \vlambda\tr,\ \vlambdab\tr]\tr\in\mathbb{R}^{n_{\mathrm{sys}}}$ ($n_{\mathrm{sys}}=n_q+n_z+m_h+m_p$), with mechanical coordinates $\vq\in\mathbb{R}^{n_q}$ ($\vv=\dot{\vq},\va=\ddot{\vq}$), first-order states $\vz\in\mathbb{R}^{n_z}$ ($\vp=\dot{\vz}$), holonomic constraints $\vC(\vq,t)=\vzero$ ($m_h$, multipliers $\vlambda$), and Pfaffian constraints $\vCb(\vv,\vq,t)=\vzero$ ($m_p$, multipliers $\vlambdab$, $\vmu:=[\vlambda\tr,\ \vlambdab\tr]\tr$) \cite{haug1989computer,brenan1996numerical}. With Lagrangian $L=T-V$, $\vC_{\vq}:=\partial\vC/\partial\vq$, $\vCb_{\vv}:=\partial\vCb/\partial\vv$, non-conservative loads $\vQ(\va,\vv,\vq,\vp,\vz,\vmu,t)$, and state equations $\vg(\vp,\vz,\va,\vv,\vq,t)=\vzero$, the index-3 DAE reads
\begin{equation}
  \vF(\ddot{\vy},\dot{\vy},\vy,t):=\left[
    \Big(\tfrac{\mathrm{d}}{\mathrm{d}t}\tfrac{\partial L}{\partial\vv}-\tfrac{\partial L}{\partial\vq}+\vC_{\vq}\tr\vlambda+\vCb_{\vv}\tr\vlambdab-\vQ\Big)\tr,\
    \vg\tr,\ \vC\tr,\ \vCb\tr\right]\tr=\vzero.
  \label{eq:model-system}
\end{equation}
At step $t_{n+1}=t_n+h_{n+1}$ ($1\le k\le k_{\max}$), cascading the $k$-step BDF operator with fixed accepted history gives $\dot{\vy}_{n+1}=\alpha\vy_{n+1}+\vbeta_{n+1}$ and $\ddot{\vy}_{n+1}=\alpha^2\vy_{n+1}+\vbeta_{2,n+1}$ on differentiated slots ($\alpha=\Theta(h_{n+1}^{-1})$) \cite{brenan1996numerical,Hairer1996Solving}. Mechanical trial columns follow $(c_q,c_v,c_a)=(1,\alpha,\alpha^2)$, and Newton iterations solve
\begin{equation}
  \vJ_\alpha=\frac{\partial\vF}{\partial\vy}+\alpha\frac{\partial\vF}{\partial\dot{\vy}}+\alpha^2\frac{\partial\vF}{\partial\ddot{\vy}},\qquad
  \big(\vD_r\vJ_\alpha\vD_c\big)\widehat{\delta\vy}=-\vD_r\vF,\qquad
  \delta\vy=\vD_c\widehat{\delta\vy},
  \label{eq:jacobian-bdf}
\end{equation}
where $\vD_r=\operatorname{diag}(\alpha^{-2}\vI_{n_q},\alpha^{-2}\vI_{n_z},\vI_{m_h},\alpha^{-1}\vI_{m_p})$ and $\vD_c=\operatorname{diag}(\vI_{n_q},\alpha\vI_{n_z},\alpha^2\vI_{m_h},\alpha^2\vI_{m_p})$ remove $\Theta(h_{n+1}^{-4})$ index-3 scaling ($\delta\vmu=\alpha^2\widehat{\delta\vmu}$). Differential-variable error tests control step/order while reusing symbolic sparse LU. For invertible $\vg_{\vp}$ and $\vM_{\mathrm{eff},0}:=\vM-(\partial\vQ/\partial\vp)\vg_{\vp}^{-1}(\partial\vg/\partial\va)$, $\vB=[\vC_{\vq}\tr,\ \vCb_{\vv}\tr]\tr$, and $\vE=\vB\tr-\partial\vQ/\partial\vmu$, invertibility of the leading scaled matrix requires nonsingular $-\vB\vM_{\mathrm{eff},0}^{-1}\vE$ (equivalent to full row rank of $\vB$ when $\partial\vQ/\partial\vmu=\vzero$ and $\operatorname{Sym}(\vM_{\mathrm{eff},0})\succ\vzero$), ensuring regularity for small $h_{n+1}>0$ (Online Resource~1, Section~S4). Elements scatter local residuals and $(1,\alpha,\alpha^2)$ tangents, so an embedded tree owns only its joint unknowns and couples externally via markers.

\subsection{Recursive kinematics, marker Jacobians, and virtual work}\label{subsec:drb-kin}

\begin{figure}[!tb]
  \centering
  \includegraphics[width=0.96\linewidth]{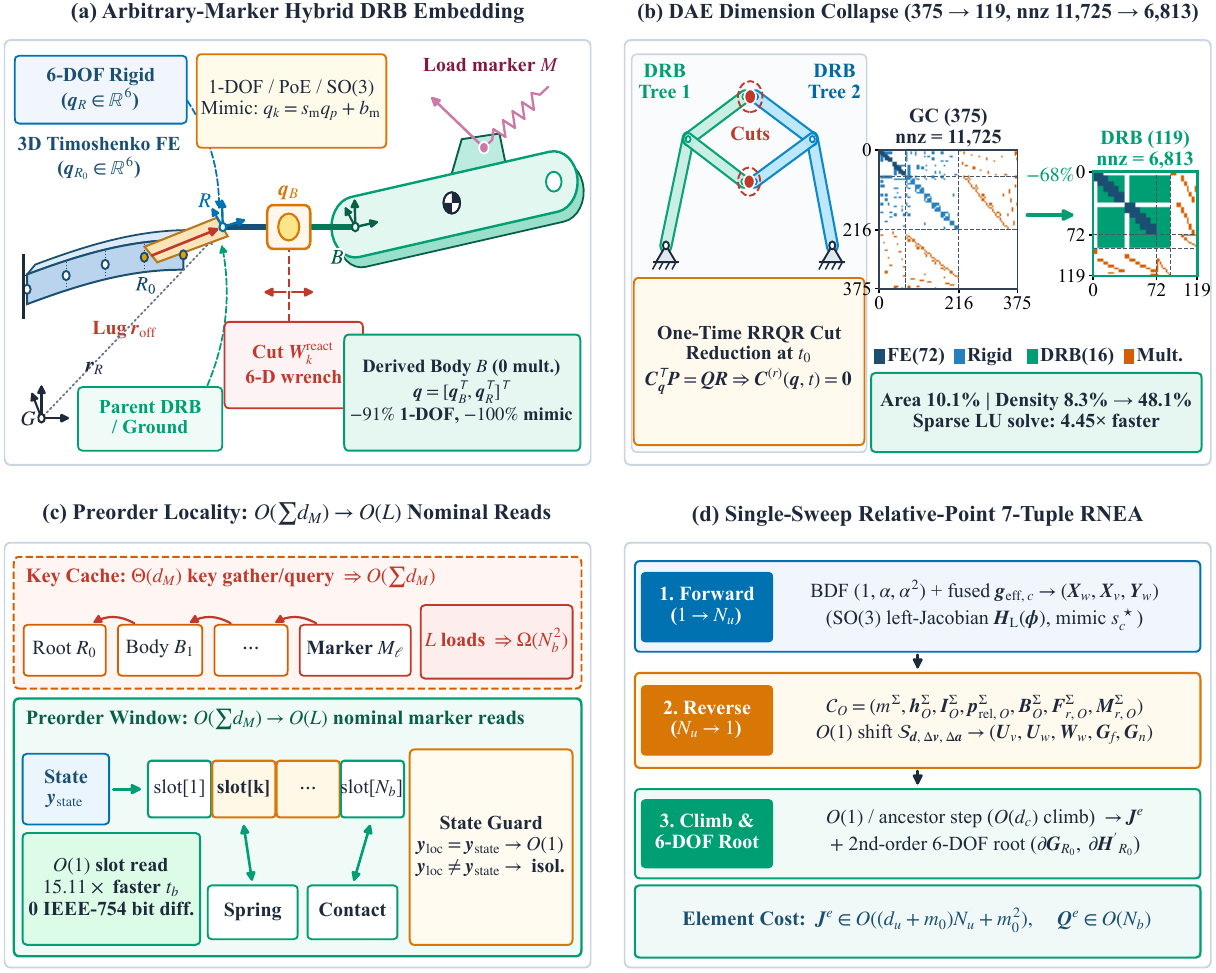}
  \caption{Arbitrary-marker DRB architecture and assembly: (a) relative kinematics on ground, rigid, 6-DOF FE, or parent DRB markers; (b) tree/cut-loop reduction ($375\to 119$ equations, Section~\ref{subsec:verif-flex}); (c) generation-stamped preorder window ($O(1)$ nominal lookup, isolated perturbations); (d) single-sweep seven-tuple RNEA tangent.}
  \label{fig:derived}
\end{figure}

A \emph{derived joint--body node} parameterizes body $B$ by $n_d\in\{0,1,2,3\}$ coordinates $\vq_B$ from an existing \emph{reference marker} $R$ on ground, a rigid body, a 6-DOF structural finite-element (FE) node, a modal carrier, or a parent DRB (Fig.~\ref{fig:derived}a). With inertial, reference, body, and center-of-mass frames $G,R,B,C$ ($\vA_R,\vA_B\in\mathrm{SO}(3)$ mapping $R,B$ to $G$) and relative joint motion $(\vx,\vD)\in\mathbb{R}^3\times\mathrm{SO}(3)$ in $R$, write $\vd=\vA_R\vx$, $\vu=\vA_R\dot{\vx}$, and $\vw=\vA_R\vomega_{\mathrm{rel}}$ (dots on relative vectors taken in $R$). World kinematics satisfy
\begin{equation}
  \begin{aligned}
    \vr_B &= \vr_R+\vd,\qquad \vA_B=\vA_R\vD,\qquad
    \vv_B = \vv_R+\vomega_R\times\vd+\vu,\\
    \va_B &= \va_R+\veps_R\times\vd+\vomega_R\times(\vomega_R\times\vd+2\vu)+\vA_R\ddot{\vx},\\
    \vomega_B &= \vomega_R+\vw,\qquad
    \veps_B = \veps_R+\vomega_R\times\vw+\vA_R\dot{\vomega}_{\mathrm{rel}}.
  \end{aligned}
  \label{eq:derived-relative-kinetic}
\end{equation}
A material marker $M$ fixed on $B$ at $(\vr_{M-B}^B,\vA_M^B)$ repeats Eq.~\eqref{eq:derived-relative-kinetic} with zero relative rates. Its Jacobians $\vG_M:=\partial\vv_M/\partial\dot{\vq}=\partial\vr_M/\partial\vq$ and $\vH'_M:=\partial\vomega_M/\partial\dot{\vq}$ shift upstream carrier blocks from $\vG_R$ to $\vG_R-\skw{\vr_M-\vr_R}\vH'_R$ while inheriting $\vH'_R$, and append each path column $c$ of world twist $\vS_c=[\vS_{w,c}\tr,\ \vS_{o,c}\tr]\tr$ at pivot $\vp_c$, projecting an external wrench $(\vF_M,\vT_M)$ by virtual work:
\begin{equation}
  \vG_{M,c}=\vS_{o,c}+\vS_{w,c}\times(\vr_M-\vp_c),\qquad
  \vH'_{M,c}=\vS_{w,c},\qquad
  \vQ^{\mathrm{ext}}=\vG_M\tr\vF_M+(\vH'_M)\tr\vT_M.
  \label{eq:drb-external}
\end{equation}
External elements request only their active path columns even across multi-tree containers. Projecting $m_i\va_{C_i}$ and Euler torque $\vn_i=\vA_{C_i}(\vJ_i^C\veps_{C_i}^C+\vomega_{C_i}^C\times\vJ_i^C\vomega_{C_i}^C)$ at $C_i$ forms inertial rows. For $N_b$ bodies and $N_u=\sum_k n_{d,k}$ unreduced columns reduced to $N_c$ coordinates $\vq_u$ on a root $R_0$ of size $m_0$,
\begin{equation}
  \vq^e=[\vq_u\tr,\ \vq_{R_0}\tr]\tr\in\mathbb{R}^{N_{\mathrm{el}}},\qquad
  N_{\mathrm{el}}=N_c+m_0,\qquad
  \vJ^e=\begin{bmatrix}\vJ_{uu}&\vJ_{u0}\\\vJ_{0u}&\vJ_{00}\end{bmatrix}.
  \label{eq:element-block}
\end{equation}
A 6-DOF structural FE node ($\vq_{R_0}=[\vr_0\tr,\ \vtheta_0\tr]\tr\in\mathbb{R}^6$) shares the exact marker kinematics and second-order rotation derivatives of a rigid carrier without virtual bodies \cite{bae2000virtual}.

\subsection{Three relative-joint parameterizations}\label{subsec:drb-joints}

Relative to a constant frame $R_J=(R,\vrho_B,\vA_{J0}^R)$ on $R$, three joint maps avoid dummy links:

\noindent\textbf{Constant-screw and multi-column PoE pairs.}\
Rigid welds ($n_d=0$) fold inertia statically. Revolute ($\theta$), prismatic ($s$), helical ($\theta$, pitch $p$, $\vS_{o,c}=p\vS_{w,c}$), 2-DOF universal, 2-DOF coaxial cylindrical (commuting cross products skipped), and 3-DOF planar ($\mathrm{SE}(2)$) pairs evaluate $\prod_{a=1}^{n_d}\exp(\vxi_a q_a)\in\mathrm{SE}(3)$ \cite{muller2018screw}, where each factor axis follows the preceding frame and $s$ or $p\theta$ updates the instantaneous pivot $\vp_c$.

\medskip\noindent\textbf{Principal-ball-rebased $\mathrm{SO}(3)$ spherical joint.}\
For $\vphi\in\mathfrak{so}(3)\cong\mathbb{R}^3$ ($\phi=\|\vphi\|_2$), $\vA_B^{R_J}=\exp(\skw{\vphi})$, $\vomega_{\mathrm{rel}}=\vH_{\mathrm{L}}(\vphi)\dot{\vphi}$, and $\veps_{\mathrm{rel}}=\vH_{\mathrm{L}}\ddot{\vphi}+\dot{\vH}_{\mathrm{L}}\dot{\vphi}$, where
\begin{equation}
  \begin{aligned}
    \vH_{\mathrm{L}}(\vphi) &= \vI_3+\frac{1-\cos\phi}{\phi^2}\skw{\vphi}+\frac{\phi-\sin\phi}{\phi^3}\skw{\vphi}^2,\\
    \vH_{\mathrm{L}}(\vphi)^{-1} &= \vI_3-\tfrac{1}{2}\skw{\vphi}+\left(\frac{1}{\phi^2}-\frac{\cot(\phi/2)}{2\phi}\right)\skw{\vphi}^2.
  \end{aligned}
  \label{eq:so3-left-jac}
\end{equation}
The quadratic scalar coefficient of $\vH_{\mathrm{L}}(\vphi)^{-1}$ evaluates smoothly to $1/\pi^2$ at $\phi=\pi$ (and via even Maclaurin series in $\phi^2$ near $\phi=0$), with $\det\vH_{\mathrm{L}}=\big(\sin(\phi/2)/(\phi/2)\big)^2\ge 4/\pi^2$ on $\{\|\vphi\|_2\le\pi\}$. Strictly between accepted steps, states with $\|\vphi_n^-\|_2>\pi$ shift by $2\pi\nu_n$, $\nu_n=-\lfloor(\|\vphi_n^-\|_2+\pi)/(2\pi)\rfloor$, onto $\{\|\vphi\|_2\le\pi\}$ with exact rate pullbacks ($\vH^+:=\vH_{\mathrm{L}}(\vphi_n^+)$):
\begin{equation}
  \begin{aligned}
    \vphi_n^+ &= \Psi_{\nu_n}(\vphi_n^-):=\left(1+\frac{2\pi\nu_n}{\|\vphi_n^-\|_2}\right)\vphi_n^-,\qquad
    \dot{\vphi}_n^+ = (\vH^+)^{-1}\vomega_{\mathrm{rel}}^-,\\
    \ddot{\vphi}_n^+ &= (\vH^+)^{-1}\Big(\veps_{\mathrm{rel}}^--\dot{\vH}_{\mathrm{L}}(\vphi_n^+,\dot{\vphi}_n^+)\dot{\vphi}_n^+\Big).
  \end{aligned}
  \label{eq:so3-rebase}
\end{equation}
Omitting the pullback causes a $200\%$ transverse angular-velocity jump past $\phi=\pi^+$. Order $k$ is retained only if all active slots $j=1,\ldots,k$ share nearest branch $\nu_{n-j}=\nu_n$ and clear $\{0,2\pi\}$ by $\delta_{\min}$, pulling back all slots via $\Psi_{\nu_n}$; otherwise BDF restarts at $k=1$ (Online Resource~1, Section~S1).

\medskip\noindent\textbf{Multiplier-free affine joint congruence.}\
Acyclic scalar relations $q_i=s_i^\star q_{\mathrm{pri}(i)}+b_i$ (excluding spherical triplets) resolve at initialization into $\vq_{\mathrm{full}}=\vP_{\mathrm{m}}\vq^e+\vb_{\mathrm{m}}$ (identity on $\vq_{R_0}$), eliminating coupler multipliers by
\begin{equation}
  \vQ_{\mathrm{red}}^e=\vP_{\mathrm{m}}\tr\vQ_{\mathrm{full}}^e,\qquad
  \vJ_{\mathrm{red}}^e=\vP_{\mathrm{m}}\tr\vJ_{\mathrm{full}}^e\vP_{\mathrm{m}}.
  \label{eq:mimic-congruence}
\end{equation}

\subsection{Cut-loop RRQR closure and six-component reaction recovery}\label{subsec:loops-qr}

Cutting one joint per cycle converts closed loops into DRB forests closed by host constraints (Fig.~\ref{fig:derived}b), cutting unknowns per tree pair by $90.9\%$ (1-DOF) and $66.7\%$ ($\mathrm{SO}(3)$). At consistent $t_0$, column-pivoted RRQR of $\vC_{\vq}(t_0)\tr$ retains the $r$ rows $\vC^{(r)}=(\vP^i)\tr\vC=\vzero$ with pivots above $20(n_q+m_h)\varepsilon_{\mathrm{mach}}\max_j\|(\vC_{\vq})_{j,:}\|_2$ \cite{chan1987rank,2011davisAlgorithm915SuiteSparseQR}. Even at constant rank $r=m_h-1$, a rotating unit left null vector $\vn(t)\in\ker(\vC_{\vq}(t)\tr)$ crossing $n_{j_{\mathrm{drop}}}(t)=0$ forces $\kappa_2(\vC_{\vq}^{(r)}(t))\ge\sigma_r(\vC_{\vq}(t))/\big(\sigma_1(\vC_{\vq}(t))\lvert n_{j_{\mathrm{drop}}}(t)\rvert\big)$ ($r\ge 2$) to spike \cite{gonzalez2016singular}; conditioning monitors can trigger repivoting, while two-sided length equilibration removes unit bias \cite{bauchau2009scaling} (Online Resource~1, Proposition~S1).

Cutting the tree at joint $k$ (pivot $\vp_k$, $\vf_i:=m_i(\va_{C_i}-\vg)$) recovers the parent-to-child reaction wrench $\vW_k^{\mathrm{react}}=[(\vF_k^{\mathrm{react}})\tr,\ (\vT_k^{\mathrm{react}})\tr]\tr$ from subtree $\mathcal{S}(k)$ balance:
\begin{equation}
  \begin{aligned}
    \vF_k^{\mathrm{react},G} &= \sum_{i\in\mathcal{S}(k)}\!\left[\vf_i-\sum_{\ell\in\mathcal{L}_{\mathrm{ext}}(i)}\vF_{i,\ell}^{\mathrm{ext}}\right],\\
    \vT_k^{\mathrm{react},G} &= \sum_{i\in\mathcal{S}(k)}\!\left[\vn_i+(\vr_{C_i}-\vp_k)\times\vf_i
      -\sum_{\ell\in\mathcal{L}_{\mathrm{ext}}(i)}\!\Big(\vT_{i,\ell}^{\mathrm{ext}}+(\vr_{M_{i,\ell}}-\vp_k)\times\vF_{i,\ell}^{\mathrm{ext}}\Big)\right],
  \end{aligned}
  \label{eq:drjoint-wrench}
\end{equation}
rotated into measurement marker $M_{\mathrm{rm}}$ by $\operatorname{blkdiag}(\vA_{M_{\mathrm{rm}}}\tr,\vA_{M_{\mathrm{rm}}}\tr)$, where $\mathcal{L}_{\mathrm{ext}}(i)$ collects external, contact, actuator, and cut-closure loads with partners outside $\mathcal{S}(k)$. Two-marker loads internal to $\mathcal{S}(k)$ cancel under full internal wrench balance (zero net force and moment about a common point). With two-marker actuators in $\mathcal{L}_{\mathrm{ext}}$, passive free axes satisfy $(\vS_{w,k})\tr\vT_k^{\mathrm{react},G}+(\vS_{o,k})\tr\vF_k^{\mathrm{react},G}=0$, while redundant-loop components depend on the retained subset unless compliance is modeled \cite{2005wojtyraJointReactionForces,fraczekUniqueSolvabilityDirect2011}.

\section{State-consistent preorder locality and single-sweep analytical RNEA}\label{sec:assembly}

\subsection{State-consistent preorder kinematic window and perturbation isolation}\label{subsec:asm-cache}

During a Newton step, one element may query a body at the nominal trial state, perturb an upstream coordinate for local differentiation, and query the nominal state again. Index-only caching contaminates the third call, whereas checking $(q_a,\dot{q}_a,\ddot{q}_a)_{a\preceq M}$ on every call costs $\Theta(d_M)$ per query ($\Omega(N_b^2)$ for $\Theta(N_b)$ chain loads). Numbering bodies in depth-first preorder maps each subtree $\mathcal{S}(k)$ onto $[k,\ k+\lvert\mathcal{S}(k)\rvert-1]$ (Fig.~\ref{fig:derived}c). The host stamps each immutable nominal state $\vy_{\mathrm{state}}=(t,\vy,\dot{\vy},\ddot{\vy})$ with a generation token (invalidated on iterate updates, step rejections, BDF step/order changes, or $\mathrm{SO}(3)$ rebases). The first nominal query populates a flat window with body kinematics~\eqref{eq:derived-relative-kinetic}, twists $\vS_c$, and root Jacobians. Perturbed copies carry separate evaluation contexts even when storage is reused, so the guard compares tokens in $O(1)$ time without scanning state arrays and routes perturbed calls ($\vy_{\mathrm{loc}}\ne\vy_{\mathrm{state}}$) to a disjoint state-keyed recursion.

\begin{proposition}[Bitwise equivalence, perturbation isolation, and linear query complexity]\label{prop:preorder-locality}
Assume deterministic IEEE-754 evaluation with identical input bits, rounding, precision, fused-multiply-add contraction settings, and instruction order within each local recurrence, with associative fast-math disabled. For a derived tree $\mathcal{T}$ of $N_b$ bodies and $N_u$ unreduced columns queried by $L$ nominal marker requests at depths $\{d_{M_\ell}\}_{\ell=1}^L$ (including the base):
\begin{enumerate}
\item \emph{(Bitwise equivalence and perturbation isolation)} Nominal poses, velocities, accelerations, and twists read from the window agree bit for bit with direct uncached recursion, and no perturbed call ($\vy_{\mathrm{loc}}\ne\vy_{\mathrm{state}}$) can read or overwrite a nominal window slot.
\item \emph{(Asymptotic query reduction)} Including one tree sweep, replacing ancestor-key validation by generation-guarded preorder reads lowers $L$ nominal marker pose/rate queries from $\Theta(N_b+N_u+\sum_{\ell=1}^L d_{M_\ell})$ (and $\Theta(\sum_{\ell=1}^L d_{M_\ell})$ uncached) to $\Theta(N_b+N_u+L)$. For bounded root and joint sizes, materializing full path Jacobians $\vG_{M_\ell}$ drops from $\Theta(\sum_{\ell=1}^L d_{M_\ell}^2)$ uncached to the output-size bound $\Theta(N_b+N_u+\sum_{\ell=1}^L d_{M_\ell})$.
\end{enumerate}
\end{proposition}
\begin{proof}
Because $\pi(k)<k$ in preorder and root inputs match, induction along $\mathcal{T}$ shows that each slot receives the exact operands of recursive descent to $R_0$, so Eq.~\eqref{eq:derived-relative-kinetic} and constant marker offsets produce identical bits regardless of sibling order, while token mismatch isolates perturbed calls in disjoint storage, proving~(1). The sweep writes each body and column once in $\Theta(N_b+N_u)$, and each nominal pose/rate query reads one slot in $O(1)$ (matching $\Omega(N_b+N_u+L)$), whereas ancestor-key validation inspects $d_{M_\ell}$ entries per query and full Jacobians copy $d_{M_\ell}$ stored twists, proving~(2).
\end{proof}

\subsection{Moving-point spatial composite seven-tuple and single-sweep RNEA tangent}\label{subsec:asm-tangent}

\noindent\textbf{Gravity-fused $O(N_b)$ RNEA residual and target tangent.}\
Let $\vQ^e=[(\vQ_u^e)\tr,\ (\vQ_{R_0}^e)\tr]\tr$ be the inertial minus uniform-gravity residual (external loads and closures assemble separate tangents). Fusing gravity into $\vf_i=m_i(\va_{C_i}-\vg)$ and $\vn_i=\vI_i^{\mathrm{cm}}\veps_i+\vomega_i\times(\vI_i^{\mathrm{cm}}\vomega_i)$ ($\vI_i^{\mathrm{cm}}:=\vA_{C_i}\vJ_i^C\vA_{C_i}\tr$), one forward and one reverse pass project descendant wrenches $(\vF_c,\vM_c)$ at pivot $\vp_c$ onto scaled twists $\vS_c=s_c^\star[\vz_{w,c}\tr,\ \vz_{o,c}\tr]\tr$ ($s_c^\star=1,\mathrm{pri}(c)=c$ if uncoupled) in $O(N_b+N_u+m_0)$ operations \cite{rodriguez2004recursive,featherstone2008rigid} (Online Resource~1, Algorithm~S2):
\begin{equation}
  Q_{\mathrm{pri}(c)}^e \mathrel{+}= \vS_{w,c}\tr\vM_c + \vS_{o,c}\tr\vF_c,\qquad
  \vQ_{R_0}^e = \vG_{R_0}\tr\vF_0 + (\vH'_{R_0})\tr\vM_0.
  \label{eq:rnea-proj}
\end{equation}
With $d_c$ counting unreduced columns on the inclusive root-to-$c$ path ($d_u:=\max_c d_c$), BDF assembly requires
\begin{equation}
  \vJ^e=c_q\frac{\partial\vQ^e}{\partial\vq^e}+c_v\frac{\partial\vQ^e}{\partial\dot{\vq}^e}+c_a\frac{\partial\vQ^e}{\partial\ddot{\vq}^e}\in\mathbb{R}^{N_{\mathrm{el}}\times N_{\mathrm{el}}},\qquad
  (c_q,c_v,c_a)=(1,\alpha,\alpha^2).
  \label{eq:asm-element-jac}
\end{equation}

\medskip\noindent\textbf{Moving-point composite seven-tuple and shift operator.}\
Because perturbing column $c$ imparts a common instantaneous rigid motion to $\mathcal{S}(c)$, subtree quantities are resolved in world axes $G$ about a moving reference point $O=(\vp_O,\vv_O,\va_O)$. With $\vr_{i,O}:=\vr_{C_i}-\vp_O$, $\vv_{i,O}:=\vv_{C_i}-\vv_O$, and $\va_{i,O}:=\va_{C_i}-\va_O$, define the \emph{moving-point spatial composite seven-tuple}
\begin{equation}
  \mathcal{C}_O(\mathcal{S})=\left(m^{\Sigma},\ \vh_O^{\Sigma},\ \vI_O^{\Sigma},\ \vp_{\mathrm{rel},O}^{\Sigma},\ \vB_O^{\Sigma},\ \vF_{r,O}^{\Sigma},\ \vM_{r,O}^{\Sigma}\right)
  \label{eq:comp-7tuple}
\end{equation}
over $i\in\mathcal{S}$ by $m^{\Sigma}=\sum_i m_i$, $\vh_O^{\Sigma}=\sum_i m_i\vr_{i,O}$, $\vp_{\mathrm{rel},O}^{\Sigma}=\sum_i m_i\vv_{i,O}$, $\vF_{r,O}^{\Sigma}=\sum_i m_i\va_{i,O}$, $\vM_{r,O}^{\Sigma}=\sum_i(\vn_i+\vr_{i,O}\times m_i\va_{i,O})$, and
\begin{equation*}
  \begin{aligned}
    \vI_O^{\Sigma} &= \sum_{i\in\mathcal{S}}\Big[\vI_i^{\mathrm{cm}}+m_i\!\left(\|\vr_{i,O}\|_2^2\vI_3-\vr_{i,O}\vr_{i,O}\tr\right)\Big],\\
    \vB_O^{\Sigma} &= \sum_{i\in\mathcal{S}}\Big[2\skw{\vomega_i}\vI_i^{\mathrm{cm}}-\operatorname{tr}(\vI_i^{\mathrm{cm}})\skw{\vomega_i}-2m_i\skw{\vr_{i,O}}\skw{\vv_{i,O}}\Big],
  \end{aligned}
\end{equation*}
where $\vB_O^{\Sigma}$ uses $\skw{\vI\vomega}+\vI\skw{\vomega}+\skw{\vomega}\vI=\operatorname{tr}(\vI)\skw{\vomega}$, and excluding $(\va_O,\vg)$ preserves structural zeros ($\vF_O=\vF_{r,O}^{\Sigma}+m^{\Sigma}\vg_{\mathrm{eff},O}$, $\vM_O=\vM_{r,O}^{\Sigma}+\vh_O^{\Sigma}\times\vg_{\mathrm{eff},O}$, $\vg_{\mathrm{eff},O}:=\va_O-\vgamma$, $\vgamma=\vg$). Shifting $\mathcal{C}_L$ from $L$ to $U$ across $(\vd,\Delta\vv,\Delta\va):=(\vp_L-\vp_U,\vv_L-\vv_U,\va_L-\va_U)$ obeys the $O(1)$ parallel-axis operator $\mathcal{C}_U=\mathcal{S}_{\vd,\Delta\vv,\Delta\va}(\mathcal{C}_L)$:
\begin{equation}
  \left\{\begin{aligned}
    m_U^{\Sigma} &= m_L^{\Sigma},\qquad
    \vh_U^{\Sigma} = \vh_L^{\Sigma}+m_L^{\Sigma}\vd,\\
    \vp_{\mathrm{rel},U}^{\Sigma} &= \vp_{\mathrm{rel},L}^{\Sigma}+m_L^{\Sigma}\Delta\vv,\qquad
    \vF_{r,U}^{\Sigma} = \vF_{r,L}^{\Sigma}+m_L^{\Sigma}\Delta\va,\\
    \vI_U^{\Sigma} &= \vI_L^{\Sigma}-\vd(\vh_U^{\Sigma})\tr-\vh_L^{\Sigma}\vd\tr+\big((\vh_L^{\Sigma}+\vh_U^{\Sigma})\tr\vd\big)\vI_3,\\
    \vB_U^{\Sigma} &= \vB_L^{\Sigma}-2\Big(\Delta\vv(\vh_L^{\Sigma})\tr+\vp_{\mathrm{rel},U}^{\Sigma}\vd\tr\Big)+2\big((\vh_L^{\Sigma})\tr\Delta\vv+\vd\tr\vp_{\mathrm{rel},U}^{\Sigma}\big)\vI_3,\\
    \vM_{r,U}^{\Sigma} &= \vM_{r,L}^{\Sigma}+\vh_L^{\Sigma}\times\Delta\va+\vd\times\vF_{r,U}^{\Sigma}.
  \end{aligned}\right.
  \label{eq:shift-comp}
\end{equation}

\medskip\noindent\textbf{Column seeds, single-body variations, contractions, and climb.}\
In the forward pass, each scalar screw column $c$ with entry state $(\vomega_{\mathrm{in},c},\veps_{\mathrm{in},c},\vg_{\mathrm{eff},c}=\va_{\mathrm{in},c}-\vgamma)$ and scaled twist $\vS_c=s_c^\star[\vz_{w,c}\tr,\ \vz_{o,c}\tr]\tr$ forms
\begin{equation}
  \left\{\begin{aligned}
    \dot{\vS}_{w,c} &= \vomega_{\mathrm{in},c}\times\vS_{w,c},\qquad
    \dot{\vS}_{o,c} = \vomega_{\mathrm{in},c}\times\vS_{o,c},\qquad
    \vY_{w,c} = c_q\dot{\vS}_{w,c}+c_v\vS_{w,c},\\
    \vX_{w,c} &= c_q\!\left(\veps_{\mathrm{in},c}\times\vS_{w,c}+\vomega_{\mathrm{in},c}\times\dot{\vS}_{w,c}\right)+2c_v\dot{\vS}_{w,c}+c_a\vS_{w,c},\\
    \vX_{o,c} &= c_q\!\left(\veps_{\mathrm{in},c}\times\vS_{o,c}+\vomega_{\mathrm{in},c}\times\dot{\vS}_{o,c}\right)+2c_v\dot{\vS}_{o,c}+c_a\vS_{o,c},\\
    \vX_{v,c} &= c_q\!\left(\vg_{\mathrm{eff},c}\times\vS_{w,c}\right)+\vX_{o,c}.
  \end{aligned}\right.
  \label{eq:col-seeds}
\end{equation}
For columns $b\in\{1,2,3\}$ of an $\mathrm{SO}(3)$ spherical joint $k$ at $\vp_k$ ($\vS_{w,c}=\vA_{R_J}\vH_{\mathrm{L}}(\vphi)\ve_b$, $\vS_{o,c}=\vzero$), differentiating $\vomega_{\mathrm{out},k}=\vomega_{\mathrm{in},k}+\vA_{R_J}\vomega_{\mathrm{rel},k}$ and $\veps_{\mathrm{out},k}=\veps_{\mathrm{in},k}+\vA_{R_J}\veps_{\mathrm{rel},k}+\vomega_{\mathrm{in},k}\times(\vA_{R_J}\vomega_{\mathrm{rel},k})$ along $(c_q,c_v,c_a)$ at fixed parent entry state gives
\begin{equation}
  \delta\vomega_{\mathrm{out},c}=\vA_{R_J}\delta\vomega_{\mathrm{rel},c},\qquad
  \delta\veps_{\mathrm{out},c}=\vA_{R_J}\delta\veps_{\mathrm{rel},c}+\vomega_{\mathrm{in},k}\times\delta\vomega_{\mathrm{out},c},
  \label{eq:so3-moving-parent}
\end{equation}
with $(\delta\vomega_{\mathrm{rel},c},\delta\veps_{\mathrm{rel},c})$ from Online Resource~1, Section~S1, setting $\vY_{w,c}=\delta\vomega_{\mathrm{out},c}-c_q\vS_{w,c}\times\vomega_{\mathrm{out},k}$, $\vX_{w,c}=\delta\veps_{\mathrm{out},c}-\vY_{w,c}\times\vomega_{\mathrm{out},k}-c_q\vS_{w,c}\times\veps_{\mathrm{out},k}$, $\vX_{o,c}=\vzero$, and $\vX_{v,c}=c_q(\vg_{\mathrm{eff},k}\times\vS_{w,c})$. Under a unit perturbation of column $c$, each body $b\in\mathcal{S}(c)$ undergoes relative variations about $\vp_c$ ($\vr_{b,\vp_c}:=\vr_{C_b}-\vp_c$):
\begin{equation}
  \left\{\begin{aligned}
    \delta\vr_{b,\vp_c} &= c_q(\vS_{w,c}\times\vr_{b,\vp_c}+\vS_{o,c}),\qquad
    \delta\vomega_b = c_q\vS_{w,c}\times\vomega_b+\vY_{w,c},\\
    \delta\veps_b &= c_q\vS_{w,c}\times\veps_b+\vY_{w,c}\times\vomega_b+\vX_{w,c},\\
    \delta\va_{b,\vp_c} &= c_q\vS_{w,c}\times\va_{b,\vp_c}+2\vY_{w,c}\times\vv_{b,\vp_c}+\vX_{w,c}\times\vr_{b,\vp_c}+\vX_{o,c},\\
    \delta\vn_b &= c_q\vS_{w,c}\times\vn_b+\vI_b^{\mathrm{cm}}\vX_{w,c}+\big(2\skw{\vomega_b}\vI_b^{\mathrm{cm}}-\operatorname{tr}(\vI_b^{\mathrm{cm}})\skw{\vomega_b}\big)\vY_{w,c}.
  \end{aligned}\right.
  \label{eq:single-body-var}
\end{equation}
After shifting $\mathcal{C}_c$ to $\vp_c$, summing Eq.~\eqref{eq:single-body-var} over $b\in\mathcal{S}(c)$ yields five $O(1)$ contractions:
\begin{equation}
  \left\{\begin{aligned}
    \vU_{v,c} &= m_c^{\Sigma}\vS_{o,c}-\vh_c^{\Sigma}\times\vS_{w,c},\qquad
    \vU_{w,c} = \vI_c^{\Sigma}\vS_{w,c}+\vh_c^{\Sigma}\times\vS_{o,c},\\
    \vW_{w,c} &= (\vB_c^{\Sigma})\tr\vS_{w,c}+2\vp_{\mathrm{rel},c}^{\Sigma}\times\vS_{o,c},\\
    \vG_{f,c} &= c_q\!\left(\vS_{w,c}\times\vF_{r,c}^{\Sigma}\right)+m_c^{\Sigma}\vX_{o,c}-\vh_c^{\Sigma}\times\vX_{w,c}-2\vp_{\mathrm{rel},c}^{\Sigma}\times\vY_{w,c},\\
    \vG_{n,c} &= c_q\!\left(\vS_{w,c}\times\vM_{r,c}^{\Sigma}+\vS_{o,c}\times\vF_{r,c}^{\Sigma}-\vg_{\mathrm{eff},c}\times\vU_{v,c}\right)\\
              &\quad +\vI_c^{\Sigma}\vX_{w,c}+\vh_c^{\Sigma}\times\vX_{o,c}+\vB_c^{\Sigma}\vY_{w,c}.
  \end{aligned}\right.
  \label{eq:col-contract}
\end{equation}
For a stationary-entry slider under gravity ($\vS_{w,c}=\vzero$), $-c_q\vg_{\mathrm{eff},c}\times\vU_{v,c}=+c_q m_c^{\Sigma}\vg\times\vS_{o,c}$ supplies the sliding-arm gravity stiffness. Climbing from $i$ toward $R_0$ across $(\vd,\Delta\vv)$ holds $(\vU_{v,i},\vG_{f,i})$ fixed and updates
\begin{equation}
  \vU_w\leftarrow\vU_w+\vd\times\vU_{v,i},\qquad
  \vW_w\leftarrow\vW_w+2\Delta\vv\times\vU_{v,i},\qquad
  \vG_n\leftarrow\vG_n+\vd\times\vG_{f,i},
  \label{eq:upward-climb}
\end{equation}
accumulating both pair orientations into reduced indices at each ancestor $j$ (including $j=i$ for scalar screws):
\begin{equation}
  \begin{aligned}
    \Delta J^e_{\mathrm{pri}(i),\mathrm{pri}(j)} &= \vX_{w,j}\tr\vU_w+\vX_{v,j}\tr\vU_{v,i}+\vY_{w,j}\tr\vW_w \qquad (i\succeq j),\\
    \Delta J^e_{\mathrm{pri}(j),\mathrm{pri}(i)} &= \vS_{w,j}\tr\vG_n+\vS_{o,j}\tr\vG_{f,i} \qquad (j\prec i).
  \end{aligned}
  \label{eq:pair-entry}
\end{equation}
For a spherical joint $k$ (columns $c_1,c_2,c_3$, $\vM_k=\vM_{r,k}^{\Sigma}+\vh_k^{\Sigma}\times\vg_{\mathrm{eff},k}$), all nine intra-joint entries are replaced at $\vp_k$ by
\begin{equation}
  J^e_{\mathrm{pri}(c_a),\mathrm{pri}(c_b)} = \vS_{w,c_a}\tr\vG_{n,c_b}
  + c_q\big(\mathrm{D}\vH_{\mathrm{L}}(\vphi)[\ve_b]\ve_a\big)\tr\vA_{R_J}\tr\vM_k,
  \label{eq:spherical-block}
\end{equation}
followed by one transport across the parent offset before climbing strict ancestors (Online Resource~1, Algorithm~S1).

\begin{proposition}[Exactness and complexity of single-sweep moving-point RNEA linearization]\label{prop:rnea-tangent}
For a smooth configuration of a derived tree $\mathcal{T}$ of $N_b$ bodies and $N_u$ unreduced columns of Section~\ref{subsec:drb-joints} ($\|\vphi_k\|_2<2\pi$, constant affine map $\vP_{\mathrm{m}}\in\mathbb{R}^{N_u\times N_c}$) on ground ($m_0=0$), an upstream DRB, or a 6-DOF rigid or structural FE node ($m_0=6$, $\|\vtheta_0\|_2<2\pi$), and any ray $(c_q,c_v,c_a)\in\mathbb{R}^3$:
\begin{enumerate}
\item One forward pass~\eqref{eq:col-seeds}--\eqref{eq:so3-moving-parent} and one reverse pass~\eqref{eq:shift-comp}, \eqref{eq:col-contract}, followed by path products~\eqref{eq:upward-climb}--\eqref{eq:pair-entry}, spherical blocks~\eqref{eq:spherical-block}, and root projection~\eqref{eq:root-second-order}--\eqref{eq:root-geom-stiff}, assemble the exact tangent~\eqref{eq:asm-element-jac} in reduced coordinates.
\item After static weld folding, the tangent kernel executes in
\begin{equation}
  O\!\left(N_b+\sum_{c=1}^{N_u}d_c+m_0 N_u+m_0^2\right)
  \subseteq O\!\big((d_u+m_0)N_u+m_0^2\big)
  \label{eq:asm-cost}
\end{equation}
operations per tree and $\sum_r O\big((d_{u,r}+m_{0,r})N_{u,r}+m_{0,r}^2\big)$ across a forest, separate from $O(N_{\mathrm{el}}^2)$ dense buffer scatter.
\end{enumerate}
\end{proposition}
\begin{proof}
\emph{Single-body variations.}
For an uncoupled column $c$ ($s_c^\star=1$, $\vw=\vS_{w,c}$, $\vu=\vS_{o,c}$, $\veta=c_q\vw$) with fixed input, $\delta\vr_{b,\vp_c}=\veta\times\vr_{b,\vp_c}+c_q\vu$, and differentiating the rotating screw along $(c_q,c_v,c_a)$ (or solving Eq.~\eqref{eq:so3-moving-parent}) gives jets $(\vY_{w,c},\vX_{w,c})$ and the kinematic lines of Eq.~\eqref{eq:single-body-var} via $\delta\vA_{C_b}=\skw{\veta}\vA_{C_b}$. Using the commutator $\delta\vI_b^{\mathrm{cm}}=[\skw{\veta},\vI_b^{\mathrm{cm}}]$ in $\vn_b=\vI_b^{\mathrm{cm}}\veps_b+\vomega_b\times(\vI_b^{\mathrm{cm}}\vomega_b)$ collects corotational terms into $\veta\times\vn_b$ and leaves $(-\vI_b^{\mathrm{cm}}\skw{\vomega_b}-\skw{\vI_b^{\mathrm{cm}}\vomega_b}+\skw{\vomega_b}\vI_b^{\mathrm{cm}})\vY_{w,c}$, which the trace identity reduces to $\delta\vn_b$ in Eq.~\eqref{eq:single-body-var}.

\emph{Point shift and upper triangle.}
Replacing $(\vr_{b,L},\vv_{b,L},\va_{b,L})$ by $(\vr_{b,L}+\vd,\vv_{b,L}+\Delta\vv,\va_{b,L}+\Delta\va)$ in Eq.~\eqref{eq:comp-7tuple} shifts the mixed sum by $-2(\skw{\vh_L^{\Sigma}}\skw{\Delta\vv}+\skw{\vd}\skw{\vp_{\mathrm{rel},U}^{\Sigma}})$; $\skw{\vx}\skw{\vy}=\vy\vx\tr-(\vx\tr\vy)\vI_3$ yields Eq.~\eqref{eq:shift-comp}, so reverse induction is independent of intermediate points. Summing $m_b\delta\va_{b,\vp_c}$ and $\delta\vn_b+\vr_{b,\vp_c}\times m_b\delta\va_{b,\vp_c}+\delta\vr_{b,\vp_c}\times m_b(\va_{b,\vp_c}+\vg_{\mathrm{eff},c})$ yields $(\vG_{f,c},\vG_{n,c})$ in Eq.~\eqref{eq:col-contract}. Fixed strict-ancestor twists add $\vd\times\vG_{f,i}$ on transport, proving the upper entry of Eq.~\eqref{eq:pair-entry}, while differentiating the spherical test axis yields Eq.~\eqref{eq:spherical-block}.

\emph{Lower-triangular dual orientation.}
Perturb ancestor $j\preceq i$ and test $i$ with $\vt_b=\vS_{o,i}+\vS_{w,i}\times\vr_{b,\vp_i}$ on $b\in\mathcal{S}(i)$. Convected rotation $\veta_j=c_q\vS_{w,j}$ cancels between test twist and wrench, leaving $\delta_j\va_{C_b}-\veta_j\times(\va_{C_b}-\vgamma)=\vX_{v,j}+\vX_{w,j}\times\vr_{b,\vp_j}+2\vY_{w,j}\times\vv_{b,\vp_j}$. At coincident origins ($\vp_j=\vp_i$), the coefficients of $(\vX_{v,j},\vX_{w,j},\vY_{w,j})$ are
\begin{equation*}
  \begin{aligned}
    &\sum_{b\in\mathcal{S}(i)}\!m_b\vt_b=\vU_{v,i},\qquad
     \sum_{b\in\mathcal{S}(i)}\!\big(\vI_b^{\mathrm{cm}}\vS_{w,i}+\vr_{b,\vp_i}\times m_b\vt_b\big)=\vU_{w,i},\\
    &\sum_{b\in\mathcal{S}(i)}\!\Big[\big(2\skw{\vomega_b}\vI_b^{\mathrm{cm}}-\operatorname{tr}(\vI_b^{\mathrm{cm}})\skw{\vomega_b}\big)\tr\vS_{w,i}+2\vv_{b,\vp_i}\times m_b\vt_b\Big]=\vW_{w,i}.
  \end{aligned}
\end{equation*}
Shifting $\vp_i$ to $\vp_j$ adds $\vd\times\vU_{v,i}$ and $2\Delta\vv\times\vU_{v,i}$, proving Eq.~\eqref{eq:upward-climb} and the lower entry of Eq.~\eqref{eq:pair-entry} (including $j=i$ for scalar screws); disjoint branches have zero mutual derivatives.

\emph{Moving root, congruence, and complexity.}
For a 6-DOF root trial with rotation increment $\veta=\delta\vtheta_r$ and origin acceleration $\delta\va_r$ at $\vr_{R_0}$, setting $\vmu_{w,r}=\delta\vomega_r-\veta\times\vomega_{R_0}$ and $\vnu_{w,r}=\delta\veps_r-\veta\times\veps_{R_0}-\vmu_{w,r}\times\vomega_{R_0}$ pairs $\vU_{v,i}$ with $\vnu_{v,r}=\delta\va_r-\veta\times\vg_{\mathrm{eff},R_0}$ because $\vr_{R_0}$ moves with the root, and yields $\delta\vM_0=\veta\times\vM_{r,0}^{\Sigma}+\vg_{\mathrm{eff},R_0}\times(\vh_0^{\Sigma}\times\veta)+\vh_0^{\Sigma}\times\delta\va_r+\vI_0^{\Sigma}\vnu_{w,r}+\vB_0^{\Sigma}\vmu_{w,r}$ since $\delta\vh_0^{\Sigma}=\veta\times\vh_0^{\Sigma}$; the product rule on $\vQ_{R_0}^e$ gives Eqs.~\eqref{eq:root-second-order}--\eqref{eq:root-geom-stiff}. Scaling twists by $s_c^\star$ and summing into $(\mathrm{pri}(i),\mathrm{pri}(j))$ (both orientations when indices coincide) evaluates $\vP_{\mathrm{m}}\tr\vJ_{\mathrm{full}}^e\vP_{\mathrm{m}}$, proving~(1). Bounded per-body/column sweeps, $\sum_c d_c$ pair products, $O(m_0 N_u+m_0^2)$ root work, and weld folding ($N_b\le N_u$) establish~(2).
\end{proof}

\subsection{Six-DOF eccentric root stiffness, moving-marker derivatives, and scope}\label{subsec:asm-ad}

For a root marker $R_0$ at local offset $\vrho_{R_0}$ on a 6-DOF rigid or structural FE node $\vq_{R_0}=[\vr_0\tr,\ \vtheta_0\tr]\tr\in\mathbb{R}^6$, let $\vr_{\mathrm{off}}:=\vA_0(\vtheta_0)\vrho_{R_0}$, $\vG_{R_0}=[\vI_3,\ -\skw{\vr_{\mathrm{off}}}\vH_{\mathrm{L}}(\vtheta_0)]$, and $\vH'_{R_0}=[\vzero,\ \vH_{\mathrm{L}}(\vtheta_0)]$. Transported $(\vG_{f,i},\vG_n)$ project onto root rows via $(\vG_{R_0},\vH'_{R_0})$, while $(\vU_{v,i},\vU_{w,i}^{(R_0)},\vW_{w,i}^{(R_0)})$ contract with the six root seeds $(\vnu_{v,r},\vnu_{w,r},\vmu_{w,r})$ (Online Resource~1, Section~S2). Differentiating $\vQ_{R_0}^e=\vG_{R_0}\tr\vF_0+(\vH'_{R_0})\tr\vM_0$ ($\vF_0=\vF_{r,0}^{\Sigma}+m_0^{\Sigma}\vg_{\mathrm{eff},R_0}$, $\vM_0=\vM_{r,0}^{\Sigma}+\vh_0^{\Sigma}\times\vg_{\mathrm{eff},R_0}$) adds the second-order geometric stiffness:
\begin{equation}
  \delta_{\vq_{R_0}}\vQ_{R_0}^e = \vG_{R_0}\tr\delta\vF_0 + (\vH'_{R_0})\tr\delta\vM_0
  + \left(\frac{\partial\vG_{R_0}}{\partial\vq_{R_0}}\delta\vq_{R_0}\right)\tr\vF_0
  + \left(\frac{\partial\vH'_{R_0}}{\partial\vq_{R_0}}\delta\vq_{R_0}\right)\tr\vM_0,
  \label{eq:root-second-order}
\end{equation}
whose geometric terms vanish on rows $1\text{--}3$ and evaluate on rotational rows $3+a$ ($a=1,2,3$, $\delta\vtheta_r:=\vH_{\mathrm{L}}(\vtheta_0)\delta\vtheta_{0,r}$) as
\begin{equation}
  \begin{aligned}
    \big(\vK_{\mathrm{geom},r}^{(0)}\big)_{3+a}
    &= \big(\mathrm{D}\vH_{\mathrm{L}}(\vtheta_0)[\delta\vtheta_{0,r}]\ve_a\big)\tr\big(\vM_0+\vr_{\mathrm{off}}\times\vF_0\big)\\
    &\quad + \big(\vH_{\mathrm{L}}(\vtheta_0)\ve_a\big)\tr\Big((\delta\vtheta_r\times\vr_{\mathrm{off}})\times\vF_0\Big).
  \end{aligned}
  \label{eq:root-geom-stiff}
\end{equation}

Velocity-dependent loads $\vF_M(\vr_M,\vA_M,\vv_M,\vomega_M)$ projected via Eq.~\eqref{eq:drb-external} require $\partial\vomega_M/\partial q_b$ and $\partial\vv_M/\partial q_b$ across ancestors $b\preceq M$ ($\vS_b=[\vw_b\tr,\ \vu_b\tr]\tr$ at $\vp_b$). For material point $M$, $\partial\vv_M/\partial q_b=\frac{\mathrm{d}}{\mathrm{d}t}\vG_{M,b}$ yields (Online Resource~1, Section~S1)
\begin{equation}
  \left\{\begin{aligned}
    \frac{\partial\vomega_M}{\partial q_b} &= \vw_b\times(\vomega_M-\vomega_b),\\
    \frac{\partial\vv_M}{\partial q_b} &= \vw_b\times\Big(\vv_M-\vv_b-\vomega_b\times(\vr_M-\vp_b)\Big)+\vomega_b\times\Big(\vw_b\times(\vr_M-\vp_b)+\vu_b\Big),
  \end{aligned}\right.
  \label{eq:marker-dvdq}
\end{equation}
retaining $\vomega_b\times\vu_b$ on rotating-parent sliders; for an $\mathrm{SO}(3)$ spherical joint $k$, Eq.~\eqref{eq:marker-dvdq} uses the exit state and adds $\delta_b\vomega_{\mathrm{rel}}=\vA_{R_J}(\mathrm{D}\vH_{\mathrm{L}}(\vphi)[\ve_b])\dot{\vphi}$ and $\delta_b\vomega_{\mathrm{rel}}\times(\vr_M-\vp_k)$, feeding sparse forward-mode AD \cite{griewank2008evaluating,callejo2014ad}. Analytical tangents cover PoE, helical, rebased $\mathrm{SO}(3)$, and affine forests on ground, DRB, 6-DOF rigid, or 6-DOF FE roots, while modal/quaternion carriers, floating-marker chains, non-smooth kinks, and legacy FD rolling elements divert safely to isolated numerical differences (Proposition~\ref{prop:preorder-locality}).

The spatial-algebraic identities, $\mathrm{SO}(3)$ directional derivatives and principal-ball pullback relations, and seven-tuple shift and contraction equalities of Sections~\ref{sec:drb} and~\ref{sec:assembly} have been machine-checked without custom axioms in Lean~4 (\texttt{Mathlib} v4.36.0). Online Resource~1, Section~S3, summarizes the checked identities in \texttt{P04LeanVerify}.

\section{Verification on rigid--flexible and spatial mechanisms}\label{sec:verification}

All simulations in Sections~\ref{sec:verification}--\ref{sec:applications} run single-threaded on one Intel Core Ultra~7 265KF workstation with one frozen binary. Global-coordinate (GC) bodies and constraints also use analytical tangents, and both formulations reuse symbolic sparse direct LU while sparsity is fixed. Runtimes are five-run medians after warm-up (three-run medians in the $1.0\,\mathrm{s}$ sweep of Section~\ref{subsec:perf-ladder}) from internal timers for Jacobian assembly ($T_A$, per call $t_A$), residual evaluation ($T_b,t_b$), linear solve ($T_s,t_s$), and total integration time ($T$, including step/order control, history updates, norms, and buffering). Trajectory deviation from GC reference $y_i$ over $N_s$ samples and analytical derivative block error against central differences ($\delta=10^{-6}$) use
\begin{equation}
  \mathrm{NRMSD}=\frac{1}{y_{\max}-y_{\min}}\sqrt{\frac{1}{N_s}\sum_{i=1}^{N_s}\left(y_i-\hat{y}_i\right)^2},\qquad
  e_{\max}=\frac{\max_{i,j}\lvert B_{ij}^{\mathrm{an}}-B_{ij}^{\mathrm{cd}}\rvert}{\max_{i,j}\lvert B_{ij}^{\mathrm{cd}}\rvert}.
  \label{eq:rmsd}
\end{equation}

\subsection{Operator-level derivative audits and generalized spatial joints}\label{subsec:verif-frontier}

Six spatial mechanisms verify the individual operators of Sections~\ref{sec:drb}--\ref{sec:assembly} (Table~\ref{tab:frontier}; parameters in Online Resource~1, Table~S5), auditing $(\partial_{\vq},\partial_{\dot{\vq}},\partial_{\ddot{\vq}})$, gravity tangents, and marker partials~\eqref{eq:marker-dvdq} separately so large $\alpha^2$ cannot mask position errors.

\begin{table}[!tb]
  \centering
  \caption{Operator-level verification of skewed prismatic shifts, eccentric 6-DOF roots, multi-column PoE and rebased $\mathrm{SO}(3)$ joints, affine congruence, and eliminated 6-D reaction recovery (single thread, five-run medians; It.: Newton solves under analytical vs.\ FD tangents; specs in Online Resource~1, Table~S5).}
  \label{tab:frontier}
  \fontsize{7bp}{8.4bp}\selectfont\setlength{\tabcolsep}{1.15pt}
  \begin{tabular}{@{}>{\raggedright\arraybackslash}p{1.94cm}>{\raggedright\arraybackslash}p{2.08cm}rr@{\hspace{3pt}}>{\raggedright\arraybackslash}p{1.78cm}>{\raggedright\arraybackslash}p{1.78cm}>{\raggedright\arraybackslash}p{1.84cm}@{}}
    \toprule
    Benchmark & Verified operator & Dim. & nnz & Runtime / gain & Accuracy / conv. & $e_{\max}$ (It.\ An./FD) \\
    \midrule
    Skewed 3D R--P--R + 6-DOF root & Shift~\eqref{eq:shift-comp}, $+m_c^{\Sigma}\vg{\times}\vS_{o,c}$, root~\eqref{eq:root-geom-stiff} & $8$ & $64$ & $100\%$ analytical & Root $\partial_{\vq}$: $1.32{\times}10^{-11}$ & $1.32{\times}10^{-9}$ (17662/17662) \\
    Spatial PoE (U+C+P+Hel.) & Multi-DOF PoE + coaxial C skip & $8$ & $64$ & $100\%$ analytical & Grav.: $3.52{\times}10^{-10}$ & $8.32{\times}10^{-11}$ (6668/6668) \\
    5-link 3D spherical ($\mathrm{SO}(3)$) & $\mathrm{SO}(3)$ spherical ($d_b{=}5,d_u{=}15$) vs.\ GC & $45{\to}15$ & $837{\to}225$ & $107.4{\to}101.4$ ms & Tip NRMSD $4.37{\times}10^{-5}$ & $4.86{\times}10^{-12}$ (20108 slv.) \\
    \quad vs.\ 10-dummy Z--Y--X & Removes dummy bodies ($N_b$: $15{\to}5$) & $15{\to}15$ & $225{\to}225$ & $133.7{\to}101.4$ ms ($1.32\times$) & Res.\ $2.00\times$; $-26.9\%$ st. & $27496{\to}20108$ solves \\
    Fast 3D heavy top ($\sim 8$ rev) & Principal-ball $\|\vphi\|_2{\le}\pi$ rebase~\eqref{eq:so3-rebase} & $9{\to}3$ & $63{\to}9$ & $\sim 10$ chart rebases & 6-ch.\ NRMSD $2.45{\times}10^{-5}$ & $3.07{\times}10^{-8}$ (order kept) \\
    10-stage parallel gear train & Chained affine congruence~\eqref{eq:mimic-congruence} & $119{\to}1$ & $2083{\to}1$ & $44.04{\to}5.36$ ms ($8.21\times$) & Tip NRMSD $2.83{\times}10^{-8}$ & $3.90{\times}10^{-14}$ (1 ODE) \\
    3D non-coplanar chain & Eliminated 6-D wrench~\eqref{eq:drjoint-wrench} & $22{\to}2$ & $4$ & $40$ ch.\ ${\times}3$ instants & Max rel.\ err.\ $1.07{\times}10^{-5}$ & Verified vs.\ GC mult. \\
    \botrule
  \end{tabular}
\end{table}

Over $8{,}885$ states on the skewed 3D R--P--R chain with an eccentric floating 6-DOF root, off-diagonal inertias, and affine coupling, analytical blocks match central differences to $1.32\times 10^{-11}$ on root stiffness~\eqref{eq:root-geom-stiff}, $1.20\times 10^{-9}$ on $+c_q m_c^{\Sigma}\vg\times\vS_{o,c}$, and $1.32\times 10^{-9}$ overall ($17{,}662$ identical solves), while the 8-DOF PoE chain reaches $e_{\max}=8.32\times 10^{-11}$ ($6{,}668$ solves). Native $\mathrm{SO}(3)$ joints reproduce a 45-equation GC pendulum with $15$ ODEs ($\mathrm{NRMSD}=4.37\times 10^{-5}$, $e_{\max}=4.86\times 10^{-12}$) and run $1.32\times$ faster than a 10-dummy Z--Y--X Euler chain in $26.9\%$ fewer steps ($10{,}052$ vs.\ $13{,}746$). Ten principal-ball rebases~\eqref{eq:so3-rebase} across eight heavy-top revolutions preserve BDF order without resets ($\mathrm{NRMSD}\le 2.45\times 10^{-5}$). Congruence~\eqref{eq:mimic-congruence} collapses a 10-stage eccentric gear train from $119$ equations to one ODE ($8.21\times$ faster, $e_{\max}=3.90\times 10^{-14}$), and Eq.~\eqref{eq:drjoint-wrench} recovers $120$ global and local reaction values within $1.07\times 10^{-5}$ of GC multipliers. Across all eight dynamic models in Table~\ref{tab:benchmarks}, analytical and finite-difference (FD) tangents take identical steps and solves ($e_{\max}\in[1.12\times 10^{-12},1.38\times 10^{-9}]$, marker partials $\le 2.92\times 10^{-8}$; complex-step V-curve minimum $9.42\times 10^{-15}$ at $\delta=10^{-7}$ in Online Resource~1, Fig.~S1, Table~S2), and uncached replay of $61{,}995{,}128$ nominal preorder hits yields zero differing IEEE-754 bits (Table~S1).

\subsection{Standard IFToMM benchmarks and closed-loop subset conditioning}\label{subsec:verif-iftomm}

\begin{figure}[!htbp]
  \centering
  \includegraphics[width=0.95\linewidth]{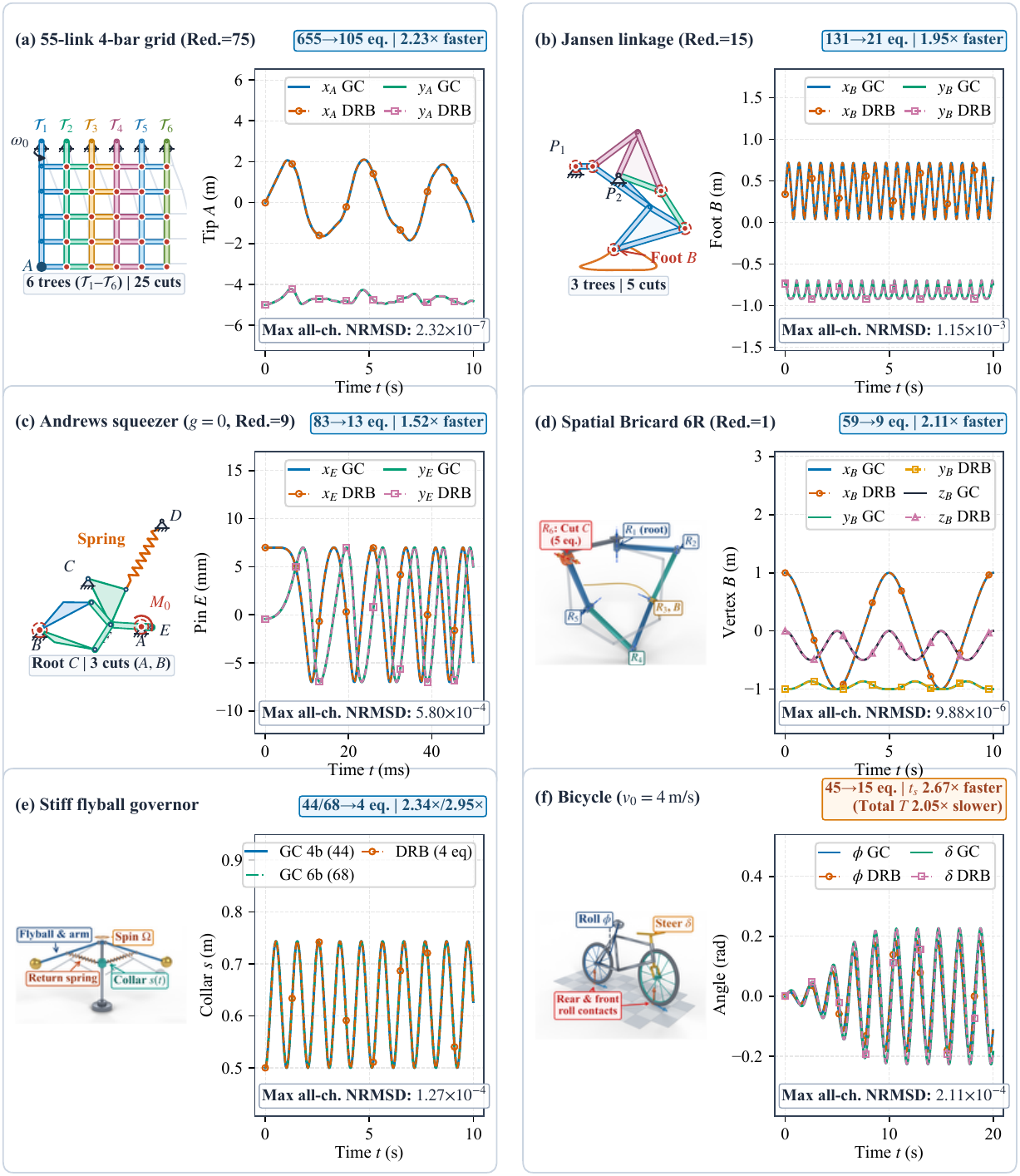}
  \caption{IFToMM benchmark mechanisms (DRB spanning trees, cut closures, and contacts) paired with GC (solid) versus DRB (dashed with markers) trajectories: (a) 55-link multiple four-bar grid (6 trees, 25 cuts), tip $A$; (b) Jansen linkage (3 trees, 5 cuts), foot $B$; (c) Andrews squeezer ($g=0$), pin $E$; (d) 3D Bricard 6R loop, vertex $B$; (e) stiff flyball governor, collar $s$ (4-body GC, 6-body GC, 4-DOF DRB); (f) uncontrolled Meijaard bicycle ($v_0=4.0\,\mathrm{m/s}$, case~1), roll $\phi$ and steer $\delta$ (solve-time annotation refers to $t_s$ alone).}
  \label{fig:bench-results}
\end{figure}

Six IFToMM benchmarks \cite{2006gonzalezBenchmarkingSystemMBS,bench_website} test multi-loop cut closures, overconstrained rank pruning, stiff tree dynamics, and nonholonomic rolling (Fig.~\ref{fig:bench-results}, Table~\ref{tab:benchmarks}; Online Resource~1, Section~S5.2). Andrews' squeezer uses $g=0$ \cite{1990schiehlenMultibodySystemsHandbook,Hairer1996Solving}, and the governor is compared against lumped 4-body ($44$-equation) and 6-body ($68$-equation) GC models.

\begin{table}[!tb]
  \centering
  \caption{Verification and timing across the six IFToMM benchmarks and two Timoshenko-beam assemblies (single thread, five-run medians). Red.: redundant rows discarded at $t_0$; Dim.: reduced DAE size $n_{\mathrm{sys}}$; nnz: non-zeros in $\vJ_\alpha$; DRB/GC: ratios of per-call solve $t_s$, combined per-call assembly $t_{A{+}b}=t_A+t_b$, and total wall time $T$ (Online Resource~1, Tables~S2, S6--S9).}
  \label{tab:benchmarks}
  \fontsize{7bp}{8.4bp}\selectfont\setlength{\tabcolsep}{1.30pt}
  \begin{tabular}{@{}lrrrrrrrrrrll@{}}
    \toprule
    & & \multicolumn{2}{c}{Dim.} & \multicolumn{2}{c}{nnz} & \multicolumn{2}{c}{$T$ (s)} & \multicolumn{3}{c}{DRB / GC} & & \\
    \cmidrule(lr){3-4}\cmidrule(lr){5-6}\cmidrule(lr){7-8}\cmidrule(lr){9-11}
    Benchmark & Red. & GC & DRB & GC & DRB & GC & DRB & $t_s$ & $t_{A{+}b}$ & $T$ & NRMSD & $e_{\max}$ \\
    \midrule
    Mult.\ four-bar        & 75 & 655 & 105 & 16223 & 1725 & 13.980 & 6.277 & 0.158 & 0.668 & 0.449 & $2.32{\times}10^{-7}$ & $2.45{\times}10^{-11}$ \\
    Jansen linkage         & 15 & 131 & 21  & 2947  & 161  & 0.533  & 0.273 & 0.173 & 0.535 & 0.511 & $1.15{\times}10^{-3}$ & $1.38{\times}10^{-9}$  \\
    Andrews squeezer       & 9  & 83  & 13  & 1687  & 97   & 0.078  & 0.051 & 0.184 & 0.555 & 0.656 & $5.80{\times}10^{-4}$ & $4.77{\times}10^{-11}$ \\
    Bricard loop           & 1  & 59  & 9   & 1197  & 81   & 0.199  & 0.094 & 0.141 & 0.450 & 0.474 & $9.88{\times}10^{-6}$ & $4.54{\times}10^{-12}$ \\
    Flyball (4b GC)        & 0  & 44  & 4   & 1024  & 16   & 0.209  & 0.089 & 0.087 & 0.452 & 0.427 & $1.27{\times}10^{-4}$ & $4.51{\times}10^{-10}$ \\
    Flyball (6b GC)        & 0  & 68  & 4   & 1600  & 16   & 0.263  & 0.089 & 0.066 & 0.348 & 0.339 & $1.26{\times}10^{-4}$ & $4.51{\times}10^{-10}$ \\
    Bicycle, case~1        & 0  & 45  & 15  & 885   & 185  & 0.728  & 1.489 & 0.375 & 2.653 & 2.045 & $2.11{\times}10^{-4}$ & $5.57{\times}10^{-12}$ \\
    Rigid--flex.\ 4-bar    & 0  & 98  & 78  & 1792  & 1430 & 0.440  & 0.455 & 0.876 & 1.099 & 1.033 & $1.79{\times}10^{-5}$ & $1.66{\times}10^{-10}$ \\
    3D flex-rib truss      & 6  & 375 & 119 & 11725 & 6813 & 0.697  & 0.496 & 0.222 & 0.961 & 0.712 & $7.76{\times}10^{-5}$ & $1.12{\times}10^{-12}$ \\
    \botrule
  \end{tabular}
\end{table}

Against the 4-body governor baseline, DRB cuts dimension by $66.7\%$--$90.9\%$ ($83.7\%$--$90.9\%$ on the five holonomic cases; $94.1\%$ vs.\ 6-body flyball) and non-zeros by $79.1\%$--$98.4\%$ with identical $t_0$ redundancy counts. On the five holonomic cases, per-call solves accelerate by $5.43\times$--$11.46\times$, assembly drops to $0.45$--$0.67$ of GC, and total runtime improves by $1.52\times$--$2.34\times$ ($2.95\times$ vs.\ 6-body flyball; $2.23\times$ on the 55-link grid, $13.980\to 6.277\,\mathrm{s}$) at $\mathrm{NRMSD}\le 1.15\times 10^{-3}$. Trajectory-wide SVD confirms invariant rank ($\sigma_{r+1}/\sigma_1\le 6.06\times 10^{-16}$) and $8.6\times$ lower subset conditioning on the 55-link grid ($\kappa_2=250.5$ vs.\ $2{,}169$); on the $1\,\mathrm{ms}$ Bricard grid ($\sigma_4/\sigma_1\ge 0.500$), unscaled $t_0$ pivoting spikes to $\kappa_2=2.83\times 10^4$ ($L=1\,\mathrm{m}$, $t^\ast=1.248\,\mathrm{s}$) and $1.44\times 10^7$ ($L=10^{-3}\,\mathrm{m}$), collapsing to $\le 5.12$ under length equilibration ($\kappa_2\equiv 6.18$ across $L\in[10^{-3},10^3]$ on \texttt{3R--2P}; Online Resource~1, Proposition~S1, Table~S4, Fig.~S2). On bicycle case~1 ($45\to 15$ equations) \cite{meijaardLinearizedDynamicsEquations2007}, DRB matches weave motion ($\mathrm{NRMSD}=2.11\times 10^{-4}$), halves energy drift, and solves $2.67\times$ faster per call, yet runs $2.05\times$ slower ($0.728\to 1.489\,\mathrm{s}$): its legacy torus--plane element differences Pfaffian derivatives over $7$ rear and $8$ front columns in both residual and tangent calls, diverting outside the preorder window ($15$ chain sweeps per call) unless analytical marker partials~\eqref{eq:marker-dvdq} are passed directly.

\subsection{Three-dimensional pre-twisted flexible-rib deployable arch truss}\label{subsec:verif-flex}

\begin{figure}[!htbp]
  \centering
  \includegraphics[width=0.98\linewidth]{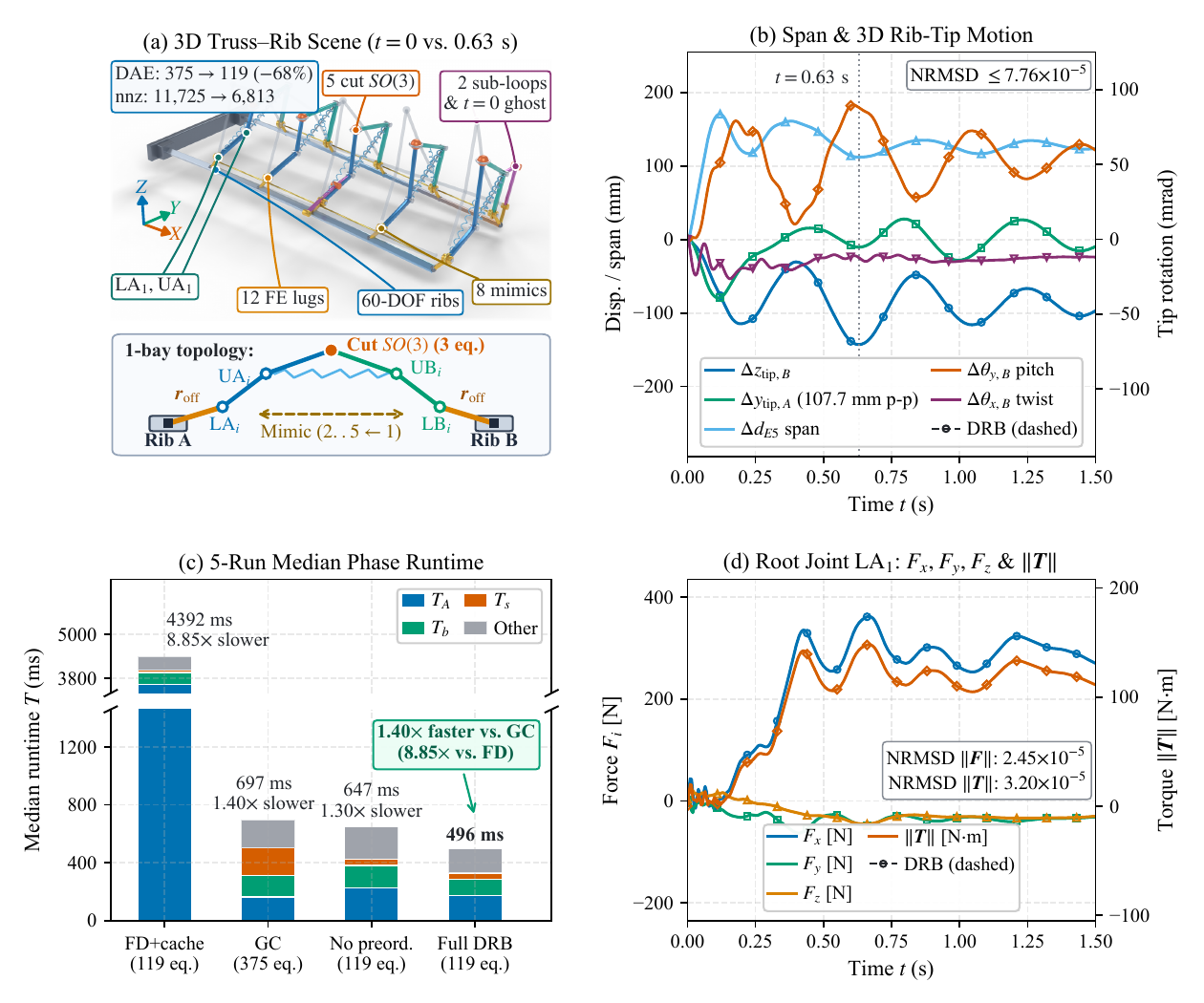}
  \caption{Pre-twisted Timoshenko flexible-rib five-bay deployable arch truss: (a) folded ($t=0$) and deformed ($t=0.63\,\mathrm{s}$) configurations with single-bay inset ($12$ eccentric tilted FE lugs, $8$ affine couplers, $5$ crown $\mathrm{SO}(3)$ cuts, $2$ parallelogram sub-loops); (b) span, rib-A lateral sway ($107.7\,\mathrm{mm}$ peak-to-peak), and rib-B tip twist $\Delta\theta_{x,B}$ (GC solid, DRB dashed); (c) five-run median four-state ablation timings; (d) eliminated eccentric root-hinge $\mathrm{LA}_1$ reaction~\eqref{eq:drjoint-wrench} versus GC multipliers.}
  \label{fig:flex-deploy}
\end{figure}

Figure~\ref{fig:flex-deploy} tests DRB embedding and eccentric 6-DOF FE-root stiffness~\eqref{eq:root-geom-stiff} under coupled 3D bending--torsion (Online Resource~1, Section~S5.3): two cantilevered $2.0\,\mathrm{m}$ aluminum Timoshenko ribs ($5$ elements per rib, $60$ free DOFs, $+28^\circ/-22^\circ$ pre-twists) carry a $24$-body five-bay arch under $\vg=(1.5,-2.5,-9.81)\,\mathrm{m/s^2}$. Twelve tilted lugs on deforming FE nodes ($84.9$--$95.5\,\mathrm{mm}$ on ten arch lugs; $127.9$ and $137.1\,\mathrm{mm}$ on two parallelogram mounts) root one DRB forest with five crown $\mathrm{SO}(3)$ cuts, two revolute-cut parallelograms, eight affine ratios, and $19$ marker loads. Deployment over $1.5\,\mathrm{s}$ drives $143.0\,\mathrm{mm}$ vertical deflection, $107.7\,\mathrm{mm}$ peak-to-peak lateral sway, and $50$--$90\,\mathrm{mrad}$ lug rotations. Discarding six redundant rows contracts the DAE from $375$ to $119$ unknowns ($-68.3\%$; $\mathrm{nnz}: 11{,}725\to 6{,}813$), matching $134$ channels within $\mathrm{NRMSD}\le 7.76\times 10^{-5}$ (tip twist), root $\partial_{\vq_{R_0}}$ to $2.44\times 10^{-11}$ ($1.12\times 10^{-12}$ combined, $0$ bit differences across $1{,}014{,}536$ hits), and $\mathrm{LA}_1$/$\mathrm{UA}_1$ reaction norms ($363.5\,\mathrm{N}$, $148.0\,\mathrm{N\,m}$) to $2.45\times 10^{-5}$--$3.20\times 10^{-5}$ NRMSD (Fig.~\ref{fig:flex-deploy}d).

Across identical $2{,}045$-step, $4{,}092$-solve DRB runs (Fig.~\ref{fig:flex-deploy}c; Table~S8), key-memoized FD takes $4.392\,\mathrm{s}$ ($6.30\times$ slower than GC's $0.697\,\mathrm{s}$, $T_A=3{,}635.5\,\mathrm{ms}$); analytical RNEA with ancestor keys lowers $T_A$ to $228.5\,\mathrm{ms}$ ($15.91\times$ faster) and $T$ to $0.647\,\mathrm{s}$; and preorder reads drop $T_A+T_b$ from $382.6$ to $287.1\,\mathrm{ms}$ ($T_A=176.4\,\mathrm{ms}$, $20.61\times$ faster than FD; $t_b=0.0270$ vs.\ $0.0364\,\mathrm{ms}$ in GC, $t_A=0.0861$ vs.\ $0.0813\,\mathrm{ms}$), reaching $0.496\,\mathrm{s}$ ($1.40\times$ over GC, $8.85\times$ over FD), where the $4.45\times$ solve drop ($190.9\to 42.9\,\mathrm{ms}$, saving $148.0\,\mathrm{ms}$) provides $74\%$ of the $201\,\mathrm{ms}$ net saving. Conversely, on the planar 10-beam-element four-bar ($66$ beam DOFs of $78$ unknowns vs.\ $98$ in GC, $-20.4\%$), saving $4.8\,\mathrm{ms}$ in solves leaves $T$ at $0.440\to 0.455\,\mathrm{s}$ ($+3.4\%$), motivating elastic model order reduction on mesh-dominated systems.

\section{Computational complexity, locality ablation, and spanning-tree topology}\label{sec:performance}

\begin{figure}[!tb]
  \centering
  \includegraphics[width=1.00\linewidth]{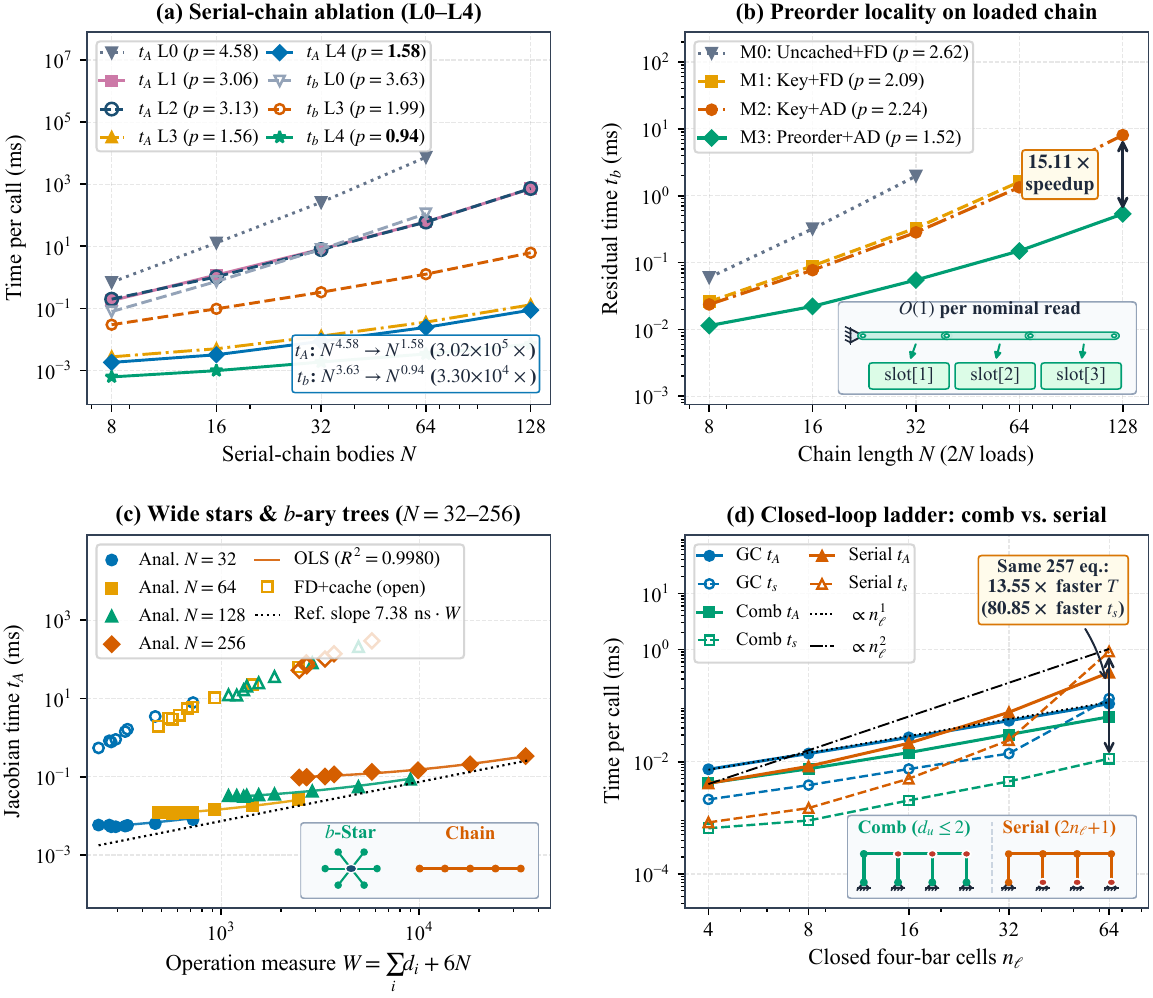}
  \caption{Assembly ablation, preorder locality, wide-tree scatter decomposition, and closed-loop spanning-tree topology (Intel Core Ultra~7 265KF, single thread): (a) serial-chain five-layer scaling (\texttt{L0}--\texttt{L4}, $N=8$--$128$); (b) force-coupled chain ($2N$ marker loads, \texttt{M0}--\texttt{M3}) isolating the $15.11\times$ preorder residual speedup (\texttt{M3} vs.\ \texttt{M2}); (c) wide stars and $b$-ary trees ($N=32$--$256$) separating path work $W$ from dense scatter via Eq.~\eqref{eq:ols-e6}; (d) closed-loop four-bar ladder ($n_\ell=4$--$64$) comparing comb DRB ($d_u\le 2$), serial DRB ($d_u=2n_\ell+1$) at identical dimension ($257$ at $n_\ell=64$), and GC.}
  \label{fig:perf-depth}
\end{figure}

\subsection{Five-layer assembly ablation and force-coupled preorder locality}\label{subsec:perf-scaling}

Single-binary ablations over $N=8$--$128$ revolute links ($0.01\,\mathrm{kg}$, $0.02\,\mathrm{m}$, $\mathrm{tol}_{\mathrm{int}}=10^{-8}$) isolate each assembly layer on pure chains ($d_u=N$), 8-branch stars ($d_u=N/8$), and loaded chains with $2N$ external loads (one base spring--damper and one marker torque per link; Fig.~\ref{fig:perf-depth}a,b, Table~\ref{tab:perf-scaling}; Online Resource~1, Table~S10). Pure trees test \texttt{L0} (uncached FD, body-by-body residual), \texttt{L1} (FD + key cache), \texttt{L2} (FD + preorder), \texttt{L3} (analytical RNEA, key-cached body-by-body residual), and \texttt{L4} (analytical RNEA, gravity-fused residual, preorder); loaded chains test \texttt{M0} (uncached FD), \texttt{M1} (key cache, FD), \texttt{M2} (key cache, analytical RNEA + sparse AD), and \texttt{M3} (\texttt{M2} + preorder).

\begin{table}[!tb]
  \centering
  \caption{Same-binary per-call assembly ablation ($t_A,t_b$ in $\mathrm{ms}$, single thread, five-run medians) on pure chains ($d_u=N$), 8-branch stars ($d_u=N/8$), and force-coupled chains with $2N$ marker loads ($p$: OLS log--log slope over $N\ge 16$; ``--'': $>180\,\mathrm{s}$ cap; complete layers in Online Resource~1, Table~S10).}
  \label{tab:perf-scaling}
  \fontsize{7bp}{8.4bp}\selectfont\setlength{\tabcolsep}{1.15pt}
  \begin{tabular}{@{}llrrrrrrl@{}}
    \toprule
    & & \multicolumn{5}{c}{Body count $N$} & & \\
    \cmidrule(lr){3-7}
    Family & Layer configuration & $8$ & $16$ & $32$ & $64$ & $128$ & $p$ & Mechanism \\
    \midrule
    \multirow{4}{*}{Pure chain, $t_A$}
      & \texttt{L0}: FD, uncached           & 0.695   & 12.868  & 261.35  & 7387.2  & --      & 4.58 & $O(N^4)$ uncached \\
      & \texttt{L1}: FD + key cache         & 0.178   & 1.189   & 8.122   & 61.274  & 717.93  & 3.06 & $O(N^3)$ key FD \\
      & \texttt{L2}: FD + preorder          & 0.199   & 1.037   & 7.843   & 60.396  & 728.22  & 3.13 & Pert.\ diverts \\
      & \texttt{L4}: Anal.\ RNEA + fused    & 0.00182 & 0.00322 & 0.00873 & 0.02449 & 0.08824 & \textbf{1.58} & $O(N^2)$ (Prop.~\ref{prop:rnea-tangent}) \\
    \midrule
    \multirow{2}{*}{Pure 8-star, $t_A$}
      & \texttt{L1}: FD + key cache         & 0.0310  & 0.1433  & 0.7628  & 4.8024  & 36.236  & 2.66 & $O(N^3/b)$ \\
      & \texttt{L4}: Anal.\ RNEA + fused    & 0.00177 & 0.00304 & 0.00570 & 0.01315 & 0.03626 & \textbf{1.19} & $O(N^2/8)$ \\
    \midrule
    \multirow{3}{*}{Pure chain, $t_b$}
      & \texttt{L0}: Direct, uncached       & 0.0789  & 0.7376  & 8.0223  & 112.65  & --      & 3.63 & $O(N^3)$ \\
      & \texttt{L3}: Body-by-body + cache   & 0.0299  & 0.0970  & 0.3316  & 1.2672  & 6.2002  & 1.99 & $O(N^2)$ \\
      & \texttt{L4}: Fused RNEA residual    & 0.00062 & 0.00099 & 0.00188 & 0.00341 & 0.00709 & \textbf{0.94} & $O(N)$ fused \\
    \midrule
    \multirow{4}{*}{Load.\ chain, $t_b$}
      & \texttt{M0}: Uncached, FD loads     & 0.0598  & 0.3196  & 1.9665  & --      & --      & 2.62 & $O(N^3)$ \\
      & \texttt{M2}: Anal.+AD, key cache    & 0.0236  & 0.0770  & 0.2829  & 1.3344  & 8.0629  & 2.24 & $\Omega(N^2)$ key \\
      & \texttt{M3}: Anal.+AD + \textbf{preord.} & 0.0114 & 0.0221 & 0.0548 & 0.1495 & \textbf{0.5336} & \textbf{1.52} & $O(1)$ lookup \\
      & \emph{Gain (\texttt{M2}/\texttt{M3})} & $2.07\times$ & $3.48\times$ & $5.16\times$ & $8.93\times$ & $\mathbf{15.11\times}$ & \multicolumn{2}{l}{Prop.~\ref{prop:preorder-locality}(2)} \\
    \midrule
    \multirow{2}{*}{Load.\ chain, $t_A$}
      & \texttt{M2}: Anal.+AD, key cache    & 0.0690  & 0.1762  & 0.5625  & 2.1471  & 10.536  & 1.96 & $O(N^2)$ \\
      & \texttt{M3}: Anal.+AD + \textbf{preord.} & 0.0370 & 0.1063 & 0.3801 & 1.6367 & \textbf{8.814} & 2.12 & $O(N^2)$ springs \\
    \botrule
  \end{tabular}
\end{table}

Matching cubic slopes of \texttt{L1} ($p=3.06$) and \texttt{L2} ($p=3.13$) confirm perturbation isolation. Analytical RNEA cuts $N=64$ chain $t_A$ from $61.274\,\mathrm{ms}$ (\texttt{L1}) to $0.03618\,\mathrm{ms}$ (\texttt{L3}) and $0.02449\,\mathrm{ms}$ (\texttt{L4}, $p=1.58$; $1.19$ on 8-stars), while gravity-fused RNEA lowers $N=128$ chain $t_b$ from $6.2002\,\mathrm{ms}$ (\texttt{L3}) to $0.00709\,\mathrm{ms}$ ($p=0.94$; folding gravity alone gives $1.54\times$). Under $2N$ loads, key checks bottleneck \texttt{M2} at $t_b\propto N^{2.24}$ ($8.063\,\mathrm{ms}$ at $N=128$); switching solely to preorder reads (\texttt{M3}) accelerates $t_b$ by $15.11\times$ ($0.534\,\mathrm{ms}$) and cuts $N=128$ transient wall time by $2.64\times$ ($27.86\to 10.55\,\mathrm{s}$ over $1{,}018$ steps, $2{,}042$ solves), leaving $N^{1.52}$ from projecting $N$ base springs across $\Theta(N^2)$ entries.

\subsection{Separating tree path work from dense element-buffer scatter}\label{subsec:perf-widetree}

Across $35$ open trees ($b$-stars with $b=1$--$32$ and complete $b$-ary trees, $N=32$--$256$, Fig.~\ref{fig:perf-depth}c; Table~S11), $N=128$ tangent time drops from $0.0864\,\mathrm{ms}$ (chain) to $0.0314\,\mathrm{ms}$ (4-ary tree), while $t_A/W$ ($W:=\sum_{i=1}^N d_i+6N$) rises from $9.6$ to $30.3\,\mathrm{ns}$. Regressing all $35$ configurations ($N_{\mathrm{el}}=N$) separates pair products, body work, dense buffer clearing/scattering, and call overhead:
\begin{equation}
  t_A \simeq 7.38\sum_{i=1}^{N}d_i + 61.6\,N + 1.12\,N_{\mathrm{el}}^2 + 1729\ \mathrm{ns}
  \qquad \left(R^2=0.9980,\ \text{max rel.\ res.\ } 10.8\%\right),
  \label{eq:ols-e6}
\end{equation}
whereas dropping $N_{\mathrm{el}}^2$ inflates the maximum residual to $118.9\%$ ($1.12\,N_{\mathrm{el}}^2$ represents $\approx 76\%$ of the $96.1\,\mu\mathrm{s}$ call on a 256-body 32-star).

\subsection{Spanning-tree topology in closed-loop ladders and deep-chain factorization}\label{subsec:perf-ladder}

\begin{table}[!tb]
  \centering
  \caption{Closed-loop planar four-bar ladder ($n_\ell=8$--$64$ cells, $2n_\ell+1$ moving links, $3n_\ell$ redundant equations discarded identically at $t_0$, $0.2\,\mathrm{s}$ transient, single thread, five-run medians; ratios at $n_\ell=64$ from unrounded timers; full $n_\ell=4$--$64$ dataset in Online Resource~1, Table~S12).}
  \label{tab:perf-ladder}
  \fontsize{7bp}{8.4bp}\selectfont\setlength{\tabcolsep}{1.55pt}
  \begin{tabular}{@{}rrlrrrrrrr@{}}
    \toprule
    Cells $n_\ell$ & Links (Red.) & Formulation & Dim. & nnz & Steps / It. & $t_A$ (ms) & $t_b$ (ms) & $t_s$ (ms) & $T$ (ms) \\
    \midrule
    \multirow{3}{*}{8}  & \multirow{3}{*}{17 (24)}
      & GC                        & 203  & 4105  & $208 / 416$ & 0.0140 & 0.0136 & 0.0038 & 12.94 \\
      & & DRB comb ($d_u{\le}2$)  & 33   & 417   & $206 / 411$ & 0.0075 & 0.0100 & 0.0009 & \textbf{6.98} \\
      & & DRB serial ($d_u{=}17$) & 33   & 529   & $206 / 411$ & 0.0083 & 0.0100 & 0.0015 & 7.49 \\
    \midrule
    \multirow{3}{*}{16} & \multirow{3}{*}{33 (48)}
      & GC                        & 395  & 8089  & $208 / 416$ & 0.0271 & 0.0228 & 0.0074 & 22.33 \\
      & & DRB comb ($d_u{\le}2$)  & 65   & 1345  & $206 / 411$ & 0.0146 & 0.0157 & 0.0020 & \textbf{11.86} \\
      & & DRB serial ($d_u{=}33$) & 65   & 1825  & $206 / 411$ & 0.0214 & 0.0189 & 0.0050 & 15.63 \\
    \midrule
    \multirow{3}{*}{32} & \multirow{3}{*}{65 (96)}
      & GC                        & 779  & 16057 & $208 / 416$ & 0.0539 & 0.0416 & 0.0140 & 41.42 \\
      & & DRB comb ($d_u{\le}2$)  & 129  & 4737  & $206 / 411$ & 0.0305 & 0.0286 & 0.0045 & \textbf{21.96} \\
      & & DRB serial ($d_u{=}65$) & 129  & 6721  & $206 / 411$ & 0.0762 & 0.0524 & 0.0242 & 49.39 \\
    \midrule
    \multirow{4}{*}{64} & \multirow{4}{*}{129 (192)}
      & GC                         & 1547 & 31993 & $208 / 416$ & 0.1083 & 0.0810 & 0.1334 & 125.41 \\
      & & DRB comb ($d_u{\le}2$)   & 257  & 17665 & $206 / 411$ & 0.0632 & 0.0513 & 0.0114 & \textbf{42.15} \\
      & & DRB serial ($d_u{=}129$) & 257  & 25729 & $206 / 411$ & 0.3898 & 0.2637 & 0.9196 & 571.22 \\
      & & \emph{Ratio (Serial / Comb)} & $1.00\times$ & $1.46\times$ & $1.00\times$ & $6.16\times$ & $5.14\times$ & $\mathbf{80.85\times}$ & $\mathbf{13.55\times}$ \\
    \botrule
  \end{tabular}
\end{table}

On an $n_\ell$-cell four-bar ladder ($2n_\ell+1$ links, Fig.~\ref{fig:perf-depth}d, Table~\ref{tab:perf-ladder}), shallow \emph{comb} DRB ($d_u\le 2$) and deep \emph{serial} DRB ($d_u=2n_\ell+1$) are compared against GC. A scalar cut $g(\vr_A,\vr_B)=0$ forms row $g_{\vq}=g_{\vr_A}\vG_A+g_{\vr_B}\vG_B$ supported within the union of the endpoint root paths: shared translations cancel in $g=\frac{1}{2}(\|\vr_A-\vr_B\|_2^2-\ell^2)$ and shared rotations act orthogonally to $\vr_A-\vr_B$, whereas an unshared serial prefix couples all upstream coordinates atop the dense $N_c\times N_c$ inertial block. At $n_\ell=64$, both DRB models discard $192$ redundant rows, retain $257$ equations (vs.\ $1{,}547$ in GC), and take $206$ steps and $411$ solves, yet comb finishes in $42.15\,\mathrm{ms}$ ($2.98\times$ faster than GC's $125.41\,\mathrm{ms}$) while serial takes $571.22\,\mathrm{ms}$ ($13.55\times$ slower than comb, $4.55\times$ slower than GC), with $6.16\times$ slower $t_A$ and $80.85\times$ slower LU solves ($0.9196$ vs.\ $0.0114\,\mathrm{ms}$ displayed, cumulative $378.0$ vs.\ $4.67\,\mathrm{ms}$) despite only $1.46\times$ more non-zeros ($25{,}729$ vs.\ $17{,}665$). Comb slopes are nearly linear over $n_\ell\le 64$ ($t_A\propto n_\ell^{0.99}$, $t_s\propto n_\ell^{1.06}$), though superlinear non-zero growth ($4{,}737\to 17{,}665$) cautions against asymptotic linear extrapolation. Over $1.0\,\mathrm{s}$ adaptive runs (Table~S13), DRB beats GC by $6.21\times$--$8.79\times$ (8-stars), $6.92\times$--$9.12\times$ (binary trees, $53.08\to 5.819\,\mathrm{s}$ at $N=128$), and $2.03\times$--$3.86\times$ (comb ladders), whereas unbranched chains narrow from $5.72\times$ ($N=16$) to $1.17\times$ at $N=128$ ($73.52\to 62.97\,\mathrm{s}$), where dense $128\times 128$ LU takes $74.0\%$ of runtime versus $24.0\%$ for assembly.

\section{Multi-contact humanoid and closed-loop hand applications}\label{sec:applications}

\begin{figure}[!htbp]
  \centering
  \includegraphics[width=1.00\linewidth]{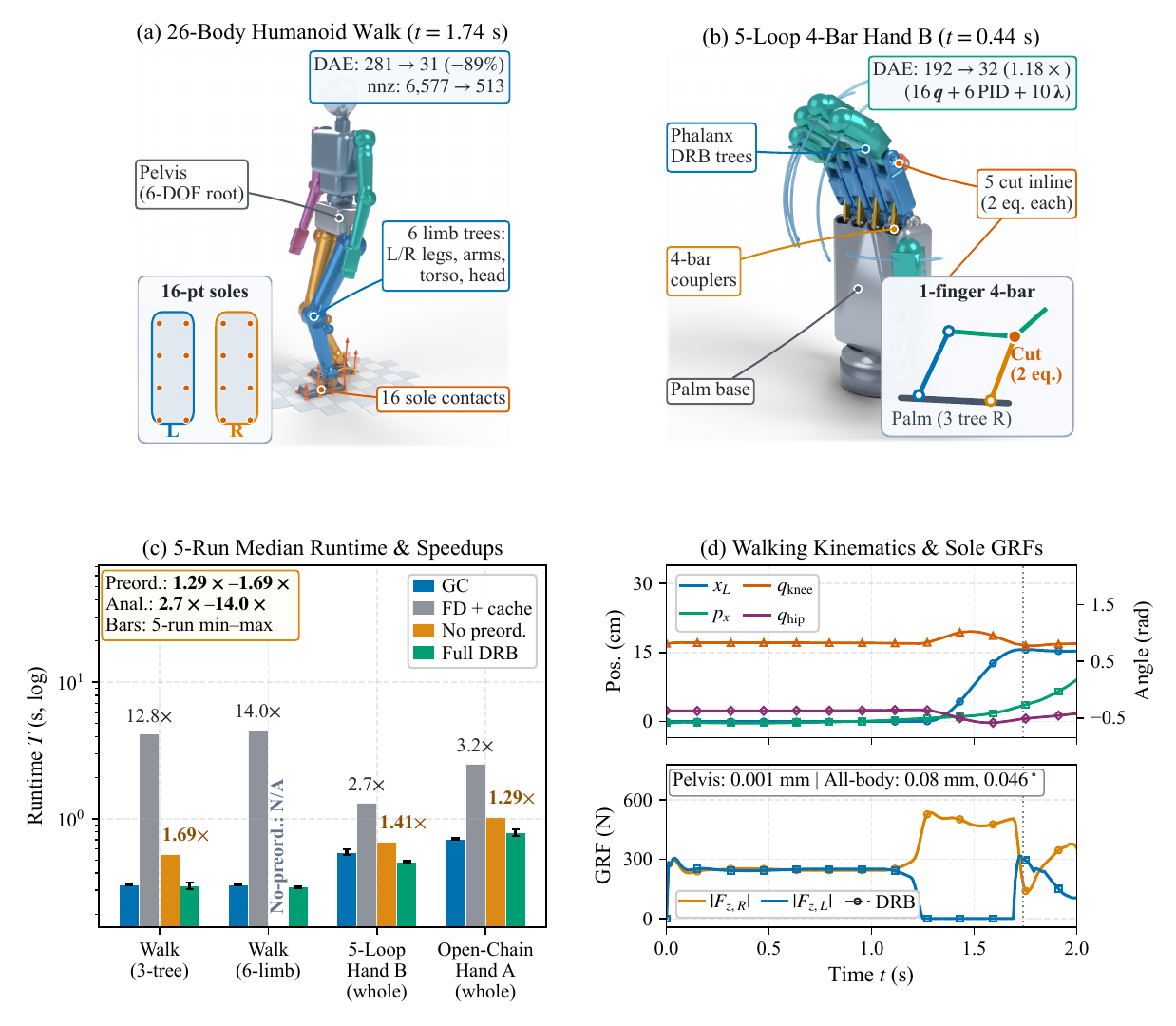}
  \caption{Multi-contact humanoid and dexterous-hand benchmarks: (a) 26-body floating-base humanoid walking (6-DOF pelvis root, 25 revolute DRBs, 16-point frictional sole inset; $281\to 31$ equations); (b) five-loop four-bar Hand~B (16 links, 5 inline cuts, single-finger inset; $192\to 32$ equations); (c) five-run median runtimes (bars: min--max) and analytical/preorder speedups across Walk (3-tree, 6-limb), Hand~B, and Hand~A; (d) walking kinematics and vertical ground reactions, GC versus DRB.}
  \label{fig:robotics-scenes}
\end{figure}

Figure~\ref{fig:robotics-scenes} and Table~\ref{tab:app-summary} test DRB subtrees coupled with floating-base motion, stick--slip contact switching, closed-loop finger linkages, and first-order PID states on humanoid walking and two anthropomorphic hands (phase totals and Simscape/Adams validation in Online Resource~1, Table~S14).

\begin{table}[!tb]
  \centering
  \caption{Humanoid walking and closed/open-loop dexterous-hand benchmarks (single thread, five-run medians with $[\min,\max]$; Asm/Slv: cumulative assembly and solve shares of $T$; Pre.: preorder speedup with analytical tangents on; Anal.: key-memoized FD vs.\ full DRB; Online Resource~1, Table~S14).}
  \label{tab:app-summary}
  \fontsize{7bp}{8.4bp}\selectfont\setlength{\tabcolsep}{1.02pt}
  \begin{tabular}{@{}llrr@{\hspace{2.5pt}}lrrrr@{}}
    \toprule
    System & Group. & Dim.\ $(n_q,n_z,m_h)$ & nnz & $T$ $[\min,\max]$ (s) & Asm/Slv (\%) & Steps/It. & Pre. & Anal. \\
    \midrule
    \multirow{3}{*}{Walk ($2.0\,$s)}
      & GC     & $281\ (156,0,125)$ & 6577 & $0.329\,[0.323,0.337]$          & $78.2/10.1$ & $1137/2460$ & --           & -- \\
      & 3-tree & $31\ (31,0,0)$     & 577  & $0.324\,[0.306,0.341]$          & $89.6/1.2$  & $1143/2458$ & $1.69\times$ & $12.82\times$ \\
      & 6-limb & $31\ (31,0,0)$     & 513  & $\mathbf{0.317}\,[0.310,0.322]$ & $89.9/1.1$  & $1143/2458$ & --           & $14.02\times$ \\
    \midrule
    \multirow{2}{*}{Hand B ($2.5\,$s)}
      & GC     & $192\ (96,6,90)$   & 3570 & $0.567\,[0.546,0.596]$          & $59.6/5.7$  & $3262/6526$ & --           & -- \\
      & Whole  & $32\ (16,6,10)$    & 360  & $\mathbf{0.482}\,[0.478,0.491]$ & $62.7/0.7$  & $3069/6138$ & $1.41\times$ & $2.71\times$ \\
    \midrule
    \multirow{2}{*}{Hand A ($2.5\,$s)}
      & GC     & $192\ (96,16,80)$  & 3872 & $0.713\,[0.698,0.729]$          & $61.1/5.8$  & $3442/6884$ & --           & -- \\
      & Whole  & $32\ (16,16,0)$    & 352  & $0.797\,[0.751,0.835]$          & $67.4/0.5$  & $3183/6366$ & $1.29\times$ & $3.17\times$ \\
    \botrule
  \end{tabular}
\end{table}

On the 26-body humanoid ($1.6\,\mathrm{m}$, $50.5\,\mathrm{kg}$, $25$ saturated-PD revolute joints, $16$ compliant stick--slip sole contacts; Fig.~\ref{fig:robotics-scenes}a), attaching $25$ limb DRBs to a 6-DOF pelvis root contracts $281$ DAE equations ($\mathrm{nnz}=6{,}577$) to $31$ ODEs ($\mathrm{nnz}=513$), matching same-solver GC to $0.001\,\mathrm{mm}$ on pelvis displacement, $0.005\,\mathrm{mm}$ on soles, and $0.003^\circ$ across $25$ joints ($0.01$--$0.08\,\mathrm{mm}$ and $0.046^\circ$ whole-body/Simscape envelope, Fig.~\ref{fig:robotics-scenes}d). Key-memoized FD takes $4.157\,\mathrm{s}$ (3-tree) and $4.450\,\mathrm{s}$ (6-limb); analytical RNEA + AD lowers 3-tree time to $0.548\,\mathrm{s}$, and preorder reads add $1.69\times$ to $0.324\,\mathrm{s}$ ($0.317\,\mathrm{s}$ on 6-limb vs.\ $0.329\,\mathrm{s}$ GC, $14.02\times$ over FD), cutting cumulative solves by $9.88\times$ ($33.1\to 3.3\,\mathrm{ms}$) while assembly takes $\approx 90\%$ of runtime.

Both 16-link hands contract from $192$ unknowns to $32$ ($<3.9\,\mu\mathrm{rad}$ vs.\ Simscape/Adams). Five-loop Hand~B ($m_h=10,n_z=6$, Fig.~\ref{fig:robotics-scenes}b) cuts linear solves from $32.6$ to $3.4\,\mathrm{ms}$, gains $1.41\times$ from preorder ($2.71\times$ over FD), and runs $1.18\times$ faster than GC ($0.567\to 0.482\,\mathrm{s}$). Open-chain Hand~A ($n_z=16,m_h=0$) exposes a projection-density boundary distinct from the bicycle's FD window diversion: nominal reads hit the window ($1.29\times$ preorder, $3.17\times$ over FD), but GC solves take only $5.8\%$ ($41.2\,\mathrm{ms}$) of runtime, so projecting $16$ two-marker Cartesian servos and Eq.~\eqref{eq:marker-dvdq} across multi-column finger paths adds $107\,\mathrm{ms}$ to $T_A$ ($0.238\to 0.345\,\mathrm{s}$), exceeding the $37.1\,\mathrm{ms}$ solve saving ($0.713\to 0.797\,\mathrm{s}$, $+11.8\%$; joint-space actuation avoids these projections).

\section{Conclusions}\label{sec:conclusions}

This paper has developed an arbitrary-marker derived rigid body (DRB) formulation, a generation-stamped preorder window, and a single-sweep moving-point analytical RNEA linearization for implicit variable-order BDF global-coordinate DAE solvers:
\begin{enumerate}
\item \emph{Local embedding on moving and deforming markers.} Referencing derived bodies to existing markers mounts relative-coordinate trees directly onto rigid bodies, eccentric 6-DOF structural finite-element nodes, or parent DRBs without virtual bodies or solver changes, unifying multi-column PoE pairs, principal-ball-rebased $\mathrm{SO}(3)$ joints ($1.32\times$ faster and $26.9\%$ fewer steps than Z--Y--X dummy chains), affine congruence, $t_0$ RRQR loop cutting, and six-component reaction recovery ($1.07\times 10^{-5}$ error; $3.20\times 10^{-5}$ NRMSD on eccentric flexible-rib lugs) to cut DAE sizes by $66.7\%$--$90.9\%$ on joint-dominated assemblies.
\item \emph{Coupled necessity of preorder locality and single-sweep moving-point RNEA.} Generation-stamped preorder reads ensure IEEE-754 bitwise equivalence ($61{,}995{,}128$ checks), perturbation isolation, and $\Theta(N_b+N_u+L)$ lookup (Proposition~\ref{prop:preorder-locality}, $15.11\times$ loaded residual speedup), while the moving-point seven-tuple $\mathcal{C}_O$ and 6-DOF eccentric root stiffness assemble the exact BDF tangent in $O((d_u+m_0)N_u+m_0^2)$ operations (Proposition~\ref{prop:rnea-tangent}, $e_{\max}\le 1.38\times 10^{-9}$). On the 375-equation 3D flexible-rib truss, FD slows reduced integration by $6.30\times$, analytical RNEA + preorder cut $T_A$ by $20.61\times$, and the $4.45\times$ solve drop ($74\%$ of net savings) yields a $1.40\times$ speedup over GC.
\item \emph{Spanning-tree topological law.} At identical $257$-equation dimension and $206/411$ step/solve counts on a 64-cell four-bar ladder, shallow comb DRB ($d_u\le 2$) runs $13.55\times$ faster overall and $80.85\times$ faster in sparse LU than deep serial DRB ($d_u=129$), showing that minimizing tree depth and closure support outweighs equation count alone. Net speedups over GC reach $1.52\times$--$2.95\times$ on holonomic IFToMM models, $6.21\times$--$9.12\times$ on wide trees, and $1.18\times$ on five-loop Hand~B.
\end{enumerate}

\noindent\textbf{Limitations and future work.}\
Four boundaries guide extensions: (i) modal and quaternion carrier columns still use isolated numerical differentiation, and mesh-dominated flexible linkages ($20.4\%$ cut on the planar beam four-bar) need companion elastic model order reduction; (ii) $1.12\,\mathrm{ns}\cdot N_{\mathrm{el}}^2$ dense buffer scatter on wide trees and $O(N_c^3)$ direct LU on deep chains ($74.0\%$ of runtime at $N=128$) motivate sparse block scatter and $O(N)$ articulated-body preconditioners; (iii) legacy FD rolling elements ($2.05\times$ on the bicycle) and multi-column Cartesian servo projections when GC solves take $<6\%$ of step time (Hand~A) motivate passing analytical marker partials~\eqref{eq:marker-dvdq} to rolling contact and using joint-space actuation; and (iv) rotating left-null subset spikes and subset-dependent overconstrained reactions motivate condition-triggered online RRQR repivoting or projection continuation \cite{gonzalez2016singular,masaratiProjectionContinuationMinimal2024}, alongside multi-processor validation.

\backmatter

\bmhead{Supplementary information}
Online Resource~1 (appended at the end of this preprint) provides supplementary derivations, reproducible RNEA traversal algorithms, arithmetic and formal-verification audits, fixed-subset RRQR conditioning proofs and diagnostics, and benchmark specifications and phase-timing records (Sections~S1--S5, Proposition~S1, Algorithms~S1--S2, Tables~S1--S14, and Figures~S1--S2).

\bmhead{Acknowledgements}
The authors thank colleagues in the multibody dynamics research group at Tsinghua University for helpful discussions on mathematical formulation and benchmark validation.

\section*{Declarations}
\noindent\textbf{Funding.} This research did not receive any specific grant from funding agencies in the public, commercial, or not-for-profit sectors.

\noindent\textbf{Competing interests.} The authors declare no competing interests.

\noindent\textbf{Author contributions.} Zhiwen Xiao: conceptualization, mathematical formulation and proofs, core DRB and analytical RNEA implementation, formal verification, rigid--flexible and robotic benchmarks, visualization, and writing (original draft, review, and editing). Zhilu Qi: software implementation and testing, and writing (original draft, review, and editing). Jiayi Zhou: software implementation and testing, and IFToMM benchmark modeling and validation. Gexue Ren: supervision, conceptual guidance, and writing (review and editing).

\noindent\textbf{Data availability.} Benchmark specifications and raw timing records are available from the corresponding author upon reasonable request. The standalone Lean~4 formal verification package (\texttt{P04LeanVerify} on \texttt{Mathlib} v4.36.0) is bundled in the supplementary archive.

\noindent\textbf{Code availability.} Frozen INSIDES binaries and benchmark generation scripts are available from the corresponding author upon reasonable request; the core solver is not open source.

\noindent\textbf{Prior dissemination.} An early single-axis prototype appeared in the first author's doctoral thesis (Tsinghua University, May 2026, in Chinese) and an ICDVC 2026 abstract; the multi-column product-of-exponentials and rebased $\mathrm{SO}(3)$ joint parameterizations, six-component subtree reaction recovery, state-consistent preorder locality analysis, single-sweep moving-point analytical RNEA linearization, eccentric finite-element root tangents, and unified single-platform benchmarks are new here.

\noindent\textbf{Use of AI tools.} AI-assisted tools aided benchmark scripting, formalization, plotting, manuscript restructuring, copy editing, and \LaTeX{} formatting; all derivations, proofs, simulations, and conclusions were verified by the authors.

\bibliography{references,references_extra}

\clearpage

\section*{Supplementary material}

# Online Resource 1 for “Derived rigid bodies in global-coordinate multibody DAEs: hybrid relative-coordinate embedding and single-sweep analytical RNEA linearization”


Zhiwen Xiao[1*], Zhilu Qi[1], Jiayi Zhou[1], Gexue Ren[1]

[1*]School of Aerospace Engineering, Tsinghua University, Beijing, 100084, China.

*Corresponding author(s). E-mail(s): xiaozw21@tsinghua.org.cn;
Contributing authors: qzl23@mails.tsinghua.edu.cn; zhou-jy24@mails.tsinghua.edu.cn;


Numbers without the prefix S refer to the main paper. Algorithms resolve spatial vectors in world orientation $G$ and evaluate moments about the stated reference point. All benchmark runs execute single-threaded on one Intel Core Ultra 7 265KF workstation.

## S1 Rotation derivatives, principal-ball rebasing, and material-marker partials

### S1.1 Radial derivatives of $\boldsymbol{H}_{\mathrm{L}}(\boldsymbol{\phi})$ without small-angle cancellation

For the left Jacobian of SO(3) in Eq. (6), write $\boldsymbol{P} = [\boldsymbol{\phi}]_\times$ and $\boldsymbol{H}_{\mathrm{L}}(\boldsymbol{\phi}) = \boldsymbol{I}_3 + h_2 \boldsymbol{P} + h_3 \boldsymbol{P}^2$ with $\phi = \|\boldsymbol{\phi}\|_2$, $h_1 = \sin\phi/\phi$, $h_2 = (1 - \cos\phi)/\phi^2$, and $h_3 = (\phi - \sin\phi)/\phi^3$. With radial operator $\mathcal{D} := \phi^{-1}\mathrm{d}/\mathrm{d}\phi$, define $D_i := \mathcal{D}h_i$ and $D_i^{(2)} := \mathcal{D}^2 h_i$. Direct differentiation gives

$$
\begin{aligned}
D_1 &= (\cos\phi - h_1)/\phi^2, & D_1^{(2)} &= (-h_1 - 3D_1)/\phi^2, \\
D_2 &= (h_1 - 2h_2)/\phi^2, & D_2^{(2)} &= (D_1 - 4D_2)/\phi^2, \\
D_3 &= (h_2 - 3h_3)/\phi^2, & D_3^{(2)} &= (D_2 - 5D_3)/\phi^2.
\end{aligned}
\tag{S1}
$$

Because nested difference quotients lose precision earlier than $h_i$, $h_i$ is evaluated for $\phi < 10^{-4}$ and $(D_i, D_i^{(2)})$ are evaluated for $\phi < 10^{-2}$ by even Maclaurin polynomials in

$\phi^2$ without dividing by $\phi$:

$$\mathcal{D}^s h_i = \sum_{j=0}^{\infty} \frac{(-1)^{j+s} 2^s (j+s)!}{j!\,(2j+2s+i)!}\, \phi^{2j} \qquad (s = 0, 1, 2), \tag{S2}$$

yielding in particular $D_2(0) = -1/12$ and $D_3(0) = -1/60$. For increments $\boldsymbol{x}, \boldsymbol{y} \in \mathbb{R}^3$, set $\boldsymbol{X} = [\boldsymbol{x}]_\times$, $\boldsymbol{Y} = [\boldsymbol{y}]_\times$, $p_x = \boldsymbol{\phi}^{\mathsf{T}} \boldsymbol{x}$, $p_y = \boldsymbol{\phi}^{\mathsf{T}} \boldsymbol{y}$, $L_i(\boldsymbol{x}) = D_i p_x$, and $K_i = D_i(\boldsymbol{x}^{\mathsf{T}} \boldsymbol{y}) + D_i^{(2)} p_x p_y$. First and second directional derivatives evaluate in $O(1)$ operations as

$$\mathrm{D}\boldsymbol{H}_{\mathrm{L}}(\boldsymbol{\phi})[\boldsymbol{x}] = h_2 \boldsymbol{X} + h_3(\boldsymbol{X}\boldsymbol{P} + \boldsymbol{P}\boldsymbol{X}) + L_2(\boldsymbol{x})\boldsymbol{P} + L_3(\boldsymbol{x})\boldsymbol{P}^2, \tag{S3}$$

$$\begin{aligned} \mathrm{D}^2\boldsymbol{H}_{\mathrm{L}}(\boldsymbol{\phi})[\boldsymbol{x}, \boldsymbol{y}] = {} & K_2 \boldsymbol{P} + K_3 \boldsymbol{P}^2 + h_3(\boldsymbol{X}\boldsymbol{Y} + \boldsymbol{Y}\boldsymbol{X}) + L_2(\boldsymbol{x})\boldsymbol{Y} + L_2(\boldsymbol{y})\boldsymbol{X} \\ & + L_3(\boldsymbol{x})(\boldsymbol{Y}\boldsymbol{P} + \boldsymbol{P}\boldsymbol{Y}) + L_3(\boldsymbol{y})(\boldsymbol{X}\boldsymbol{P} + \boldsymbol{P}\boldsymbol{X}), \end{aligned} \tag{S4}$$

which is symmetric in $(\boldsymbol{x}, \boldsymbol{y})$. For spherical trial column $c$ ($b \in \{1, 2, 3\}$) with ray increments $(\boldsymbol{x}, \boldsymbol{y}, \boldsymbol{z}) = (c_q \boldsymbol{e}_b, c_v \boldsymbol{e}_b, c_a \boldsymbol{e}_b)$, differentiating $\boldsymbol{\omega}_{\mathrm{rel}} = \boldsymbol{H}_{\mathrm{L}} \dot{\boldsymbol{\phi}}$ and $\boldsymbol{\varepsilon}_{\mathrm{rel}} = \boldsymbol{H}_{\mathrm{L}} \ddot{\boldsymbol{\phi}} + \dot{\boldsymbol{H}}_{\mathrm{L}} \dot{\boldsymbol{\phi}}$ gives

$$\begin{aligned} \delta\boldsymbol{\omega}_{\mathrm{rel},c} &= \boldsymbol{H}_{\mathrm{L}} \boldsymbol{y} + \mathrm{D}\boldsymbol{H}_{\mathrm{L}}[\boldsymbol{x}]\dot{\boldsymbol{\phi}}, \\ \delta\boldsymbol{\varepsilon}_{\mathrm{rel},c} &= \boldsymbol{H}_{\mathrm{L}} \boldsymbol{z} + \mathrm{D}\boldsymbol{H}_{\mathrm{L}}[\boldsymbol{x}]\ddot{\boldsymbol{\phi}} + \mathrm{D}^2\boldsymbol{H}_{\mathrm{L}}[\boldsymbol{x}, \dot{\boldsymbol{\phi}}]\dot{\boldsymbol{\phi}} + \mathrm{D}\boldsymbol{H}_{\mathrm{L}}[\boldsymbol{y}]\dot{\boldsymbol{\phi}} + \mathrm{D}\boldsymbol{H}_{\mathrm{L}}[\dot{\boldsymbol{\phi}}]\boldsymbol{y}, \end{aligned} \tag{S5}$$

which feed Eq. (15) to produce $(\delta\boldsymbol{\omega}_{\mathrm{out},c}, \delta\boldsymbol{\varepsilon}_{\mathrm{out},c})$ in Section 3.2.

## S1.2 Principal-ball history rebasing and BDF order preservation

To quantify the rate jump without pullback, consider $\boldsymbol{\phi}^- = \theta \boldsymbol{e}_x$ ($\pi < \theta < 2\pi$) and transverse coordinate rate $\dot{\boldsymbol{\phi}}^- = u \boldsymbol{e}_y$. Rebasing shifts $\theta$ to $\theta - 2\pi$. Because the numerator of $\boldsymbol{H}_{\mathrm{L}}(\theta \boldsymbol{e}_x)\boldsymbol{e}_y = \big(\sin\theta\, \boldsymbol{e}_y + (1 - \cos\theta)\boldsymbol{e}_z\big)/\theta$ is $2\pi$-periodic, leaving $\dot{\boldsymbol{\phi}}$ unchanged scales the physical transverse angular velocity by $\theta/(\theta - 2\pi)$, inducing a relative error $2\pi/(2\pi - \theta)$ that tends to 200% at $\theta = \pi^+$, reaches 400% at $3\pi/2$, and diverges as $\theta \to 2\pi^-$. Equation (7) preserves $\boldsymbol{\omega}_{\mathrm{rel}}$ and $\boldsymbol{\varepsilon}_{\mathrm{rel}}$ identically across the chart transition.

Define $\Psi_\nu(\boldsymbol{x}) = (1 + 2\pi\nu/\|\boldsymbol{x}\|_2)\boldsymbol{x}$ ($\boldsymbol{x} \neq \boldsymbol{0}$). For each active BDF history slot $\boldsymbol{x}_j = \boldsymbol{\phi}_{n-j}^-$ ($1 \leq j \leq k$), radial projection reduces nearest-branch selection relative to $\boldsymbol{\phi}_n^+$ to nearest-integer rounding:

$$\begin{aligned} \nu_{n-j} &\in \arg\min_{\nu \in \mathbb{Z}} \|\Psi_\nu(\boldsymbol{x}_j) - \boldsymbol{\phi}_n^+\|_2, \qquad \nu_{n-j} = \nu_n, \\ \|\boldsymbol{x}_j\|_2,\ \|\Psi_{\nu_n}(\boldsymbol{x}_j)\|_2 &\in [\delta_{\min},\ 2\pi - \delta_{\min}], \end{aligned} \tag{S6}$$

with $\delta_{\min} = 10^{-3}\,\mathrm{rad}$. Differentiating $\exp([\Psi_\nu(\boldsymbol{x})]_\times) = \exp([\boldsymbol{x}]_\times)$ gives $\mathrm{D}\Psi_\nu(\boldsymbol{x}) = \boldsymbol{H}_{\mathrm{L}}(\Psi_\nu(\boldsymbol{x}))^{-1} \boldsymbol{H}_{\mathrm{L}}(\boldsymbol{x})$, so when all $k$ slots satisfy Eq. (S6), pulling back $(\boldsymbol{\phi}_{n-j}^-, \dot{\boldsymbol{\phi}}_{n-j}^-)$ samples one smooth image curve $\Psi_{\nu_n}(\boldsymbol{\phi}(t))$ with consistent chain-rule derivatives and preserves local $O(h^k)$ BDF consistency; if any slot fails Eq. (S6), integration restarts at order $k = 1$ from $(\boldsymbol{\phi}_n^+, \dot{\boldsymbol{\phi}}_n^+, \ddot{\boldsymbol{\phi}}_n^+)$.

## S1.3 Material-marker velocity derivatives

For material marker $M$ downstream of screw column $b \preceq M$ ($\boldsymbol{S}_b = [\boldsymbol{w}_b^{\mathsf{T}},\ \boldsymbol{u}_b^{\mathsf{T}}]^{\mathsf{T}}$ at $\boldsymbol{p}_b$), smoothness of $\boldsymbol{r}_M(\boldsymbol{q})$ and $\boldsymbol{v}_M = \sum_c (\partial \boldsymbol{r}_M / \partial q_c)\dot{q}_c$ yield $\partial \boldsymbol{v}_M / \partial q_b = \frac{\mathrm{d}}{\mathrm{d}t} \boldsymbol{G}_{M,b}$ by Schwarz's theorem, where $\boldsymbol{G}_{M,b} = \boldsymbol{w}_b \times (\boldsymbol{r}_M - \boldsymbol{p}_b) + \boldsymbol{u}_b$. Since $(\boldsymbol{w}_b, \boldsymbol{u}_b)$ convect with the column

frame ($\dot{\boldsymbol{w}}_b = \boldsymbol{\omega}_b \times \boldsymbol{w}_b$, $\dot{\boldsymbol{u}}_b = \boldsymbol{\omega}_b \times \boldsymbol{u}_b$, $\dot{\boldsymbol{p}}_b = \boldsymbol{v}_b$), differentiating $\boldsymbol{G}_{M,b}$ and applying the Jacobi identity $(\boldsymbol{\omega}_b \times \boldsymbol{w}_b) \times \boldsymbol{r} = \boldsymbol{\omega}_b \times (\boldsymbol{w}_b \times \boldsymbol{r}) - \boldsymbol{w}_b \times (\boldsymbol{\omega}_b \times \boldsymbol{r})$ for $\boldsymbol{r} := \boldsymbol{r}_M - \boldsymbol{p}_b$ gives

$$\frac{\partial \boldsymbol{v}_M}{\partial q_b} = \boldsymbol{w}_b \times \big(\boldsymbol{v}_M - \boldsymbol{v}_b - \boldsymbol{\omega}_b \times (\boldsymbol{r}_M - \boldsymbol{p}_b)\big) + \boldsymbol{\omega}_b \times \big(\boldsymbol{w}_b \times (\boldsymbol{r}_M - \boldsymbol{p}_b) + \boldsymbol{u}_b\big), \tag{S7}$$

while differentiating $\dot{\boldsymbol{A}}_M \boldsymbol{A}_M^{\mathsf{T}}$ with $\partial_b \boldsymbol{A}_M = [\boldsymbol{w}_b]_\times \boldsymbol{A}_M$ gives $\partial_b \boldsymbol{\omega}_M = \dot{\boldsymbol{w}}_b + \boldsymbol{w}_b \times \boldsymbol{\omega}_M = \boldsymbol{w}_b \times (\boldsymbol{\omega}_M - \boldsymbol{\omega}_b)$, proving Eq. (24). For an SO(3) spherical column $\boldsymbol{w}_b = \boldsymbol{A}_{R_J} \boldsymbol{H}_{\mathrm{L}} \boldsymbol{e}_b$ ($\boldsymbol{u}_b = \boldsymbol{0}$), the Maurer–Cartan curl identity $\mathrm{D}\boldsymbol{H}_{\mathrm{L}}[\dot{\boldsymbol{\phi}}]\boldsymbol{e}_b - \mathrm{D}\boldsymbol{H}_{\mathrm{L}}[\boldsymbol{e}_b]\dot{\boldsymbol{\phi}} = (\boldsymbol{H}_{\mathrm{L}}\dot{\boldsymbol{\phi}}) \times (\boldsymbol{H}_{\mathrm{L}}\boldsymbol{e}_b)$ yields $\dot{\boldsymbol{w}}_b = \boldsymbol{\omega}_{\mathrm{out},k} \times \boldsymbol{w}_b + \delta_b \boldsymbol{\omega}_{\mathrm{rel}}$ with $\delta_b \boldsymbol{\omega}_{\mathrm{rel}} = \boldsymbol{A}_{R_J} \mathrm{D}\boldsymbol{H}_{\mathrm{L}}[\boldsymbol{e}_b]\dot{\boldsymbol{\phi}}$, adding $+\delta_b \boldsymbol{\omega}_{\mathrm{rel}}$ and $+\delta_b \boldsymbol{\omega}_{\mathrm{rel}} \times (\boldsymbol{r}_M - \boldsymbol{p}_k)$ to Eq. (24) evaluated at the joint exit state.

# S2 Reproducible tree traversals and 6-DOF eccentric root projection

## S2.1 Single-sweep analytical tangent and gravity-fused RNEA algorithms

Algorithms S1 and S2 detail the single-sweep BDF tangent of Proposition 2 and the $O(N_b)$ gravity-fused residual of Eq. (10). Bodies follow depth-first preorder after static weld folding, and PoE factors are listed in forward application order. Here $\mathrm{shift}(\mathcal{C}, L, U)$ evaluates Eq. (13) across $(\boldsymbol{p}_L - \boldsymbol{p}_U, \boldsymbol{v}_L - \boldsymbol{v}_U, \boldsymbol{a}_L - \boldsymbol{a}_U)$ and $\mathrm{climb}(L, U)$ updates $(\boldsymbol{U}_w, \boldsymbol{W}_w, \boldsymbol{G}_n)$ via Eq. (18) across $(\boldsymbol{p}_L - \boldsymbol{p}_U, \boldsymbol{v}_L - \boldsymbol{v}_U)$ while keeping $(\boldsymbol{U}_v, \boldsymbol{G}_f)$ invariant. When climbing through a spherical ancestor, its three test axes share one pivot and are visited with zero intermediate point shifts so the parent offset is applied once; when distinct unreduced columns map to the same reduced index under $\mathrm{pri}(\cdot)$, both oriented contributions in Eq. (19) are accumulated.

## S2.2 Closed-form 6-DOF eccentric carrier trial columns

For a 6-DOF rigid or structural FE carrier $\boldsymbol{q}_{R_0} = [\boldsymbol{r}_0^{\mathsf{T}},\ \boldsymbol{\theta}_0^{\mathsf{T}}]^{\mathsf{T}}$ with rotated lug offset $\boldsymbol{r}_{\mathrm{off}} = \boldsymbol{A}_0(\boldsymbol{\theta}_0)\boldsymbol{\rho}_{R_0}$, $\boldsymbol{G}_{R_0} = [\boldsymbol{I}_3,\ -[\boldsymbol{r}_{\mathrm{off}}]_\times \boldsymbol{H}_{\mathrm{L}}(\boldsymbol{\theta}_0)]$, and $\boldsymbol{H}'_{R_0} = [\boldsymbol{0},\ \boldsymbol{H}_{\mathrm{L}}(\boldsymbol{\theta}_0)]$, let column $r \in \{1, \ldots, 6\}$ have physical rotation increment $\delta\boldsymbol{\theta}_r = \boldsymbol{H}_{\mathrm{L}}(\boldsymbol{\theta}_0)\delta\boldsymbol{\theta}_{0,r}$ and angular rate variations $(\delta\boldsymbol{\omega}_r, \delta\boldsymbol{\varepsilon}_r)$ from Eq. (S5) (zero on translational columns $r = 1, 2, 3$). With $\delta\boldsymbol{r}_{\mathrm{off}} = \delta\boldsymbol{\theta}_r \times \boldsymbol{r}_{\mathrm{off}}$, the root-marker acceleration variation is

$$\delta\boldsymbol{a}_r = \delta\ddot{\boldsymbol{r}}_0 + \delta\boldsymbol{\varepsilon}_r \times \boldsymbol{r}_{\mathrm{off}} + \boldsymbol{\varepsilon}_0 \times \delta\boldsymbol{r}_{\mathrm{off}} + \delta\boldsymbol{\omega}_r \times (\boldsymbol{\omega}_0 \times \boldsymbol{r}_{\mathrm{off}}) + \boldsymbol{\omega}_0 \times (\delta\boldsymbol{\omega}_r \times \boldsymbol{r}_{\mathrm{off}} + \boldsymbol{\omega}_0 \times \delta\boldsymbol{r}_{\mathrm{off}}). \tag{S8}$$

Setting $\boldsymbol{\mu}_{w,r} = \delta\boldsymbol{\omega}_r - \delta\boldsymbol{\theta}_r \times \boldsymbol{\omega}_{R_0}$, $\boldsymbol{\nu}_{v,r} = \delta\boldsymbol{a}_r - \delta\boldsymbol{\theta}_r \times \boldsymbol{g}_{\mathrm{eff},R_0}$, and $\boldsymbol{\nu}_{w,r} = \delta\boldsymbol{\varepsilon}_r - \delta\boldsymbol{\theta}_r \times \boldsymbol{\varepsilon}_{R_0} - \boldsymbol{\mu}_{w,r} \times \boldsymbol{\omega}_{R_0}$, the joint–root entry after climbing to $\boldsymbol{r}_{R_0}$ is

$$\Delta J^e_{\mathrm{pri}(i),r} = \boldsymbol{\nu}_{w,r}^{\mathsf{T}} \boldsymbol{U}_{w,i}^{(R_0)} + \boldsymbol{\nu}_{v,r}^{\mathsf{T}} \boldsymbol{U}_{v,i} + \boldsymbol{\mu}_{w,r}^{\mathsf{T}} \boldsymbol{W}_{w,i}^{(R_0)}, \tag{S9}$$

and contracting $\mathcal{C}_0$ with $(\delta\boldsymbol{\theta}_r, \delta\boldsymbol{a}_r, \boldsymbol{\nu}_{w,r}, \boldsymbol{\mu}_{w,r})$ yields $\boldsymbol{G}_{f,r}^{(0)} = \delta\boldsymbol{\theta}_r \times \boldsymbol{F}_{r,0}^{\Sigma} + m_0^{\Sigma} \delta\boldsymbol{a}_r - \boldsymbol{h}_0^{\Sigma} \times \boldsymbol{\nu}_{w,r} - 2\boldsymbol{p}_{\mathrm{rel},0}^{\Sigma} \times \boldsymbol{\mu}_{w,r}$ and $\boldsymbol{G}_{n,r}^{(0)} = \delta\boldsymbol{\theta}_r \times \boldsymbol{M}_{r,0}^{\Sigma} + \boldsymbol{g}_{\mathrm{eff},R_0} \times (\boldsymbol{h}_0^{\Sigma} \times \delta\boldsymbol{\theta}_r) + \boldsymbol{h}_0^{\Sigma} \times \delta\boldsymbol{a}_r + \boldsymbol{I}_0^{\Sigma} \boldsymbol{\nu}_{w,r} + \boldsymbol{B}_0^{\Sigma} \boldsymbol{\mu}_{w,r}$, so Eqs. (22)–(23) assemble as

$$\Delta \boldsymbol{J}^e_{R_0,r} = \boldsymbol{G}_{R_0}^{\mathsf{T}} \boldsymbol{G}_{f,r}^{(0)} + (\boldsymbol{H}'_{R_0})^{\mathsf{T}} \boldsymbol{G}_{n,r}^{(0)} + \boldsymbol{K}_{\mathrm{geom},r}^{(0)}, \tag{S10}$$

retaining the $\mathrm{D}\boldsymbol{H}_{\mathrm{L}}(\boldsymbol{\theta}_0)[\delta\boldsymbol{\theta}_{0,r}]$ curvature action on $\boldsymbol{M}_0$ even at zero lug offset ($\boldsymbol{r}_{\mathrm{off}} = \boldsymbol{0}$).

**Algorithm S1** Single-sweep moving-point analytical BDF tangent $\boldsymbol{J}^e$ for one tree

**Require:** Preorder tree, affine map $(s_c^\star, \mathrm{pri}(c))$, root marker $R_0$ data, ray $(c_q, c_v, c_a)$, gravity $\boldsymbol{\gamma}$

- Initialize element tangent buffer once per forest and set root composite $\mathcal{C}_0 \leftarrow \mathbf{0}$.
- **for** body $k = 1, \ldots, N_b$ in preorder **do**
  - Apply fixed parent offset and propagate input frame via Eq. (3).
  - **for** each motion factor of body $k$ in forward order **do**
    - Record factor entry state, propagate factor exit state, and store point differences.
    - Form scaled twist $\boldsymbol{S}_c$ and seeds (S5), Eq. (14)–(15) for scalar screw or spherical columns.
  - **end for**
  - Initialize $\mathcal{C}_k$ with body $k$ at its exit origin via Eq. (12).
- **end for**
- **for** body $k = N_b$ **downto** 1 **do**
  - $L \leftarrow$ exit origin of body $k$
  - **for** each motion factor $f$ of body $k$ in reverse order **do**
    - $U \leftarrow$ entry of $f$; $\mathcal{C}_k \leftarrow \mathrm{shift}(\mathcal{C}_k, L, U)$; $L \leftarrow U$
    - Compute and store the five local contractions in Eq. (17) for every column of $f$.
    - **if** $f$ is an SO(3) spherical joint **then**
      - Set all nine intra-joint entries at its pivot by Eq. (20).
    - **end if**
  - **end for**
  - $U \leftarrow$ parent exit origin (or $R_0$); add $\mathrm{shift}(\mathcal{C}_k, L, U)$ into parent composite (or $\mathcal{C}_0$).
- **end for**
- **for** unreduced column $i = 1, \ldots, N_u$ **do**
  - Load contractions $(\boldsymbol{U}_{v,i}, \boldsymbol{U}_w, \boldsymbol{W}_w, \boldsymbol{G}_{f,i}, \boldsymbol{G}_n)$ and set $L \leftarrow$ entry of $i$.
  - **if** $i$ belongs to a spherical joint **then**
    - $j \leftarrow$ upstream neighbor of that joint; apply $\mathrm{climb}(L, j)$ once and set $L \leftarrow j$.
  - **else** $j \leftarrow i$
  - **end if**
  - **while** $j$ is a joint column **do**
    - Accumulate lower product of Eq. (19) into $(\mathrm{pri}(i), \mathrm{pri}(j))$; **if** $j \neq i$ **then** accumulate upper product into $(\mathrm{pri}(j), \mathrm{pri}(i))$.
    - $j \leftarrow$ next upstream column or $R_0$; apply $\mathrm{climb}(L, j)$ (zero shift within one spherical joint) and set $L \leftarrow j$.
  - **end while**
  - Accumulate $\boldsymbol{G}_{R_0}^{\mathsf{T}} \boldsymbol{G}_{f,i} + (\boldsymbol{H}'_{R_0})^{\mathsf{T}} \boldsymbol{G}_n$ into root rows of column $\mathrm{pri}(i)$ and form joint–root entries via Eq. (S9).
- **end for**
- If $m_0 = 6$, accumulate 6-DOF root–root block via Eqs. (S10)–(S8).

# S3 Arithmetic, derivative, and formal verification audits

## S3.1 Runtime bitwise audit and blockwise derivative verification

Table S1 documents the exhaustive runtime bitwise audit of Proposition 1(1): replaying every live nominal preorder hit via uncached ancestor recursion compares all 64 IEEE-754 bits of poses, velocities, accelerations, and twists across 61,995,128 queries with zero differing bits. Figure S1 and Table S2 audit every analytical derivative block of Eq. (11), 6-DOF root geometric stiffness (23), active RNEA-versus-body inertial residual equivalence, and moving-marker velocity partials (24) against central differences with position-scaled step $\delta \max(1, |q_c|)$ at $\delta = 10^{-6}$ (on the 55-link grid, the inertial residual comparison excludes one quiescent startup subtree with reference norm $\approx 10^{-32}$, after which all 6,005 active samples agree within $2.06 \times 10^{-14}$).

**Algorithm S2** Gravity-fused $O(N_b)$ RNEA element residual $\boldsymbol{Q}^e$

**Require:** Root marker $R_0$ state and $(\boldsymbol{G}_{R_0}, \boldsymbol{H}'_{R_0})$; preorder bodies $k = 1, \ldots, N_b$ and columns $c = 1, \ldots, N_u$

Initialize $\boldsymbol{Q}^e$ once per forest; set root wrench $(\boldsymbol{F}_0, \boldsymbol{M}_0) \leftarrow (\boldsymbol{0}, \boldsymbol{0})$ for this tree.<br>
**for** $k = 1, \ldots, N_b$ in preorder **do**<br>
$\quad$ Propagate $(\boldsymbol{p}_k, \boldsymbol{A}_k, \boldsymbol{v}_k, \boldsymbol{\omega}_k, \boldsymbol{a}_k, \boldsymbol{\varepsilon}_k)$ and column axes/entry pivots $\boldsymbol{p}_c$ by Eq. (3).<br>
$\quad$ $\boldsymbol{F}_k \leftarrow m_k(\boldsymbol{a}_{C_k} - \boldsymbol{g}); \quad \boldsymbol{M}_k \leftarrow \boldsymbol{A}_{C_k}\big(\boldsymbol{J}_k^C \boldsymbol{\varepsilon}_{C_k}^C + \boldsymbol{\omega}_{C_k}^C \times \boldsymbol{J}_k^C \boldsymbol{\omega}_{C_k}^C\big) + (\boldsymbol{r}_{C_k} - \boldsymbol{p}_k) \times \boldsymbol{F}_k$<br>
**end for**<br>
**for** $k = N_b$ **downto** 1 **do**<br>
$\quad$ **for** $c = c_{\text{beg}}(k), \ldots, c_{\text{end}}(k)$ **do**<br>
$\quad\quad$ $\boldsymbol{M}_c \leftarrow \boldsymbol{M}_k + (\boldsymbol{p}_k - \boldsymbol{p}_c) \times \boldsymbol{F}_k; \quad Q^e_{\text{pri}(c)} \mathrel{+}= \boldsymbol{S}_{w,c}^{\mathsf{T}} \boldsymbol{M}_c + \boldsymbol{S}_{o,c}^{\mathsf{T}} \boldsymbol{F}_k$ $\quad \triangleright$ $\boldsymbol{S}_c$ includes scale $s_c^\star$<br>
$\quad$ **end for**<br>
$\quad$ **if** $\pi(k)$ exists **then** $\boldsymbol{F}_{\pi(k)} \mathrel{+}= \boldsymbol{F}_k; \quad \boldsymbol{M}_{\pi(k)} \mathrel{+}= \boldsymbol{M}_k + (\boldsymbol{p}_k - \boldsymbol{p}_{\pi(k)}) \times \boldsymbol{F}_k$<br>
$\quad$ **else** $\boldsymbol{F}_0 \mathrel{+}= \boldsymbol{F}_k; \quad \boldsymbol{M}_0 \mathrel{+}= \boldsymbol{M}_k + (\boldsymbol{p}_k - \boldsymbol{r}_{R_0}) \times \boldsymbol{F}_k$<br>
$\quad$ **end if**<br>
**end for**<br>
$\boldsymbol{Q}^e_{R_0} \mathrel{+}= \boldsymbol{G}_{R_0}^{\mathsf{T}} \boldsymbol{F}_0 + (\boldsymbol{H}'_{R_0})^{\mathsf{T}} \boldsymbol{M}_0$

**Table S1** Exhaustive runtime bitwise audit of state-consistent preorder marker evaluation across the eight dynamic DRB benchmarks of Table 3 (61,995,128 live nominal queries, zero differing IEEE-754 bits).

| Benchmark (DRB model) | Steps | Newton solves | Preorder window hits | Differing bits |
|---|---:|---:|---:|---:|
| Multiple four-bar (55 links, 6 trees) | 100003 | 100006 | 52,616,940 | 0 |
| Bricard spatial loop | 10006 | 19868 | 3,871,500 | 0 |
| Jansen walking linkage | 14590 | 29180 | 3,102,538 | 0 |
| 3D flex-rib deployable truss (12 lugs) | 2045 | 4092 | 1,014,536 | 0 |
| Andrews squeezer | 2805 | 5610 | 517,739 | 0 |
| Stiff flyball governor | 10013 | 20023 | 463,592 | 0 |
| Rigid–flexible four-bar (beam root) | 10006 | 20013 | 395,257 | 0 |
| Uncontrolled bicycle (case 1) | 20006 | 40012 | 13,026 | 0 |
| **Total verified** | – | – | **61,995,128** | **0** |

## S3.2 Formal verification scope in Lean 4

Table S3 catalogs the standalone package `P04LeanVerify` (Lean v4.36.0, `Mathlib` v4.36.0). Running `audit_declarations.py` counts 51 explicit source theorems and lemmas (47 `theorem` and 4 `lemma`) and 30 definitions (26 `def`, 2 structures, 2 abbreviations), audited via `Lean.collectAxioms` with 0 `sorry` and 0 custom axioms. These machine-checked proofs cover the algebraic, Lie-group, Schur-complement, singular-value, and differential identities; the analytic implicit-function cover, variable-step BDF convergence, and C++ solver binary equivalence lie outside formal verification scope.

# S4 Coupled DAE regularity and fixed-subset RRQR conditioning

Under the two-sided BDF scaling $(\boldsymbol{D}_r, \boldsymbol{D}_c)$ in Eq. (2), the leading $O(1)$ block rows of $\boldsymbol{D}_r \boldsymbol{J}_\alpha \boldsymbol{D}_c$ are $(\boldsymbol{M},\ -\partial_{\boldsymbol{p}} \boldsymbol{Q},\ \boldsymbol{E})$, $(\boldsymbol{g}_{\boldsymbol{a}},\ \boldsymbol{g}_{\boldsymbol{p}},\ \boldsymbol{0})$, and $(\boldsymbol{B},\ \boldsymbol{0},\ \boldsymbol{0})$, where $\boldsymbol{B} = [\boldsymbol{C}_{\boldsymbol{q}}^{\mathsf{T}},\ \bar{\boldsymbol{C}}_{\boldsymbol{v}}^{\mathsf{T}}]^{\mathsf{T}}$ and $\boldsymbol{E} = \boldsymbol{B}^{\mathsf{T}} - \partial \boldsymbol{Q} / \partial \boldsymbol{\mu}$. Whenever $\boldsymbol{g}_{\boldsymbol{p}}$ and $\boldsymbol{M}_{\text{eff},0} = \boldsymbol{M} - (\partial_{\boldsymbol{p}} \boldsymbol{Q}) \boldsymbol{g}_{\boldsymbol{p}}^{-1} \boldsymbol{g}_{\boldsymbol{a}}$ are nonsingular, block elimination reduces invertibility of the leading matrix to nonsingularity of the generally

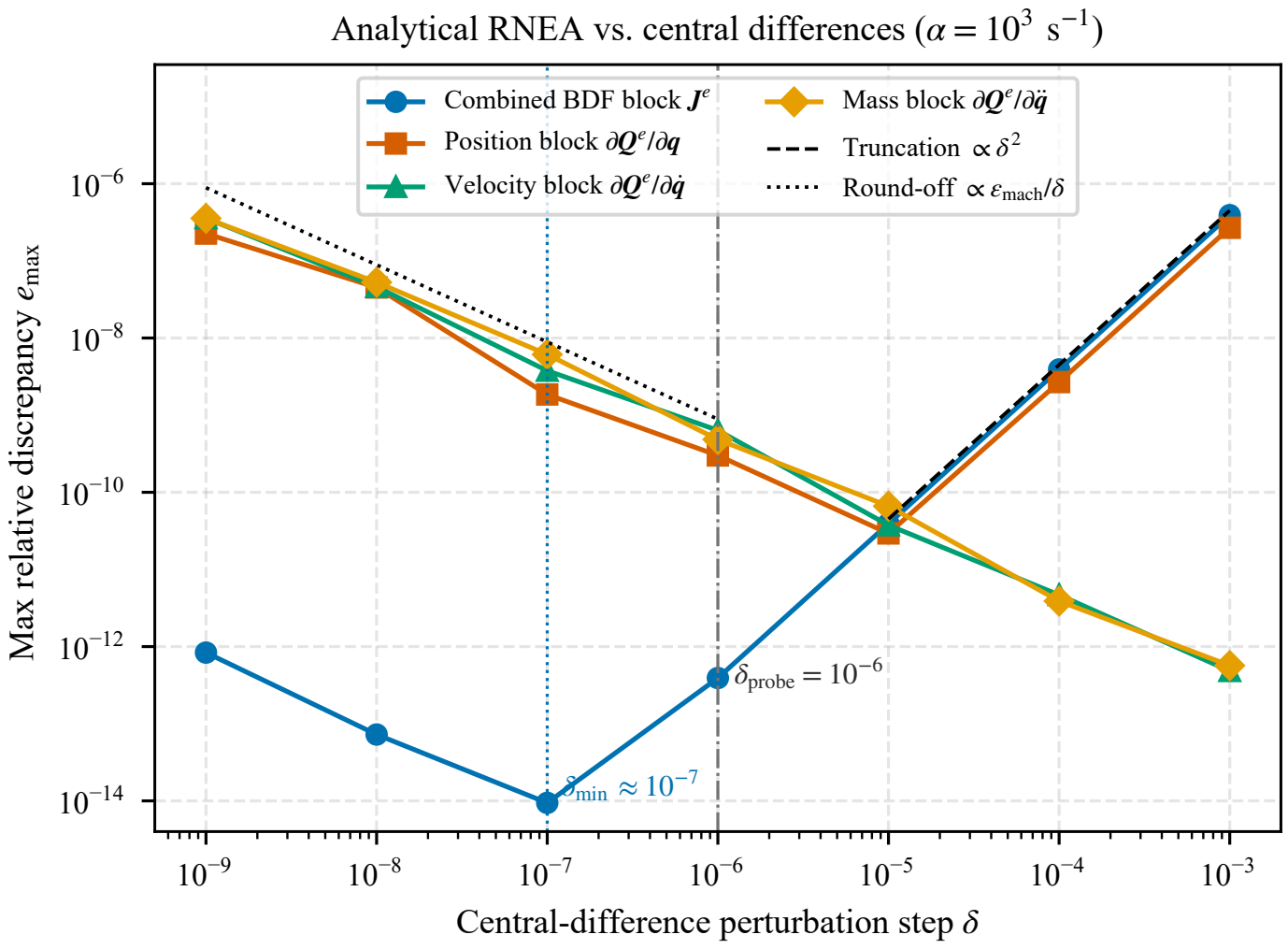


**Fig. S1** Central-difference step-size sweep ($\delta = 10^{-3} \ldots 10^{-9}$, $\alpha = 10^3\,\text{s}^{-1}$) on an independent five-link 3D spatial RNEA propagator referenced to complex-step derivatives ($\epsilon_{\text{cs}} = 10^{-30}$), showing the $O(\delta^2) + O(\varepsilon_{\text{mach}}/\delta)$ V-curve minimum $9.42 \times 10^{-15}$ near $\delta = 10^{-7}$ and the runtime probe $\delta_{\text{probe}} = 10^{-6}$.

**Table S2** Maximum relative discrepancy $e_{\max}$, Eq. (25), of analytical RNEA blocks, 6-DOF root tangents, gravity tangents, and material-marker velocity partials against central differences ($\delta = 10^{-6}$; sampled element states in parentheses), alongside active RNEA-versus-body residual discrepancy (Iner. res.) and identical Newton solve counts (It.).

| Model ($N_s$) | $\partial_{\boldsymbol{q}} \boldsymbol{Q}^e$ | $\partial_{\dot{\boldsymbol{q}}} \boldsymbol{Q}^e$ | $\partial_{\ddot{\boldsymbol{q}}} \boldsymbol{Q}^e$ | Comb. $\boldsymbol{J}^e$ | Grav. $\partial_{\boldsymbol{q}}$ | Iner. res. | Mk. $\partial_{\boldsymbol{q}} \boldsymbol{v}_M$ | It. |
|---|---|---|---|---|---|---|---|---|
| Grid (6006) | $6.90 \times 10^{-9}$ | $3.83 \times 10^{-8}$ | $1.28 \times 10^{-9}$ | $2.45 \times 10^{-11}$ | $1.49 \times 10^{-10}$ | $2.06 \times 10^{-14}$ | $4.61 \times 10^{-10}$ | 100006 |
| Jansen (2190) | $1.29 \times 10^{-9}$ | $9.12 \times 10^{-9}$ | $2.68 \times 10^{-8}$ | $1.38 \times 10^{-9}$ | $8.50 \times 10^{-10}$ | $1.49 \times 10^{-15}$ | $2.42 \times 10^{-9}$ | 29180 |
| Andrews (141) | $3.59 \times 10^{-10}$ | $2.47 \times 10^{-7}$ | $2.65 \times 10^{-5}$ * | $4.77 \times 10^{-11}$ | – ($g=0$) | $5.31 \times 10^{-15}$ | $2.61 \times 10^{-10}$ | 5610 |
| Bricard (501) | $2.99 \times 10^{-10}$ | $2.52 \times 10^{-8}$ | $4.28 \times 10^{-10}$ | $4.54 \times 10^{-12}$ | $2.42 \times 10^{-10}$ | $1.53 \times 10^{-15}$ | $4.69 \times 10^{-10}$ | 19868 |
| Flyball (501) | $2.39 \times 10^{-10}$ | $1.15 \times 10^{-9}$ | $1.69 \times 10^{-9}$ | $4.51 \times 10^{-10}$ | $6.34 \times 10^{-10}$ | $1.58 \times 10^{-15}$ | $5.75 \times 10^{-10}$ | 20023 |
| Bicycle (2002) | $1.01 \times 10^{-9}$ | $2.10 \times 10^{-9}$ | $9.19 \times 10^{-10}$ | $5.57 \times 10^{-12}$ | $6.61 \times 10^{-10}$ | $3.65 \times 10^{-15}$ | $2.92 \times 10^{-8}$ | 40012 |
| Beam† (501) | $4.45 \times 10^{-10}$ | $2.59 \times 10^{-9}$ | $2.78 \times 10^{-8}$ | $1.66 \times 10^{-10}$ | – ($g=0$) | $8.18 \times 10^{-15}$ | $4.15 \times 10^{-10}$ | 20013 |
| Truss‡ (410) | $8.96 \times 10^{-10}$ | $2.44 \times 10^{-7}$ | $1.27 \times 10^{-8}$ | $1.12 \times 10^{-12}$ | $2.07 \times 10^{-10}$ | $1.81 \times 10^{-15}$ | $3.74 \times 10^{-9}$ | 4092 |

*Position-scaled $\Delta\ddot{q} = 10^{-6}\,\text{rad/s}^2$ on a $4.41 \times 10^{-7}\,\text{kg}\,\text{m}^2$ link under large centrifugal load incurs $\approx 11$ digits of FD cancellation (combined $\boldsymbol{J}^e$: $4.77 \times 10^{-11}$). †Zero-offset 6-DOF beam root: $(\partial_{\boldsymbol{q}_{R_0}}, \partial_{\dot{\boldsymbol{q}}_{R_0}}, \partial_{\ddot{\boldsymbol{q}}_{R_0}}) = (5.10 \times 10^{-11}, 1.13 \times 10^{-14}, 3.33 \times 10^{-16})$. ‡Twelve eccentric 3D-tilted beam-lug roots (49,200 marker checks): $(\partial_{\boldsymbol{q}_{R_0}}, \partial_{\dot{\boldsymbol{q}}_{R_0}}, \partial_{\ddot{\boldsymbol{q}}_{R_0}}) = (2.44 \times 10^{-11}, 3.22 \times 10^{-13}, 3.28 \times 10^{-15})$, $\partial_{\boldsymbol{q}} \boldsymbol{\omega}_M \leq 3.63 \times 10^{-9}$.

**Table S3** Standalone Lean 4 (`Mathlib` v4.36.0) modules in `P04LeanVerify` (51 explicit theorems/lemmas, 0 `sorry`, 0 custom axioms).

| Module (`.lean`) | Checked algebraic and differential identities | Paper targets | Count |
| --- | --- | --- | --- |
| `SpatialAlgebraAndBDF` | $\mathfrak{so}(3)$ cross covariance, symmetric-inertia gyroscopic trace identity, cascaded BDF ray $(1, \alpha, \alpha^2)$ | Sect. 2.1; Eqs. (2), (12) | 7 |
| `KinematicsAnd-VirtualWork` | $\mathrm{SE}(3)$ composition rates (`HasDerivAt`), marker Jacobians, virtual work, affine congruence, reaction pairing | Eqs. (3)–(4), (8)–(9) | 10 |
| `SO3SphericalAnd-Rebase` | Half-angle $\boldsymbol{H}_{\mathrm{L}}\boldsymbol{H}_{\mathrm{L}}^{-1} = \boldsymbol{I}_3$ on $(0, 2\pi)$ incl. $\pi$, $\det \boldsymbol{H}_{\mathrm{L}} \geq 4/\pi^2$, $\mathrm{D}\boldsymbol{H}_{\mathrm{L}}$, $\Psi_\nu$ pullback, moving-parent exit variation | Eqs. (6)–(7), (15); Eqs. (S3)–(S5) | 11 |
| `CoupledDAERegularity` | $\Theta(h^{-4})$ cascaded BDF scaling, $\boldsymbol{D}_r\boldsymbol{J}_{\alpha,\mathrm{lead}}\boldsymbol{D}_c$, $3{\times}3$ block Schur determinant, feedback counterexamples | Sect. 2.1, 2.4; Sect. S4 | 7 |
| `ConstraintManifold-AndCondition` | Constant-rank nullspace invariance, two-sided length equilibration, rank-one Gram identity, tight $r \geq 2$ spike bound | Sect. 2.4; Prop. S1 | 5 |
| `SpatialComposite-Tangent` | Single-body variation sum to $(\boldsymbol{G}_{f,c}, \boldsymbol{G}_{n,c})$, 7-tuple parallel-axis shift, upward climb, $+m_c^{\Sigma}\boldsymbol{g}{\times}\boldsymbol{S}_{o,c}$, 6-DOF root stiffness | Prop. 2; Eqs. (13)–(23); Alg. S1 | 6 |
| `MarkerSecond-DerivativesAnd-Complexity` | $\partial\boldsymbol{v}_M/\partial\dot{q}_b = \frac{\mathrm{d}}{\mathrm{d}t}\boldsymbol{G}_{M,b}$, rotating-parent prismatic $\boldsymbol{\omega}_b{\times}\boldsymbol{u}_b$, $\mathrm{SO}(3)$ exit-frame rule, $\Theta(N^2){\to}\Theta(N)$ chain depth sum | Prop. 1; Eq. (24); Eq. (S7) | 5 |

asymmetric Schur complement $-\boldsymbol{B}\boldsymbol{M}_{\mathrm{eff},0}^{-1}\boldsymbol{E}$ (which holds if and only if $\operatorname{rank}\boldsymbol{B} = m_h + m_p$ when $\partial\boldsymbol{Q}/\partial\boldsymbol{\mu} = \boldsymbol{0}$ and $\mathrm{Sym}(\boldsymbol{M}_{\mathrm{eff},0}) \succ \boldsymbol{0}$, whereas multiplier-dependent loads require $-\boldsymbol{B}\boldsymbol{M}_{\mathrm{eff},0}^{-1}\boldsymbol{E}$ nonsingular directly); bounded lower-order derivatives perturb $\boldsymbol{D}_r\boldsymbol{J}_\alpha\boldsymbol{D}_c$ by $O(h_{n+1})$.

**Proposition S1** (Local manifold equivalence, two-sided equilibration, and tight subset spike bound) *Let $\boldsymbol{C} : \mathcal{U} \times [t_0, t_f] \to \mathbb{R}^{m_h}$ be $C^1$ on an open neighborhood $\mathcal{U} \subset \mathbb{R}^{n_q}$ of a consistent trajectory $\boldsymbol{q}(t)$ satisfying $\boldsymbol{C}(\boldsymbol{q}(t), t) = \boldsymbol{0}$.*

1. (Local manifold equivalence) *If $\operatorname{rank}\boldsymbol{C}_{\boldsymbol{q}} \equiv r$ on $\mathcal{U} \times [t_0, t_f]$ and the $t_0$-selected rows $\boldsymbol{C}^{(r)} = (\boldsymbol{P}^i)^{\mathsf{T}}\boldsymbol{C}$ satisfy $\operatorname{rank}\boldsymbol{C}_{\boldsymbol{q}}^{(r)}(\boldsymbol{q}(t), t) = r$ for all $t \in [t_0, t_f]$, then on an open neighborhood $\mathcal{V}$ of $\{(\boldsymbol{q}(t), t) : t \in [t_0, t_f]\}$ the zero sets of $\boldsymbol{C}$ and $\boldsymbol{C}^{(r)}$ coincide and $\ker\boldsymbol{C}_{\boldsymbol{q}}(\boldsymbol{q}(t), t) = \ker\boldsymbol{C}_{\boldsymbol{q}}^{(r)}(\boldsymbol{q}(t), t)$.*
2. (Two-sided dimensional equilibration) *Under length scaling $L > 0$, suppose $\boldsymbol{q}(L) = \boldsymbol{D}_{\mathrm{col}}(L)\boldsymbol{q}(1)$ with $\boldsymbol{D}_{\mathrm{col}}(L) = \operatorname{diag}(L\boldsymbol{I}_{\mathrm{trans}},\ \boldsymbol{I}_{\mathrm{ang}})$ and $\boldsymbol{C}_{\boldsymbol{q}}(L) = \operatorname{diag}(L\boldsymbol{I}_{\mathrm{pos}},\ \boldsymbol{I}_{\mathrm{rot}})\boldsymbol{C}_{\boldsymbol{q}}(1)\boldsymbol{D}_{\mathrm{col}}(L)^{-1}$. Pairing $\boldsymbol{D}_{\mathrm{row}}(L) = \operatorname{diag}(\boldsymbol{I}_{\mathrm{pos}},\ \gamma_{\mathrm{char}}L\,\boldsymbol{I}_{\mathrm{rot}})$ ($\gamma_{\mathrm{char}} > 0$ fixed [1]) with $\boldsymbol{D}_{\mathrm{col}}(L)$ gives $\widetilde{\boldsymbol{C}}_{\boldsymbol{q}}(L) := \boldsymbol{D}_{\mathrm{row}}\boldsymbol{C}_{\boldsymbol{q}}\boldsymbol{D}_{\mathrm{col}} = L\,\widetilde{\boldsymbol{C}}_{\boldsymbol{q}}(1)$, rendering the normalized spectrum, $\tau/\sigma_1$, $\kappa_2(\widetilde{\boldsymbol{C}}_{\boldsymbol{q}}^{(r)})$, and (with deterministic tie resolution) the RRQR pivot permutation $\boldsymbol{P}$ invariant across all $L > 0$.*
3. (Tight bound for fixed-subset spikes) *For $r \geq 2$ and $m_h = r + 1$ ($\operatorname{rank}\boldsymbol{C}_{\boldsymbol{q}}(t) = r$, dropped row $j_{\mathrm{drop}}$), let $\boldsymbol{n}(t) \in \ker(\boldsymbol{C}_{\boldsymbol{q}}(t)^{\mathsf{T}})$ have unit norm. Whenever $0 < |n_{j_{\mathrm{drop}}}(t)| < 1$,*

$$\kappa_2\Big(\boldsymbol{C}_{\boldsymbol{q}}^{(r)}(t)\Big) \geq \frac{\sigma_r(\boldsymbol{C}_{\boldsymbol{q}}(t))}{\sigma_1(\boldsymbol{C}_{\boldsymbol{q}}(t))\,|n_{j_{\mathrm{drop}}}(t)|}, \tag{S11}$$

*with equality when $\sigma_1(\boldsymbol{C}_{\boldsymbol{q}}(t)) = \sigma_r(\boldsymbol{C}_{\boldsymbol{q}}(t))$ and rank loss at $n_{j_{\mathrm{drop}}}(t) = 0$.*

*Proof* For (1), around every point of the compact trajectory graph $\Gamma$, $\operatorname{rank} \boldsymbol{C}_{\boldsymbol{q}}^{(r)} = r$ and the implicit function theorem define a product neighborhood with connected $t$-fibers on which $\{\boldsymbol{q} : \boldsymbol{C}^{(r)}(\boldsymbol{q}, t) = \boldsymbol{0}\}$ is a connected $(n_q - r)$-manifold through $\boldsymbol{q}(t)$; $\operatorname{rank} \boldsymbol{C}_{\boldsymbol{q}} \equiv r$ forces the differentials of the omitted rows $(\boldsymbol{P}^d)^{\mathsf{T}} \boldsymbol{C}$ to vanish along each fiber, so $(\boldsymbol{P}^d)^{\mathsf{T}} \boldsymbol{C}(\boldsymbol{q}(t), t) = \boldsymbol{0}$ implies $(\boldsymbol{P}^d)^{\mathsf{T}} \boldsymbol{C} \equiv \boldsymbol{0}$ across a finite cover $\mathcal{V}$ of $\Gamma$, and rank–nullity yields kernel equality. Claim (2) follows directly from $\widetilde{\boldsymbol{C}}_{\boldsymbol{q}}(L) = L \operatorname{diag}(\boldsymbol{I}_{\mathrm{pos}}, \gamma_{\mathrm{char}} \boldsymbol{I}_{\mathrm{rot}}) \boldsymbol{C}_{\boldsymbol{q}}(1)$ [1, 2]. For (3), thin SVD $\boldsymbol{C}_{\boldsymbol{q}} = \boldsymbol{U}_r \boldsymbol{\Sigma}_r \boldsymbol{V}_r^{\mathsf{T}}$ ($\boldsymbol{U}_r \boldsymbol{U}_r^{\mathsf{T}} = \boldsymbol{I}_{r+1} - \boldsymbol{n}\boldsymbol{n}^{\mathsf{T}}$) and row-$j_{\mathrm{drop}}$ deletion $\boldsymbol{P}_j \in \mathbb{R}^{r \times (r+1)}$ (deleting row $\boldsymbol{u}_j^{\mathsf{T}}$ of $\boldsymbol{U}_r$, $\|\boldsymbol{u}_j\|_2^2 = 1 - n_{j_{\mathrm{drop}}}^2 \in (0, 1)$) give $(\boldsymbol{P}_j \boldsymbol{U}_r)^{\mathsf{T}} (\boldsymbol{P}_j \boldsymbol{U}_r) = \boldsymbol{I}_r - \boldsymbol{u}_j \boldsymbol{u}_j^{\mathsf{T}}$. Since $r \geq 2$, choosing $\boldsymbol{z} \neq \boldsymbol{0}$ with $\boldsymbol{u}_j^{\mathsf{T}} \boldsymbol{z} = 0$ and testing $\boldsymbol{x}_{\max} = \boldsymbol{V}_r \boldsymbol{\Sigma}_r^{-1} \boldsymbol{z} / \|\boldsymbol{\Sigma}_r^{-1} \boldsymbol{z}\|_2$ yields $\sigma_1(\boldsymbol{C}_{\boldsymbol{q}}^{(r)}) \geq \sigma_r(\boldsymbol{C}_{\boldsymbol{q}})$, whereas testing $\boldsymbol{x}_{\min} = \boldsymbol{V}_r \boldsymbol{\Sigma}_r^{-1} \boldsymbol{u}_j / \|\boldsymbol{\Sigma}_r^{-1} \boldsymbol{u}_j\|_2 \in (\ker \boldsymbol{C}_{\boldsymbol{q}}^{(r)})^{\perp}$ ($\|\boldsymbol{P}_j \boldsymbol{U}_r \boldsymbol{u}_j\|_2 = |n_{j_{\mathrm{drop}}}| \|\boldsymbol{u}_j\|_2$) yields $\sigma_r(\boldsymbol{C}_{\boldsymbol{q}}^{(r)}) \leq \sigma_1(\boldsymbol{C}_{\boldsymbol{q}}) |n_{j_{\mathrm{drop}}}|$; division gives Eq. (S11) (for $r = 1$, the sole retained nonzero row has $\kappa_2 \equiv 1$). $\square$

**Table S4** Trajectory-wide rank, $t_0$-subset conditioning, and scale sensitivity of $\boldsymbol{C}_{\boldsymbol{q}}(t)$ over $[0, 10]$ s across Bricard, the $5 \times 5$ multiple four-bar grid, the planar double four-bar passing horizontal folding [3], and a mixed 3D `3R-2P` loop ($n_q = 5, m_h = 5, r = 4$).

| Loop / scale | Mode | $m_h$ | $r_0$ | $r(t)$ | $\max \frac{\sigma_{r+1}}{\sigma_1}$ | $\min \frac{\sigma_{\min}^{(r)}}{\sigma_1}$ | $t^*$ | $\max \kappa_2$ | $t_0$ rows |
|---|---|---|---|---|---|---|---|---|---|
| Bricard, 20 ms$^*$ | GC | 30 | 29 | $[29, 29]$ | $2.00 \times 10^{-16}$ | $4.84 \times 10^{-2}$ | 0.000 | 20.7 | $[0..28]$ |
| | DRB | 5 | 4 | $[4, 4]$ | $1.76 \times 10^{-16}$ | $1.08 \times 10^{-3}$ | 1.250 | 846.6 | $[0, 1, 3, 4]$ |
| Bricard, 1 ms | DRB | 5 | 4 | $[4, 4]$ | $2.62 \times 10^{-16}$ | $3.22 \times 10^{-5}$ | 1.248 | $2.83 \times 10^{4}$ | $[0, 1, 3, 4]$ |
| Multiple 4-bar | GC | 400 | 325 | $[325, 325]$ | $5.62 \times 10^{-16}$ | $4.31 \times 10^{-4}$ | 1.140 | $2.17 \times 10^{3}$ | 325 rows |
| | DRB | 125 | 50 | $[50, 50]$ | $7.76 \times 10^{-17}$ | $3.99 \times 10^{-3}$ | 1.260 | **250.5** | 50 planar |
| Double 4-bar | GC | 35 | 29 | $[29, 29]$ | $1.09 \times 10^{-16}$ | $2.96 \times 10^{-4}$ | 3.170 | $3.24 \times 10^{3}$ | 29 rows |
| | DRB | 10 | 4 | $[4, 4]$ | $1.92 \times 10^{-16}$ | $3.71 \times 10^{-4}$ | 3.170 | $2.69 \times 10^{3}$ | $[0, 1, 5, 6]$ |
| Bricard, $10^{-3}$ | Un./Eq. | 5 | 4 | $[4, 4]$ | $2.62 \times 10^{-16}$ | $6.97 \times 10^{-8}$ | 1.248 | $1.44 \times 10^{7}$/**5.12** | $[0, 1, 2, 3]$ |
| Bricard, $1^\dagger$ | Un./Eq. | 5 | 4 | $[4, 4]$ | $2.62 \times 10^{-16}$ | $3.22 \times 10^{-5}$ | 1.248 | $2.83 \times 10^{4}$/**5.12** | $[0, 1, 2, 3]$ |
| Bricard, $10^{3}$ | Un./Eq. | 5 | 4 | $[4, 4]$ | $2.62 \times 10^{-16}$ | $2.50 \times 10^{-4}$ | 1.248 | $4.00 \times 10^{3}$/**5.12** | $[0, 1, 2, 3]$ |
| `3R-2P`, $10^{-3}$ | Un/R/2s | 5 | 4 | $[4, 4]$ | $6.06 \times 10^{-16}$ | 0.150 | 0.880 | 2130/2520/**6.18** | $[0, 1, 2, 4]$ |
| `3R-2P`, $10^{3}$ | Un/R/2s | 5 | 4 | $[4, 4]$ | $2.33 \times 10^{-16}$ | 0.150 | 2.620 | $2.27 \times 10^{6}$/4200/**6.18** | $[0, 1, 2, 4]$ |

$^*$Coarse 20 ms output samples $t = 1.250$ s ($\kappa_2 = 846.6$), whereas the native 1 ms grid resolves $t^* = 1.248$ s.

$^\dagger$At $L = 1$ ($\gamma_{\mathrm{char}} = 1$), all five Bricard rows at $\boldsymbol{q}_0 = \boldsymbol{0}$ share norm $\sqrt{2}$, so $[0, 1, 2, 3]$ reflects translational-first tie resolution ($\sigma_{\min}^{(r)} / \sigma_1 \geq 0.196$); timed runs in Table 3 use unscaled $t_0$ RRQR.

# S5 Physical specifications, accuracy audits, and phase-timing records

## S5.1 Operator-level spatial joint and reaction-recovery specifications

Table S5 records physical parameters and tolerances for the six operator-level checks of Table 2. On the five-link spherical pendulum, the 45-equation GC reference takes 7,843

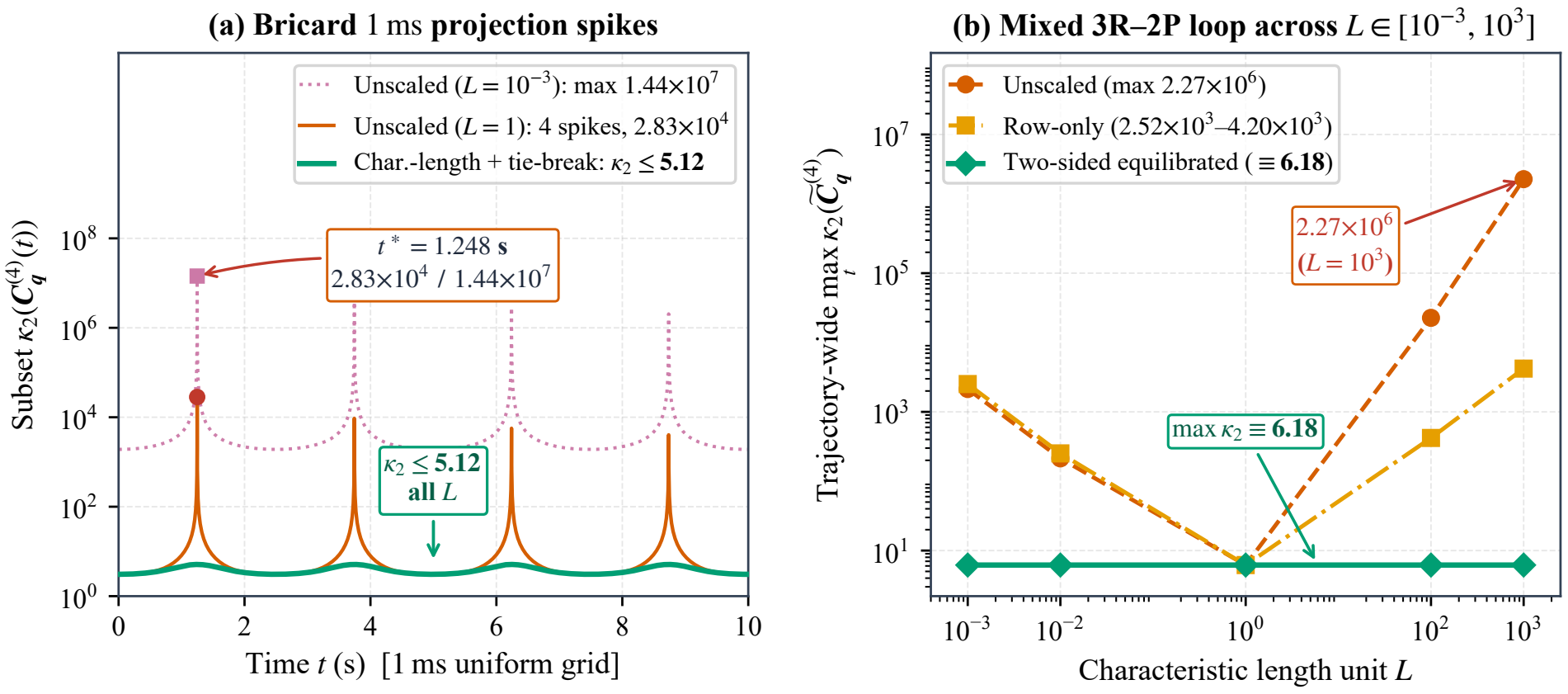


**Fig. S2** Fixed-subset RRQR conditioning and two-sided dimensional equilibration (Proposition S1, Table S4): (a) Bricard DRB subset condition number $\kappa_2(\boldsymbol{C}_{\boldsymbol{q}}^{(4)}(t))$ on the native 1 ms grid (10,001 samples, $\sigma_4/\sigma_1 \geq 0.500$), showing periodic unscaled spikes ($2.83 \times 10^4$ at $L = 1$, $1.44 \times 10^7$ at $L = 10^{-3}$) where $n_2(t) \approx 0$, collapsed to $\leq 5.12$ under characteristic-length equilibration; (b) mixed spatial `3R-2P` loop across $L \in [10^{-3}, 10^3]$, comparing unscaled, row-only, and two-sided equilibrated conditioning ($\kappa_2 \equiv 6.18$).

steps in 107.4 ms, native 15-ODE SO(3) DRB takes 10,052 steps in 101.4 ms, and the 15-ODE Z–Y–X Euler dummy-body chain takes 13,746 steps in 133.7 ms.

## S5.2 IFToMM benchmark specifications, phase timings, and channel deviations

The six IFToMM benchmarks of Section 4.2 (Fig. 2, Table 3) use settings ($T_{\text{end}}$ [s], $h_{\max}$ [s], $\text{tol}_{\text{int}}$): (i) $5 \times 5$ multiple four-bar grid $(10, 10^{-4}, 10^{-3})$ [4] (55 uniform 1 kg, 1 m links, 80 revolute joints, top links at $2\pi/3$ rad/s; 6 ground-rooted trees and 25 cuts, 75 redundant rows); (ii) planar Jansen linkage $(10, 10^{-3}, 10^{-6})$ [5, 6] (11 moving links, 16 revolute joints, crank at $2\pi$ rad/s; 3 trees and 5 cuts, 15 redundant rows); (iii) horizontal Andrews squeezer $(0.05, 10^{-4}, 10^{-6})$ [7–9] (7 links, $g = 0$, drive torque 0.033 N m at $A$, spring 4530 N/m of free length 0.07785 m; 1 tree at $C$ closed at $A, B$, 9 redundant rows); (iv) spatial Bricard 6R loop $(10, 10^{-3}, 10^{-4})$ [10] (5 links released from rest under gravity; 5-body chain cut at $C$, 1 redundant row); (v) stiff flyball governor $(10, 10^{-3}, 10^{-5})$ [11, 12] (3 revolute axes and 1 prismatic collar at $2\pi$ rad/s, spring–dampers $k = 8 \times 10^5$ N/m, $c = 4 \times 10^4$ N s/m); and (vi) uncontrolled Meijaard–Whipple bicycle, case 1 $(20, 10^{-3}, 10^{-5})$ [13, 14] ($v_0 = 4.0$ m/s, $\dot{\phi}_0 = 0.05$ rad/s, 6-DOF rear frame with $I_{xz} = 2.4$ kg m$^2$, 3 revolute DRBs, and two torus–plane pure-rolling elements enforcing $m_h = 2, m_p = 4$ constraints across 7 rear and 8 front columns; Tables S6–S7).

## S5.3 Rigid–flexible Timoshenko-beam specifications, ablation timings, and reaction audit

In the horizontal-plane rigid–flexible four-bar ($g = 0$, $A = (0, 0)$, $B = (0, 0.5)$, $C = (0.6, 1.3)$, $D = (1.4, 0)$ m, midpoint $E = (0.3, 0.9)$ m, crank torque 0.1 N m over 10 s), coupler $BC$ uses 10 steel 3D Timoshenko beam elements (11 6-DOF nodes, 66 coordinates, cross-section $2 \times 30$ mm, $\rho = 7800$ kg/m$^3$, $E = 210$ GPa, $\nu = 0.3$). In the 3D pre-twisted

**Table S5** Physical parameters and solver tolerances for the six operator-level verification benchmarks of Table 2 (CM: center of mass).

| Benchmark | Bodies, joints, inertia tensors, and external loads | Horizon and tolerances |
|---|---|---|
| Skewed 3D R–P–R + 6-DOF root | Floating 6-DOF base ($m = 3.8$ kg, full $\boldsymbol{J}^C$ with products $(4, -3, 2) \times 10^{-3}$ kg m$^2$, eccentric root marker) + skewed revolute (2.1 kg), prismatic, revolute, and affine-coupled links under $\boldsymbol{g} = (0.7, -9.81, -0.5)$ m/s$^2$. | $T_{\text{end}} = 0.5$ s, $h_{\max} = 4 \times 10^{-4}$ s, $\text{tol}_{\text{int}} = 10^{-10}$ |
| Spatial PoE chain | 4 bodies (8 DOFs): universal (1.8 kg), cylindrical (1.4 kg), planar (1.2 kg), and helical (0.9 kg, pitch $p = 0.25$ m) with non-aligned axes and off-diagonal inertia products under $\boldsymbol{g} = (1.5, -9.81, -1.2)$ m/s$^2$. | $T_{\text{end}} = 1.0$ s, $h_{\max} = 2 \times 10^{-3}$ s, $\text{tol}_{\text{int}} = 10^{-8}$ |
| 5-link 3D spherical pendulum | 5 links ($m = 1.0$ kg, length 0.4 m, CM at 0.2 m, principal inertia $(0.01, 0.02, 0.025)$ kg m$^2$), $\boldsymbol{g} = (0, 0, -9.81)$ m/s$^2$, 3-axis smooth pulse torque on link 1; 45-eq GC vs. 15-eq SO(3) DRB ($N_b = 5$) vs. 15-eq Z–Y–X Euler chain ($N_b = 15$). | $T_{\text{end}} = 1.0$ s, $h_{\max} = 5 \times 10^{-3}$ s, $\text{tol}_{\text{int}} = 10^{-8}$ |
| Fast 3D heavy top ($\sim 8$ rev) | Asymmetric top ($m = 2.0$ kg, CM offset $(0.3, 0.1, 0.4)$ m, $\boldsymbol{J}^C$ diag. $(0.09, 0.06, 0.04)$ and products $(0.01, -0.005, 0.008)$ kg m$^2$), $\boldsymbol{\omega}_0 = (2.0, -1.5, 25.0)$ rad/s, $\boldsymbol{g} = (0, 0, -9.81)$ m/s$^2$ ($\sim 10$ principal-ball rebases). | $T_{\text{end}} = 2.0$ s, $h_{\max} = 5 \times 10^{-3}$ s, $\text{tol}_{\text{int}} = 10^{-8}$ |
| 10-stage parallel gear train | 10 parallel-axis gears ($m_1 = 1.2$ kg, $m_{2..10} = 1.0$ kg, eccentric CMs 0.05–0.06 m) with 9 chained affine ratios $s_i \in [-1.25, -0.80]$ and offsets $b_i \in \{-0.03, 0.05\}$ rad vs. 119-eq GC + 9 coupler constraints. | $T_{\text{end}} = 1.0$ s, $h_{\max} = 2 \times 10^{-3}$ s, $\text{tol}_{\text{int}} = 10^{-9}$ |
| 3D non-coplanar reaction chain | 2 skewed revolute bodies (2.4 and 1.7 kg, full $\boldsymbol{J}^C$) under $\boldsymbol{g} = (1.2, -9.81, -0.8)$ m/s$^2$ with 6-D time-varying tip wrench, cross-boundary ground spring, and internal inter-body spring; 40 channels checked vs. 22-eq GC. | $T_{\text{end}} = 0.5$ s, $h_{\max} = 4 \times 10^{-4}$ s, $\text{tol}_{\text{int}} = 10^{-10}$ |

**Table S6** IFToMM equation counts ($n_q/m$ before RRQR), call counts, per-call times ($t_A, t_b, t_s$ in ms), cumulative phase totals ($T_A, T_b, T_s$ in ms), and five-run median total wall time $T$ ([min, max] in s).

| Model | Mode | $n_q/m$ | Dim. | Steps/It. | $t_A$ | $t_b$ | $t_s$ | $T_A$ | $T_b$ | $T_s$ | $T$ [min, max] (s) |
|---|---|---|---|---|---|---|---|---|---|---|---|
| Grid | GC | 330/400 | 655 | 100003/100009 | .0538 | .0222 | .0382 | 5376 | 2219 | 3821 | 13.980 [13.26, 14.02] |
| | DRB | 55/125 | 105 | 100003/100006 | .0270 | .0237 | .0060 | 2703 | 2373 | 602.5 | 6.277 [6.224, 6.474] |
| Jansen | GC | 66/80 | 131 | 14151/28302 | .0097 | .0073 | .0023 | 137.7 | 206.9 | 63.7 | 0.533 [0.512, 0.576] |
| | DRB | 11/25 | 21 | 14590/29180 | .0047 | .0044 | .0004 | 68.7 | 128.4 | 11.4 | 0.273 [0.271, 0.277] |
| Andrews | GC | 42/50 | 83 | 2538/5076 | .0072 | .0050 | .0013 | 18.2 | 25.4 | 6.5 | 0.078 [0.075, 0.100] |
| | DRB | 7/15 | 13 | 2805/5610 | .0038 | .0029 | .0002 | 10.7 | 16.4 | 1.3 | 0.051 [0.050, 0.053] |
| Bricard | GC | 30/30 | 59 | 10006/19926 | .0040 | .0030 | .0018 | 39.9 | 59.6 | 35.1 | 0.199 [0.182, 0.217] |
| | DRB | 5/5 | 9 | 10006/19868 | .0018 | .0014 | .0002 | 17.5 | 27.6 | 4.9 | 0.094 [0.091, 0.102] |
| Flyball | GC (4b) | 24/20 | 44 | 10014/20025 | .0058 | .0031 | .0014 | 58.3 | 62.0 | 28.1 | 0.209 [0.202, 0.233] |
| | GC (6b) | 36/32 | 68 | 10014/20025 | .0074 | .0042 | .0019 | 74.3 | 83.5 | 37.2 | 0.263 [0.261, 0.275] |
| | DRB | 4/0 | 4 | 10013/20023 | .0027 | .0013 | .0001 | 27.2 | 26.3 | 2.5 | 0.089 [0.084, 0.115] |
| Bicycle, c.1 | GC | 24/21 | 45 | 20006/40012 | .0095 | .0061 | .0012 | 190.0 | 245.8 | 49.3 | 0.728 [0.714, 0.745] |
| | DRB | 9/6 | 15 | 20006/40012 | .0279 | .0136 | .0005 | 558.7 | 543.2 | 18.5 | 1.489 [1.467, 1.540] |

**Table S7** Channel-wise trajectory deviations (RMSD and NRMSD, Eq. (25)) and peak energy drift $\Delta E$ across the six IFToMM benchmarks (Andrews includes input drive work; Bricard is conservative; flyball is damped).

| Benchmark | Monitored quantity | RMSD | NRMSD | Max energy drift $\Delta E$ (GC / DRB) |
| --- | --- | --- | --- | --- |
| Multiple four-bar | $x_A$ (m) | $1.419 \times 10^{-7}$ | $3.587 \times 10^{-8}$ | $1.05 \times 10^{-4}$ J / $5.64 \times 10^{-5}$ J |
| | $y_A$ (m) | $1.130 \times 10^{-7}$ | $1.441 \times 10^{-7}$ | |
| | $\varphi_1$ (rad) | $1.054 \times 10^{-7}$ | $1.153 \times 10^{-7}$ | |
| | $\dot{\varphi}_1$ (rad/s) | $8.887 \times 10^{-7}$ | $2.318 \times 10^{-7}$ | |
| Jansen linkage | $x_B$ (m) | $6.373 \times 10^{-4}$ | $9.373 \times 10^{-4}$ | $4.28 \times 10^{-2}$ J / $4.38 \times 10^{-2}$ J |
| | $y_B$ (m) | $2.560 \times 10^{-4}$ | $1.145 \times 10^{-3}$ | |
| Andrews squeezer | $x_E$ (m) | $8.065 \times 10^{-6}$ | $5.761 \times 10^{-4}$ | $1.20 \times 10^{-3}$ J / $9.14 \times 10^{-4}$ J |
| | $y_E$ (m) | $8.118 \times 10^{-6}$ | $5.799 \times 10^{-4}$ | (work-compensated total energy) |
| Bricard loop | $x_B$ (m) | $8.743 \times 10^{-6}$ | $4.372 \times 10^{-6}$ | Conservative (undamped loop) |
| | $y_B$ (m) | $1.324 \times 10^{-6}$ | $9.882 \times 10^{-6}$ | |
| | $z_B$ (m) | $4.542 \times 10^{-6}$ | $9.084 \times 10^{-6}$ | |
| Flyball governor | Collar $s$ (m, vs. 4b GC) | $3.096 \times 10^{-5}$ | $1.271 \times 10^{-4}$ | Damped spring–damper ($c > 0$) |
| | Collar $s$ (m, vs. 6b GC) | $3.069 \times 10^{-5}$ | $1.260 \times 10^{-4}$ | |
| Bicycle, case 1 | Roll angle $\phi$ (rad) | $3.187 \times 10^{-5}$ | $8.560 \times 10^{-5}$ | $5.06 \times 10^{-4}$ J / $2.03 \times 10^{-4}$ J |
| ($v_0 = 4.0$ m/s) | Steer angle $\delta$ (rad) | $3.836 \times 10^{-5}$ | $8.448 \times 10^{-5}$ | |
| | Forward speed $v_f$ (m/s) | $5.577 \times 10^{-5}$ | $2.115 \times 10^{-4}$ | |

flexible-rib deployable arch truss (Section 4.3, Fig. 3), two cantilevered 2.0 m aluminum Timoshenko ribs at $y = \pm 0.35$ m (5 elements and 6 6-DOF nodes per rib, cross-section $32 \times 18$ mm, $A = 5.76 \times 10^{-4}\,\mathrm{m}^2$, $I_{xx} = 4.035 \times 10^{-8}\,\mathrm{m}^4$, $I_{yy} = 1.555 \times 10^{-8}\,\mathrm{m}^4$, $I_{zz} = 4.915 \times 10^{-8}\,\mathrm{m}^4$, shear factor 5/6, $E = 70$ GPa, $\rho = 2700\,\mathrm{kg/m}^3$, $\nu = 0.33$, Rayleigh $\beta = 4 \times 10^{-4}$ s, pre-twisted $+28^\circ$ and $-22^\circ$ about $+x$, clamped roots) carry 12 tilted eccentric lugs: $\boldsymbol{\rho}_{R_0} = (0.03 + 0.005k, 0.06, 0.05)$ m on rib A and $(-0.02 - 0.004k, -0.06, 0.055)$ m on rib B for bays $k = 1, \ldots, 5$ ($\|\boldsymbol{\rho}_{R_0}\|_2 \in [84.9, 95.5]$ mm), plus parallelogram base lugs of 137.1 mm on $A_3$ and 127.9 mm on $B_5$, tilted by $\exp(\left[[0.07, -0.09, 0.05]^\mathsf{T}\right]_\times)\boldsymbol{R}_{\mathrm{arch}}$ and $\exp(\left[[-0.06, 0.08, -0.04]^\mathsf{T}\right]_\times)\boldsymbol{R}_{\mathrm{arch}}$. Five four-link bays (0.28 m, $32 \times 24$ mm lower arms with non-diagonal hub inertia on $\mathrm{LA}_1, \mathrm{LB}_1$; $28 \times 20$ mm upper struts closed at crown apices by cut SO(3) spherical joints; bays 2–5 coupled via 8 affine ratios $[1.00, 0.96, 0.92, 0.88]$) and two $22 \times 16$ mm revolute-cut parallelogram sub-loops (3 redundant rows each) deploy over 1.5 s ($h_{\mathrm{max}} = 10^{-3}$ s, $h_0 = 5 \times 10^{-5}$ s, $\mathrm{tol}_{\mathrm{int}} = 10^{-6}$, $k_{\mathrm{max}} = 2$) under $\boldsymbol{g} = (1.5, -2.5, -9.81)\,\mathrm{m/s}^2$, 5 deployment springs ($k = 235$–$295$ N/m, $c = 12$ N s/m), 5 diagonal braces ($k = 85$ N/m, $c = 6.5$ N s/m), 7 damper-drives, and 2 rib-tip excitations (Tables S8–S9; parasitic axial torque remains $\leq 4.63 \times 10^{-14}$ N m at $\mathrm{LA}_1$ and $7.83 \times 10^{-15}$ N m at $\mathrm{UA}_1$).

**Table S8** Phase timings of the planar rigid–flexible four-bar (10 s, Red. = 0) and 3D pre-twisted flexible-rib deployable arch truss (1.5 s, Red. = 6, four-state ablation; $t_A, t_b, t_s, T_A, T_b, T_s$ in ms, $T$ in s; FD+c. and no-pre use ancestor keys).

| Model | Mode | Steps/Solves | $t_A$ | $t_b$ | $t_s$ | $T_A$ | $T_b$ | $T_A{+}T_b$ | $T_s$ | $T$ [min, max] (s) |
|---|---|---|---|---|---|---|---|---|---|---|
| Planar 4-bar | GC | 10006/20012 | .0149 | .0048 | .0019 | 149.3 | 97.0 | 246.3 | 38.7 | 0.440 [0.419, 0.443] |
| | Full | 10006/20013 | .0165 | .0052 | .0017 | 165.4 | 104.4 | 269.8 | 33.9 | 0.455 [0.446, 0.463] |
| 3D rib truss | GC | 2019/4040 | .0813 | .0364 | .0473 | 164.4 | 147.2 | 311.6 | 190.9 | 0.697 [0.685, 0.766] |
| | FD+c. | 2045/4092 | 1.7751 | .0804 | .0146 | 3635.5 | 329.2 | 3964.7 | 59.7 | 4.392 [4.344, 4.456] |
| | no-pre | 2045/4092 | .1116 | .0376 | .0104 | 228.5 | 154.1 | 382.6 | 42.5 | 0.647 [0.599, 0.709] |
| | Full | 2045/4092 | .0861 | .0270 | .0105 | 176.4 | 110.7 | 287.1 | 42.9 | **0.496** [0.480, 0.509] |

**Table S9** Beam kinematic outputs and recovered eliminated reaction-wrench norms relative to GC (RMSD in stated physical units).

| Benchmark | Monitored quantity | RMSD | NRMSD |
|---|---|---|---|
| Planar 4-bar | $x_C$ (beam end $C$, m) | $1.198 \times 10^{-5}$ | $1.670 \times 10^{-5}$ |
| | $y_C$ (beam end $C$, m) | $1.386 \times 10^{-5}$ | $1.624 \times 10^{-5}$ |
| | $x_E$ (beam midpoint $E$, m) | $1.430 \times 10^{-5}$ | $1.790 \times 10^{-5}$ |
| | $y_E$ (beam midpoint $E$, m) | $1.507 \times 10^{-5}$ | $1.606 \times 10^{-5}$ |
| 3D flex-rib truss | $z_{\mathrm{tip},B}$ (rib-B vertical deflection, 143.0 mm swing, m) | $6.447 \times 10^{-7}$ | $4.509 \times 10^{-6}$ |
| | $y_{\mathrm{tip},A}$ (rib-A lateral excursion, 107.7 mm p-p, m) | $4.447 \times 10^{-7}$ | $4.129 \times 10^{-6}$ |
| | $\theta_{y,B}$ (rib-B tip bending rotation, 89.8 mrad swing, rad) | $2.373 \times 10^{-6}$ | $2.641 \times 10^{-5}$ |
| | $\theta_{x,B}$ (rib-B tip twist angle, worst of 134 ch., rad) | $2.052 \times 10^{-6}$ | $7.756 \times 10^{-5}$ |
| | $d_{E5}$ (bay-5 deployment elbow span, 170.8 mm swing, m) | $8.375 \times 10^{-7}$ | $4.904 \times 10^{-6}$ |
| | $\Vert \boldsymbol{F}_{\mathrm{LA}_1} \Vert$ (eccentric-lug root reaction force, 363.5 N, N) | $8.905 \times 10^{-3}$ | $2.450 \times 10^{-5}$ |
| | $\Vert \boldsymbol{T}_{\mathrm{LA}_1} \Vert$ (eccentric-lug root reaction torque, 148.0 N m, N m) | $4.742 \times 10^{-3}$ | $3.204 \times 10^{-5}$ |
| | $\Vert \boldsymbol{F}_{\mathrm{UA}_1} \Vert$ (bay-1 elbow reaction force, N) | $9.402 \times 10^{-3}$ | $2.583 \times 10^{-5}$ |
| | $\Vert \boldsymbol{T}_{\mathrm{UA}_1} \Vert$ (bay-1 elbow reaction torque, parasitic $7.83 \times 10^{-15}$ N m, N m) | $1.737 \times 10^{-3}$ | $2.893 \times 10^{-5}$ |

## S5.4 Assembly ablation, wide-tree depth sweep, closed-loop ladder, and 1.0 s scaling

Tables S10–S13 report the complete datasets underlying Section 5 and Fig. 4. Finite-size log–log OLS exponents $p$ in Table S10 fit available points $N \geq 16$ and reflect fixed dispatch and buffer overhead alongside the asymptotic operation counts of Proposition 2.

## S5.5 Robotic phase timings and external cross-validation

Table S14 separates cumulative phase totals $(T_A, T_b, T_s)$ and same-solver versus external cross-validation bounds for the robotic benchmarks of Section 6 (Table 6; the welded floor plate is folded statically in all runs). On 6-limb walking, the key-memoized FD control takes 1,151 steps and 2,531 solves with $(T_A, T_b, T_s) = (3.904, 0.491, 0.0061)$ s

**Table S10** Complete five-layer per-call assembly ablation ($t_A, t_b$ in ms, five-run medians; $p$: OLS slope over $N \geq 16$; “–”: $> 180$ s cap) for Table 4 and Fig. 4a,b.

| Family | Layer | $N$=8 | 16 | 32 | 64 | 128 | $p$ | Kernel |
| --- | --- | --- | --- | --- | --- | --- | --- | --- |
| Pure chain, $t_A$ | `L0`: FD, uncached | 0.695 | 12.868 | 261.35 | 7387.2 | – | 4.58 | $O(N^4)$ |
| | `L1`: FD + key cache | 0.178 | 1.189 | 8.122 | 61.274 | 717.93 | 3.06 | $O(N^3)$ |
| | `L2`: FD + preorder | 0.199 | 1.037 | 7.843 | 60.396 | 728.22 | 3.13 | $O(N^3)$ pert. |
| | `L3`: Anal. RNEA, body $b$ | 0.00276 | 0.00503 | 0.01287 | 0.03618 | 0.13073 | 1.56 | $O(N^2)$ |
| | `L4`: Anal. RNEA + fused | 0.00182 | 0.00322 | 0.00873 | 0.02449 | 0.08824 | **1.58** | $O(N^2)$ |
| Pure 8-star, $t_A$ | `L0`: FD, uncached | 0.0518 | 0.3243 | 3.1189 | 43.579 | – | 3.54 | $O(N^4/b^2)$ |
| | `L1`: FD + key cache | 0.0310 | 0.1433 | 0.7628 | 4.8024 | 36.236 | 2.66 | $O(N^3/b)$ |
| | `L4`: Anal. RNEA + fused | 0.00177 | 0.00304 | 0.00570 | 0.01315 | 0.03626 | **1.19** | $O(N^2/8)$ |
| Pure chain, $t_b$ | `L0`: Direct, uncached | 0.0789 | 0.7376 | 8.0223 | 112.65 | – | 3.63 | $O(N^3)$ |
| | `L3`: Body-by-body + cache | 0.0299 | 0.0970 | 0.3316 | 1.2672 | 6.2002 | 1.99 | $O(N^2)$ |
| | `L4`: Fused RNEA residual | 0.00062 | 0.00099 | 0.00188 | 0.00341 | 0.00709 | **0.94** | $O(N)$ |
| Load. chain, $t_b$ | `M0`: Uncached, FD loads | 0.0598 | 0.3196 | 1.9665 | – | – | 2.62 | $O(N^3)$ |
| | `M1`: Key cache, FD loads | 0.0260 | 0.0892 | 0.3289 | 1.6141 | – | 2.09 | $\Omega(N^2)$ key |
| | `M2`: Anal.+AD, key cache | 0.0236 | 0.0770 | 0.2829 | 1.3344 | 8.0629 | 2.24 | $\Omega(N^2)$ key |
| | `M3`: Anal.+AD + preorder | 0.0114 | 0.0221 | 0.0548 | 0.1495 | **0.5336** | **1.52** | $O(1)$ (15.11×) |
| Load. chain, $t_A$ | `M1`: Key cache, FD loads | 0.2802 | 1.5494 | 9.4516 | 93.420 | – | 2.96 | $O(N^3)$ |
| | `M2`: Anal.+AD, key cache | 0.0690 | 0.1762 | 0.5625 | 2.1471 | 10.536 | 1.96 | $O(N^2)$ |
| | `M3`: Anal.+AD + preorder | 0.0370 | 0.1063 | 0.3801 | 1.6367 | **8.814** | 2.12 | $O(N^2)$ loads |

**Table S11** Wide-tree per-call Jacobian time $t_A$ (ms) and normalized cost $t_A/W$ (ns, $W = \sum_i d_i + 6N$) at fixed $N = 128$ across varying depth $d_u$ (analytical RNEA vs. key-memoized FD; Eq. (26), $R^2 = 0.9980$).

| Topology ($N$=128) | $d_u$ | Work $W$ | Anal. $t_A$ (ms) | $t_A/W$ (ns) | FD+c. $t_A$ (ms) | Speedup |
| --- | --- | --- | --- | --- | --- | --- |
| Serial chain ($b = 1$) | 128 | 9024 | 0.0864 | 9.6 | 717.93* | 8309× |
| Star, $b = 2$ | 64 | 4928 | 0.0552 | 11.2 | 210.94 | 3821× |
| Star, $b = 4$ | 32 | 2880 | 0.0428 | 14.9 | 80.91 | 1890× |
| Star, $b = 8$ | 16 | 1856 | 0.0361 | 19.4 | 36.05 | 999× |
| Star, $b = 16$ | 8 | 1344 | 0.0333 | 24.8 | 20.60 | 619× |
| Star, $b = 32$ | 4 | 1088 | 0.0330 | 30.3 | 12.37 | 375× |
| Complete binary tree | 8 | 1545 | 0.0345 | 22.3 | 25.15 | 729× |
| Complete 4-ary tree | 5 | 1296 | 0.0314 | 24.3 | 16.53 | 526× |
| Complete 8-ary tree | 4 | 1197 | 0.0328 | 27.4 | 12.19 | 372× |

*Measured on a 0.001 s window in Table 4 because 0.02 s exceeds the 180 s per-run cap.

($T = 4.450$ s); without the preorder window, analytical controls take 0.548 s (3-tree walking), 0.679 s (Hand B), and 1.027 s (Hand A).

**Table S12** Complete closed-loop planar four-bar ladder dataset ($n_\ell = 4$–$64$ cells, $2n_\ell+1$ moving links, $3n_\ell$ redundant equations discarded, 0.2 s transient) for Table 5 and Fig. 4d.

| Cells $n_\ell$ | Links (Red.) | Formulation | Dim. | nnz | Steps / It. | $t_A$ (ms) | $t_b$ (ms) | $t_s$ (ms) | $T$ (ms) |
|---|---|---|---|---|---|---|---|---|---|
| | | GC | 107 | 2113 | 208/416 | 0.0073 | 0.0084 | 0.0021 | 7.58 |
| 4 | 9 (12) | DRB comb | 17 | 145 | 206/411 | 0.0042 | 0.0071 | 0.0007 | 4.84 |
| | | DRB serial | 17 | 169 | 206/411 | 0.0041 | 0.0087 | 0.0008 | 5.80 |
| | | GC | 203 | 4105 | 208/416 | 0.0140 | 0.0136 | 0.0038 | 12.94 |
| 8 | 17 (24) | DRB comb | 33 | 417 | 206/411 | 0.0075 | 0.0100 | 0.0009 | 6.98 |
| | | DRB serial | 33 | 529 | 206/411 | 0.0083 | 0.0100 | 0.0015 | 7.49 |
| | | GC | 395 | 8089 | 208/416 | 0.0271 | 0.0228 | 0.0074 | 22.33 |
| 16 | 33 (48) | DRB comb | 65 | 1345 | 206/411 | 0.0146 | 0.0157 | 0.0020 | 11.86 |
| | | DRB serial | 65 | 1825 | 206/411 | 0.0214 | 0.0189 | 0.0050 | 15.63 |
| | | GC | 779 | 16057 | 208/416 | 0.0539 | 0.0416 | 0.0140 | 41.42 |
| 32 | 65 (96) | DRB comb | 129 | 4737 | 206/411 | 0.0305 | 0.0286 | 0.0045 | 21.96 |
| | | DRB serial | 129 | 6721 | 206/411 | 0.0762 | 0.0524 | 0.0242 | 49.39 |
| | | GC | 1547 | 31993 | 208/416 | 0.1083 | 0.0810 | 0.1334 | 125.41 |
| 64 | 129 (192) | DRB comb | 257 | 17665 | 206/411 | 0.0632 | 0.0513 | 0.0114 | **42.15** |
| | | DRB serial | 257 | 25729 | 206/411 | 0.3898 | 0.2637 | 0.9196 | 571.22 |

**Table S13** Three-run median 1.0 s adaptive integration time $T$ in seconds (thousands of Newton solves in parentheses; comb ladder has $9, 17, 33, 65, 129$ links; “–”: $> 180$ s cap; $p_T$ and $p_{\text{iter}}$ fit total time and time per solve).

| Family | Layer | $N$=8 | 16 | 32 | 64 | 128 | $p_T$ | $p_{\text{iter}}$ |
|---|---|---|---|---|---|---|---|---|
| Chain | GC | 0.875 (70.2) | 2.300 (85.7) | 5.703 (100) | 18.90 (146) | 73.52 (267) | 1.58 | 1.12 |
| | FD | 34.95 (75.6) | – | – | – | – | – | – |
| | FD+key | 8.599 (70.9) | 59.67 (90.3) | – | – | – | 2.79 | 2.44 |
| | Full | 0.168 (72.8) | 0.402 (91.3) | 1.338 (121) | 7.423 (171) | 62.97 (289) | 2.13 | 1.64 |
| Star, $b = 8$ | GC | 0.087 (9.4) | 0.573 (27.8) | 1.858 (43.5) | 8.509 (82.6) | 25.68 (95.6) | 2.03 | 1.20 |
| | FD | 0.203 (6.2) | 3.407 (18.2) | 59.53 (32.4) | – | – | 4.10 | 2.90 |
| | FD+key | 0.147 (6.2) | 1.817 (18.2) | 17.45 (32.4) | – | – | 3.45 | 2.25 |
| | Full | 0.014 (6.2) | 0.065 (18.2) | 0.213 (32.4) | 1.308 (86.3) | 3.955 (102) | 2.06 | 1.03 |
| Binary | GC | 0.952 (56.1) | 2.113 (67.5) | 5.413 (84.5) | 12.57 (118) | 53.08 (148) | 1.42 | 1.06 |
| | FD | 6.413 (40.3) | 82.75 (64.6) | – | – | – | 3.69 | 3.01 |
| | FD+key | 3.359 (40.3) | 21.56 (62.6) | 73.74 (76.7) | – | – | 2.23 | 1.76 |
| | Full | 0.112 (40.3) | 0.305 (64.8) | 0.635 (76.9) | 1.502 (101) | 5.819 (154) | 1.37 | 0.92 |
| Comb ladder | GC | 0.036 (2.46) | 0.076 (2.46) | 0.147 (2.46) | 0.269 (2.46) | 0.891 (2.46) | 1.15 | 1.15 |
| | FD | 0.190 (2.01) | 0.568 (2.01) | 1.951 (2.01) | – | – | 1.79 | 1.79 |
| | FD+key | 0.120 (2.01) | 0.322 (2.01) | 0.898 (2.01) | 3.044 (2.01) | 11.17 (2.01) | 1.70 | 1.70 |
| | Full | 0.016 (2.01) | 0.028 (2.01) | 0.050 (2.01) | 0.133 (2.01) | 0.231 (2.01) | 1.04 | 1.04 |

**Table S14** Cumulative robot phase times ($T_A, T_b, T_s, T$ in s, five-run median $T$), DOF split ($n_q, n_z, m_h$), and same-solver versus external software cross-validation for Table 6.

| System | Group. | $(n_q, n_z, m_h)$ | $T_A$ | $T_b$ | $T_s$ | $T$ (s) | Steps/It. | Trajectory deviation vs. reference |
|---|---|---|---|---|---|---|---|---|
| Walk (2.0 s) | GC | $(156, 0, 125)$ | .157 | .100 | .0331 | 0.329 | 1137/2460 | Same-solver ref. (pelvis, soles, 25 joints) |
| | 3-tree | $(31, 0, 0)$ | .181 | .109 | .0038 | 0.324 | 1143/2458 | vs. GC: 0.001 mm, 0.005 mm, $0.003^\circ$ |
| | 6-limb | $(31, 0, 0)$ | .179 | .107 | .0033 | 0.317 | 1143/2458 | All bodies & Simscape: 0.01–0.08 mm, $0.046^\circ$ |
| Hand B (2.5 s) | GC | $(96, 6, 90)$ | .178 | .160 | .0326 | 0.567 | 3262/6526 | Five-loop 4-bar ref. |
| | Whole | $(16, 6, 10)$ | .170 | .132 | .0034 | 0.482 | 3069/6138 | 3.1 $\mu$rad Simscape; $< 3.9\,\mu$rad Adams |
| Hand A (2.5 s) | GC | $(96, 16, 80)$ | .238 | .198 | .0412 | 0.713 | 3442/6884 | Open-chain PID ref. |
| | Whole | $(16, 16, 0)$ | .345 | .193 | .0041 | 0.797 | 3183/6366 | 2.8 $\mu$rad Simscape; $< 3.9\,\mu$rad Adams |



\end{document}